\documentclass{article}
\pdftrailerid{}\pdfinfoomitdate=1\pdfsuppressptexinfo=-1

\usepackage{microtype}
\usepackage{graphicx}
\usepackage{booktabs}
\usepackage{tabularx}
\usepackage{xcolor}
\usepackage{xspace}
\usepackage{tikz}
\usetikzlibrary{positioning,arrows.meta,fit,calc}
\usepackage{hyperref}
\usepackage{xurl}%

\let\PreLatSavedAddContentsLine\addcontentsline

\usepackage[preprint]{icml2026}
\hypersetup{pdfsubject={}}%

\usepackage{amsmath}
\usepackage{amssymb}
\usepackage{pifont}%
\usepackage{amsthm}

\usepackage{amsmath,amsfonts,bm}

\def\eqref#1{equation~\ref{#1}}

\def\1{\bm{1}}

\DeclareMathAlphabet{\mathsfit}{\encodingdefault}{\sfdefault}{m}{sl}
\SetMathAlphabet{\mathsfit}{bold}{\encodingdefault}{\sfdefault}{bx}{n}

\newcommand{\devresult}[1]{#1}

\newcommand{\dpair}{\Delta_{\mathrm{pair}}}
\newcommand{\GR}{\mathrm{GR}}
\newcommand{\method}{PreLat\xspace}

\icmltitlerunning{PreLat}

\begin{document}

\twocolumn[
  \icmltitle{PreLat: Prefill States as Latent Messages Between Model Families}

  \icmlsetsymbol{equal}{*}
  \icmlsetsymbol{corr}{$\dagger$}
  \gdef\arxivAuthorNotice{\icmlEqualContribution\textsuperscript{$\dagger$}Corresponding author }
  \begin{icmlauthorlist}
    \icmlauthor{Zhen Lei}{equal,fsu}
    \icmlauthor{Jingyang He}{equal,fsu}
    \icmlauthor{Xin Shu}{fsu}
    \icmlauthor{Ang Li}{fsu,corr}
  \end{icmlauthorlist}
  \icmlaffiliation{fsu}{Department of Computer Science, Florida State University, Tallahassee, FL, USA}
  \icmlcorrespondingauthor{Ang Li}{angli@cs.fsu.edu}
  \icmlkeywords{latent communication, multi-agent LLMs, evaluation, model interoperability}

  \vskip 0.3in
]

\printAffiliationsAndNotice{\arxivAuthorNotice}%

\begin{abstract}
Language models in multi-model systems usually exchange text, which any model can read but which must be decoded token by token. Latent channels avoid decoding, yet existing cross-family designs are typically trained per model pair, modify receiver internals, or keep most of their gains when messages are swapped with another example's. We present \method, a cross-family interface that builds messages directly from a sender's single question-conditioned prefill pass: a Perceiver-style encoder compresses the prefill states into latent slots, and a receiver-specific linear reader maps them into the input embeddings of a frozen receiver from another family. We train it by distilling the receiver's answers under the sender's best written candidate, so text guides training but is never decoded at inference. In multi-hop QA where only the sender sees the evidence (Llama-3.2-3B$\to$Gemma-3-4B), \method's gains depend on message content (35--64 F1 are lost when messages are swapped); it outperforms the base sender's text on HotpotQA, MuSiQue and 2WikiMultiHopQA and matches or exceeds text senders fine-tuned on the same messages, at \devresult{8.2}--\devresult{9.0}$\times$ lower median single-request latency than 128-token text. Because the two sides are decoupled, a new model joins at $O(1)$ training cost by training only its own interface. With new senders (Phi, Gemma, Falcon) and receivers (Mistral, Llama, OLMo), the nine pairs never trained together recover 0.72--0.88 of the text gain on held-out test splits, and training a new sender against a fixed two-model panel improves its link to receivers outside the panel at matched training steps in all four tests. Prefill states thus provide fast, reusable messages for cross-family information transfer.
\end{abstract}

\section{Introduction}
\label{sec:intro}

Systems built from several language models usually pass information between them as text \citep{du2024multiagentdebate}. Text works across architectures and tokenizers, but the receiver waits while the sender decodes it token by token, although the sender has already processed its input during prefill. Latent channels, which pass internal states instead of text, can avoid this decoding: channels that fuse or share key--value caches \citep{fu2026c2c,shi2026kvcomm,liu2026xkv,zou2026latentmas,wu2026draftkv} or feed hidden states into the receiver \citep{ramesh2025activations,du2026interlat} report task gains in their settings (Table~\ref{tab:compare}). This speed usually costs reach. Cross-family channels are often trained for one pair of models \citep{alabdulkareem2026swat,lin2026latcomm}, so connecting another model means training a new channel with each partner; several write into the receiver's key--value cache or add layers inside it \citep{fu2026c2c,shi2026kvcomm,lin2026latcomm}, and some still decode latent steps or a text draft before sending \citep{zou2026latentmas,wu2026draftkv,du2026interlat}.

Yet a sender's prefill pass already computes the states from which it would write its message. %
We ask whether these states can serve directly as a message for question-conditioned, evidence-grounded information transfer to a model from another family, passing on what the sender read for a given question rather than replacing free-form text reasoning, in a channel that new models join without retraining the models already connected.

\definecolor{plBlue}{HTML}{0F4D92}\definecolor{plTeal}{HTML}{42949E}\definecolor{plViolet}{HTML}{9A4D8E}\definecolor{plRed}{HTML}{B64342}
\providecommand{\plFlameBare}[1]{\begin{scope}[shift={(#1)}, x=0.2cm, y=0.2cm]
  \fill[plBlue] (0,-0.72) .. controls (-0.66,-0.70) and (-0.62,-0.06) .. (-0.14,0.36) .. controls (-0.04,0.48) and (-0.02,0.60) .. (-0.06,0.76)
    .. controls (0.46,0.48) and (0.76,-0.14) .. (0.44,-0.52) .. controls (0.34,-0.66) and (0.16,-0.72) .. (0,-0.72) -- cycle;
  \fill[plBlue!22] (0.02,-0.62) .. controls (-0.30,-0.60) and (-0.26,-0.26) .. (0.0,-0.04) .. controls (0.24,-0.22) and (0.32,-0.52) .. (0.02,-0.62) -- cycle;
\end{scope}}
\providecommand{\plFlame}[1]{\fill[white] (#1) circle (0.184cm);\plFlameBare{#1}}
\providecommand{\plSnowBg}{white}
\providecommand{\plSnow}[1]{\begin{scope}[shift={(#1)}, x=0.15cm, y=0.15cm, line width=0.5pt, black!58, line cap=round]
  \fill[\plSnowBg] (0,0) circle (1.22);
  \foreach \a in {0,60,120} {\draw (\a:-1) -- (\a:1);}
  \foreach \a in {0,60,...,300} {\draw (\a:0.56) -- ++(\a+52:0.34); \draw (\a:0.56) -- ++(\a-52:0.34);}
\end{scope}}
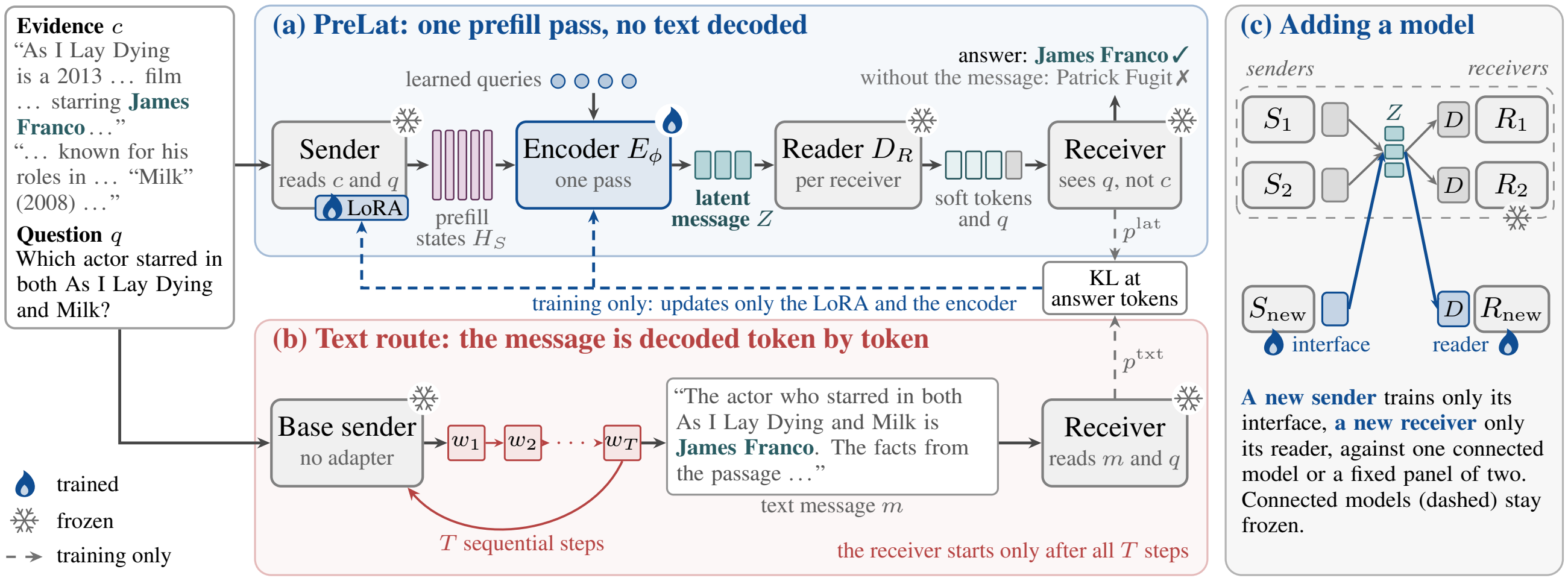
\begin{figure*}[t]
  \centering
  \begin{tikzpicture}[
      x=1cm, y=1cm, font=\footnotesize, >={Stealth[length=4pt, width=3.4pt]},
      mod/.style={rounded corners=3pt, align=center, inner sep=2pt, line width=0.8pt, minimum height=0.95cm},
      frozen/.style={mod, draw=black!50, fill=black!6},
      train/.style={mod, draw=plBlue, fill=plBlue!13},
      chip/.style={rounded corners=1.5pt, font=\scriptsize, inner sep=1.4pt, line width=0.6pt},
      sub/.style={font=\scriptsize, text=black!62, inner sep=1pt, align=center},
      flow/.style={->, line width=0.9pt, black!72},
      tflow/.style={->, line width=0.75pt, black!55, dashed},
      grad/.style={->, line width=0.9pt, plBlue, densely dashed},
      panel/.style={rounded corners=5pt, line width=0.6pt},
      ptitle/.style={font=\footnotesize\bfseries, anchor=west, inner sep=1pt},
      tok/.style={line width=0.5pt, rounded corners=0.6pt},
    ]
    \draw[panel, draw=plBlue!38, fill=plBlue!4] (2.75,3.5) rectangle (13.2,6.25);
    \draw[panel, draw=plRed!36, fill=plRed!4] (2.75,0) rectangle (13.2,2.8);
    \draw[panel, draw=black!30, fill=black!3] (13.4,0) rectangle (17.1,6.25);
    \node[ptitle, text=plBlue] at (2.9,6.02) {(a) \method: one prefill pass, no text decoded};
    \node[ptitle, text=plRed] at (2.9,2.57) {(b) Text route: the message is decoded token by token};
    \node[ptitle, text=plBlue] at (13.52,6.02) {(c) Adding a model};
    \node[draw=black!38, rounded corners=3pt, fill=white, line width=0.7pt, inner sep=3.5pt, anchor=north west, text width=2.26cm,
      align=left, font=\scriptsize] (IN) at (0,6.25)
      {\textbf{Evidence $c$}\\[-0.5pt]
       {\color{black!68}``As I Lay Dying is a 2013 \dots\ film \dots\ starring} {\color{plTeal!62!black}\textbf{James Franco}}{\color{black!68}\,\dots''}\\[-0.5pt]
       {\color{black!68}``\dots\ known for his roles in \dots\ ``Milk'' (2008) \dots''}\\[2pt]
       \textbf{Question $q$}\\[-0.5pt]
       Which actor starred in both As I Lay Dying and Milk?};
    \node[frozen, minimum width=1.45cm] (S) at (3.675,4.5) {Sender\\[-1pt]{\scriptsize\color{black!62}reads $c$ and $q$}};
    \node[chip, draw=plBlue, fill=plBlue!20] (LT) at ($(S.south east)+(-0.50,0.02)$) {\hspace{0.30cm}LoRA};
    \plFlameBare{$(LT.west)+(0.19,0.01)$}
    \foreach \i in {0,...,4} {\draw[tok, fill=plViolet!24, draw=plViolet!62!black, line width=0.45pt] (4.70+0.14*\i,4.12) rectangle ++(0.09,0.76);}
    \node[sub, anchor=north] at (5.025,4.06) {prefill\\[-1.5pt]states $H_S$};
    \node[train, minimum width=1.45cm] (E) at (6.465,4.5) {Encoder $E_\phi$\\[-1pt]{\scriptsize\color{black!62}one pass}};
    \foreach \i in {0,...,3} {\fill[plBlue!30, draw=plBlue, line width=0.45pt] (6.075+0.26*\i,5.42) circle (0.075);}
    \draw[flow] (6.465,5.29) -- (E.north);
    \node[sub, anchor=east] at (5.94,5.42) {learned queries};
    \foreach \i in {0,...,2} {\draw[tok, fill=plTeal!38, draw=plTeal!72!black] (7.58+0.22*\i,4.35) rectangle ++(0.17,0.30);}
    \node[sub, anchor=north, text=plTeal!55!black, font=\scriptsize\bfseries] at (7.885,4.27) {latent\\[-1.5pt]message $Z$};
    \node[frozen, minimum width=1.3cm] (R) at (9.26,4.5) {Reader $D_R$\\[-1pt]{\scriptsize\color{black!62}per receiver}};
    \foreach \i in {0,...,2} {\draw[tok, fill=plTeal!13, draw=plTeal!58!black] (10.33+0.22*\i,4.35) rectangle ++(0.17,0.30);}
    \draw[tok, fill=black!14, draw=black!52] (10.99,4.35) rectangle ++(0.17,0.30);
    \node[sub, anchor=north] at (10.745,4.27) {soft tokens\\[-1.5pt]and $q$};
    \node[frozen, minimum width=1.45cm] (V) at (12.185,4.5) {Receiver\\[-1pt]{\scriptsize\color{black!62}sees $q$, not $c$}};
    \draw[flow] (IN.east |- S.west) -- (S.west);
    \draw[flow] (S.east) -- (4.66,4.5);
    \draw[flow] (5.39,4.5) -- (E.west);
    \draw[flow] (E.east) -- (7.54,4.5);
    \draw[flow] (8.23,4.5) -- (R.west);
    \draw[flow] (R.east) -- (10.29,4.5);
    \draw[flow] (11.20,4.5) -- (V.west);
    \node[anchor=south east, align=right, inner sep=1.5pt, font=\scriptsize] (ANS) at (13.06,5.27)
      {answer: {\color{plTeal!62!black}\textbf{James Franco}\,\ding{51}}\\[-1pt]
       {\color{black!55}without the message: Patrick Fugit\,\ding{55}}};
    \draw[flow] (V.north) -- (V.north |- ANS.south);
    \plSnow{S.north east}\plFlame{E.north east}\plSnow{R.north east}\plSnow{V.north east}
    \node[frozen, minimum width=1.45cm] (B) at (3.76,1.45) {Base sender\\[-1pt]{\scriptsize\color{black!62}no adapter}};
    \draw[flow] (IN.south) |- (B.west);
    \foreach \i/\t in {0/1,1/2} {\node[draw=plRed, fill=plRed!13, rounded corners=0.8pt, line width=0.55pt, minimum width=0.40cm,
      minimum height=0.38cm, inner sep=0pt, font=\scriptsize] (w\i) at (5.07+0.62*\i,1.45) {$w_{\t}$};}
    \node[font=\scriptsize, text=plRed, inner sep=1.5pt] (wd) at (6.24,1.45) {$\cdots$};
    \node[draw=plRed, fill=plRed!13, rounded corners=0.8pt, line width=0.55pt, minimum width=0.40cm, minimum height=0.38cm,
      inner sep=0pt, font=\scriptsize] (wT) at (6.78,1.45) {$w_{T}$};
    \draw[flow] (B.east) -- (w0.west);
    \begin{scope}[>={Stealth[length=3pt, width=2.6pt]}]
      \draw[->, line width=0.6pt, plRed] (w0.east) -- (w1.west);
      \draw[->, line width=0.6pt, plRed] (w1.east) -- (wd.west);
      \draw[->, line width=0.6pt, plRed] (wd.east) -- (wT.west);
    \end{scope}
    \draw[->, line width=0.7pt, plRed] (wT.south) to[out=-115, in=-50] node[pos=0.5, below, font=\scriptsize, text=plRed, inner sep=2pt]
      {$T$ sequential steps} ($(B.south east)+(-0.18,0)$);
    \node[draw=black!42, rounded corners=2pt, fill=white, line width=0.6pt, inner sep=3pt, text width=3.42cm, align=left,
      font=\scriptsize, anchor=west] (M) at (7.26,1.52)
      {{\color{black!68}``The actor who starred in both As I Lay Dying and Milk is} {\color{plTeal!62!black}\textbf{James Franco}}{\color{black!68}. The facts from the passage \dots''}};
    \node[sub, anchor=north] at (M.south) {text message $m$};
    \draw[flow] (wT.east) -- (wT.east -| M.west);
    \node[frozen, minimum width=1.45cm] (T) at (12.185,1.45) {Receiver\\[-1pt]{\scriptsize\color{black!62}reads $m$ and $q$}};
    \draw[flow] (T.west -| M.east) -- (T.west);
    \node[anchor=south east, font=\scriptsize, text=plRed, inner sep=1.5pt] at (13.06,0.08) {the receiver starts only after all $T$ steps};
    \plSnow{B.north east}\plSnow{T.north east}
    \node[draw=black!48, rounded corners=2pt, fill=white, inner sep=2.5pt, line width=0.65pt, font=\scriptsize, align=center] (KL) at (12.185,3.15)
      {KL at\\[-1.5pt]answer tokens};
    \draw[tflow] (V.south) -- node[sub, right, xshift=1pt, pos=0.4] {$p^{\mathrm{lat}}$} (V.south |- KL.north);
    \draw[tflow] (T.north) -- node[sub, right, xshift=1pt, pos=0.45] {$p^{\mathrm{txt}}$} (T.north |- KL.south);
    \draw[grad] (KL.west) -- (6.465,3.15) -- (E.south);
    \draw[grad] (6.465,3.15) -| (LT.south);
    \node[font=\scriptsize, text=plBlue, anchor=north, inner sep=1.5pt] at (8.45,3.13) {training only: updates only the LoRA and the encoder};
    \draw[rounded corners=4pt, dashed, line width=0.55pt, draw=black!42] (13.52,3.92) rectangle (17.0,5.36);
    \node[sub, font=\scriptsize\itshape] at (14.0,5.57) {senders};
    \node[sub, font=\scriptsize\itshape] at (16.5,5.57) {receivers};
    \foreach \n/\y in {1/5.0, 2/4.28} {
      \node[frozen, inner sep=1.5pt, minimum width=0.78cm, minimum height=0.5cm] (cs\n) at (13.98,\y) {$S_{\n}$};
      \node[chip, draw=black!48, fill=black!14, minimum width=0.28cm, minimum height=0.36cm] (ca\n) at (14.60,\y) {};
      \node[chip, draw=black!48, fill=black!14, minimum width=0.34cm, minimum height=0.38cm] (cd\n) at (15.90,\y) {$D$};
      \node[frozen, inner sep=1.5pt, minimum width=0.78cm, minimum height=0.5cm] (cr\n) at (16.54,\y) {$R_{\n}$};
    }
    \node[frozen, inner sep=1.5pt, minimum width=0.78cm, minimum height=0.5cm] (cs3) at (13.98,2.92) {$S_{\mathrm{new}}$};
    \node[chip, draw=plBlue, fill=plBlue!24, minimum width=0.28cm, minimum height=0.36cm] (ca3) at (14.60,2.92) {};
    \node[chip, draw=plBlue, fill=plBlue!24, minimum width=0.34cm, minimum height=0.38cm] (cd3) at (15.90,2.92) {$D$};
    \node[frozen, inner sep=1.5pt, minimum width=0.78cm, minimum height=0.5cm] (cr3) at (16.54,2.92) {$R_{\mathrm{new}}$};
    \foreach \i in {0,...,2} {\draw[tok, fill=plTeal!38, draw=plTeal!72!black] (15.15,4.37+0.20*\i) rectangle ++(0.20,0.15);}
    \coordinate (ZW) at (15.13,4.645); \coordinate (ZE) at (15.37,4.645);
    \node[sub, text=plTeal!55!black, font=\scriptsize\bfseries, anchor=south] at (15.25,4.95) {$Z$};
    \begin{scope}[>={Stealth[length=3.2pt, width=2.8pt]}]
      \foreach \n in {1,2} {\draw[->, line width=0.7pt, black!55] (ca\n.east) -- (ZW); \draw[->, line width=0.7pt, black!55] (ZE) -- (cd\n.west);}
      \draw[->, line width=0.95pt, plBlue] (ca3.east) -- (ZW);
      \draw[->, line width=0.95pt, plBlue] (ZE) -- (cd3.west);
    \end{scope}
    \fill[black!3] (16.38,3.85) rectangle (16.82,3.99);
    \begin{scope}\def\plSnowBg{black!3}\plSnow{16.6,3.92}\end{scope}
    \node[font=\scriptsize, text=plBlue, anchor=north, inner sep=1.5pt] (LA) at (14.56,2.68) {interface};
    \node[font=\scriptsize, text=plBlue, anchor=north, inner sep=1.5pt] (LR) at (15.98,2.68) {reader};
    \plFlameBare{$(LA.west)+(-0.15,0.02)$}\plFlameBare{$(LR.east)+(0.15,0.02)$}
    \node[anchor=north west, text width=3.32cm, align=left, font=\scriptsize, inner sep=2pt] at (13.5,2.12)
      {{\color{plBlue}\textbf{A new sender}} trains only its interface, {\color{plBlue}\textbf{a new \mbox{receiver}}} only its reader, against one
       \mbox{connected} model or a fixed panel of two. \mbox{Connected} models (dashed) stay frozen.};
    \plFlame{0.22,1.0}\node[anchor=west, font=\scriptsize] at (0.45,1.0) {trained};
    \plSnow{0.22,0.6}\node[anchor=west, font=\scriptsize] at (0.45,0.6) {frozen};
    \draw[tflow] (0.02,0.2) -- (0.42,0.2);
    \node[anchor=west, font=\scriptsize] at (0.45,0.2) {training only};
  \end{tikzpicture}
  \caption{\textbf{Text decoding versus one prefill pass.} (a) \method: the sender reads the evidence $c$ and question $q$ in one prefill pass; an encoder compresses its states into a latent message, which a receiver-specific reader maps to soft tokens for a frozen receiver of another family that never sees $c$. (b) With text, the receiver waits until the sender has decoded its message token by token. (c) A new model trains only its own interface (Section~\ref{sec:res-reuse}). Dashed: training only (Section~\ref{sec:method}).}
  \label{fig:method}
\end{figure*}

\method builds the message from the prefill pass alone (Figure~\ref{fig:method}). A sender with a LoRA adapter \citep{hu2022lora} reads the evidence and question once, a Perceiver-style encoder \citep{jaegle2021perceiver} aggregates its token states into a fixed number of latent slots in one pass, and a receiver-specific reader maps the slots into the input embeddings of the frozen receiver, which then generates the answer. No token is decoded before the receiver starts, and the receiver is reached only through its inputs. The sending interface, the sender's adapter and the encoder, is separate from the reader, so a new receiver trains only its reader against the frozen sending interface, and a new sender trains only a sender-side interface (a LoRA adapter and, when needed, an input projection) that writes into the frozen encoder.

We learn the interface by text-conditioned distillation: the receiver's answer-token distributions under a written message are the target for the latent route. The written message is the one, among several of the sender's own candidates, that best supports the gold answer. A curriculum first exposes the sender to this message and then removes it, leaving only the evidence and question, and the reader is initialized from a pretrained bridge (Stage~1; Section~\ref{sec:method}). Text thus guides training but is not the message format at deployment.

Hub designs are closest to this separation. ARC-Encoder adds a decoder by fitting a new projector over a shared, frozen encoder \citep{pilchen2026arcencoder}, and concurrent hub designs train only a new model's interface \citep{zhu2026latbridge,golkar2026mindmeld}. ARC-Encoder's encoder, however, reads the context without the question, whereas \method's sender reads both.
Many latent channels are not tested against messages built from other examples, and in our audit of six existing channels, three kept 96--104\% of a significant gain over no message under this replacement (Figure~\ref{fig:audit_swap}; Section~\ref{sec:audit}). We therefore give the evidence to the sender alone, so that any evidence-based gain must pass through the message.

With a Llama-3.2-3B sender and a Gemma-3-4B receiver, replacing each \method message with another example's lowers F1 by 35 to 64 points on the held-out test splits of HotpotQA, MuSiQue and 2WikiMultiHopQA. Averaged over three training seeds, \method scores above the base sender's own text messages on every dataset and, in macro F1, above two text senders fine-tuned on the same messages, with median single-request latency \devresult{8.2} to \devresult{9.0} times lower than with 128-token text messages. New models join by training one interface each: with four senders and four receivers, the nine pairs never trained together recover 0.72 to 0.88 of the text gain on the held-out test splits when the new sender is trained with an alignment term (Section~\ref{sec:method}), and training a new sender against a fixed panel of two connected models improves its link to receivers outside the panel at matched training steps in each of four tests.

Our contributions are:
\begin{itemize}
\item \textbf{Prefill states as cross-family messages.} An encoder--reader interface turns a sender's question-conditioned prefill states into soft-token messages for a frozen receiver from another family, without message decoding and without trainable parameters inside the receiver (Section~\ref{sec:method}).
\item \textbf{Text-level quality without decoding.} Message-dependent gains above the sender's own text messages and above two text fine-tuning recipes trained on the same messages, at lower single-request latency than the sender's own text (Section~\ref{sec:results}).
\item \textbf{Adding a model at $O(1)$ training cost.} A new sender or receiver trains one model-specific interface while the connected models stay frozen, shown with four senders and four receivers; training against a fixed panel of two connected models improves links to receivers outside the panel at matched training steps (Section~\ref{sec:res-reuse}).
\end{itemize}

\section{Related Work}
\label{sec:related}

\begin{table}[t]
\centering
\caption{\textbf{Comparison with prior latent channels.} Properties of each method's reported setting
(Appendix~\ref{app:related-settings}); a cross marks a difference in design, not a defect. \emph{Evidence only at
sender}: the receiver sees the question and the message, not the evidence. \emph{No decoding}: at inference the sender
decodes neither text nor latent steps. \emph{Receiver inputs only}: a frozen receiver reached only through its input
embeddings, with no cache edits or added layers. \emph{Message control}: the paper replaces the message with another
item's, a constant or another task's. $^{c}$Concurrent work.}
\label{tab:compare}
\footnotesize
\setlength{\tabcolsep}{1.8pt}
\newcommand{\yes}{\textcolor{green!50!black}{\ding{51}}}
\newcommand{\no}{\textcolor{red!75!black}{\ding{55}}}
\newcommand{\hd}[1]{{\scriptsize\begin{tabular}[b]{@{}c@{}}#1\end{tabular}}}
\begin{tabular*}{\columnwidth}{@{\extracolsep{\fill}}l*{6}{c}@{}}
\toprule
{\scriptsize\textbf{Method}} & \hd{\textbf{Cross-}\\\textbf{family}} & \hd{\textbf{Evidence}\\\textbf{only at}\\\textbf{sender}}
 & \hd{\textbf{Question-}\\\textbf{aware}} & \hd{\textbf{No}\\\textbf{decoding}} & \hd{\textbf{Receiver}\\\textbf{inputs}\\\textbf{only}}
 & \hd{\textbf{Message}\\\textbf{control}} \\
\midrule
C2C         & \yes & \no  & \yes & \yes & \no  & \no  \\
KVComm      & \no  & \yes & \no  & \yes & \no  & \no  \\
LatentMAS   & \no  & \no  & \yes & \no  & \no  & \no  \\
Draft-KV    & \yes & \no  & \yes & \no  & \no  & \yes \\
Interlat    & \yes & \no  & \yes & \no  & \no  & \yes \\
MentorPulse & \no  & \no  & \yes & \yes & \no  & \yes \\
xRAG        & \no  & \yes & \no  & \yes & \yes & \no  \\
ARC-Encoder & \yes & \yes & \no  & \yes & \yes & \no  \\
LatComm$^{c}$ & \yes & \yes & \no & \yes & \no  & \yes \\
\midrule
\textbf{\method (ours)} & \yes & \yes & \yes & \yes & \yes & \yes \\
\bottomrule
\end{tabular*}
\end{table}

\paragraph{Latent communication between models.}
Many systems replace text messages with internal states. C2C, KVComm, XKV, LatentMAS and Draft-KV fuse, share, pool,
relay or gate KV caches into the receiver \citep{fu2026c2c,shi2026kvcomm,liu2026xkv,zou2026latentmas,wu2026draftkv};
ActComm, Interlat, SDE, ThoughtComm, XBridge, StateBridge and Vision Wormhole feed hidden states into its residual
stream, input embeddings or cross-attention
\citep{ramesh2025activations,du2026interlat,tang2025state,zheng2025thoughtcomm,yang2026xbridge,peng2026statebridge,liu2026visionwormhole};
and RecursiveMAS trains links between frozen agents of different families \citep{zou2026recursivemas}.
Concurrent work maps a sender's KV cache into a frozen receiver of another family with one mapper per ordered pair
\citep{alabdulkareem2026swat} or passes compact latent packets to the receiver
\citep{guan2026thoughtblocks,gazzaev2026hiddenmessages,wang2026jcomm}.
Some senders write no text \citep{chen2026latentguided,wang2026latentdx}; in MentorPulse a mentor's prefill states reach a
frozen student \citep{liu2026mentorpulse}.
MentorPulse is the closest to \method; its mentor and student share a model family, no information is held by one
model alone, and its memory spans thousands of slots.
Settings differ in who holds the evidence: only the sender, as here; split between the models, as in some same-model systems
\citep{rossi2026cacheback,brito2026latentagentslie,baquero2026cachemerging}; or both
(Appendix~\ref{app:related-settings}). Most of these papers report no message-substitution control, which does not imply
that one would fail.

\paragraph{Context compression and cross-family interfaces.}
xRAG \citep{xrag2024} maps a retrieved passage's embedding to one soft token of a frozen reader; we use it as a
positive control.
ARC-Encoder \citep{pilchen2026arcencoder} supports several frozen decoders through shared context representations and
receiver-specific projectors, and adds a new decoder by fitting a new projector. Its encoder reads passages without the
question.
So does the concurrent LatComm, whose fixed-size packet a frozen receiver of another family reads through added
cross-attention readers and gates, trained for each model pair \citep{lin2026latcomm}. A question-free packet can serve many
questions about one context. \method instead conditions each message on the question, reaches the receiver only through
its input embeddings, and evaluates task utility, content dependence and deployment cost.
Concurrent hub designs also train only a new model's side: LatBridge routes messages through a fixed Bridge model, so
replacing a source or target trains only its missing interface \citep{zhu2026latbridge}, and the Latent Interconnect
Protocol maps frozen protein and molecule encoders into a frozen LLM through independently trained connectors
\citep{golkar2026mindmeld}. \method extends a link between language models of different families by training only the new
model's side and scores the extension against the new pair's text route (Section~\ref{sec:res-reuse}).
MII, LatCom and CondenseFlow compress documents or agent states into a few fixed vectors
\citep{wang2026mii,zhang2026latcom,chen2026condenseflow}; \method's encoder is of this family.

\paragraph{Text-conditioned distillation and message-content controls.}
Several channels are trained so that the receiver behaves as on native or text input
\citep{castin2026kvlingo,seddik2026rest,villani2026latentport,liu2026parallelsynthesis}; \method's objective belongs to
this family.
Replacing or editing the message is an established control
\citep{du2026interlat,cheng2026latentpay,zhang2026latentchannels,liu2026mentorpulse,villani2026latentport,bao2026tflow,lin2026latcomm,gazzaev2026hiddenmessages}.
Draft-KV \citep{wu2026draftkv} finds a pairing gain of at most 0.60 points against gains of up to 15.44 in five C2C and
LatentMAS settings and builds a channel that passes this control, but its sharer decodes a draft
(its prompt-position variant: Appendix~\ref{app:related-settings}).
Text baselines in this literature are often restricted or untrained (Appendix~\ref{app:related-settings}); trained on
the same data, text narrows or reverses the gap \citep{mou2026hylat,yu2026diffmas}, so we also compare with text senders
fine-tuned on the same data (Section~\ref{sec:res-retain}).

\section{\method: Latent Messages from Prefill States}
\label{sec:method}
\subsection{Problem setting}\label{sec:setting}
Each item $i$ has a question $q_i$, evidence $c_i$ and reference answers $y_i$.
A sender model $S$ reads $(c_i, q_i)$ and produces a message $z_i$: text, a KV cache, hidden states or a few
continuous vectors. A receiver model $R$, for \method of another family, reads only $q_i$ and the message and answers.
Under this asymmetry the evidence can reach the receiver only through $z_i$.

\subsection{Design and inference}
\paragraph{Design.}
Three constraints shape \method. The sender should not decode a message token by token, so the message is built from its prefill states (Section~\ref{sec:res-latency} measures the saving). The receiver belongs to another family and stays frozen, so the message enters through its input embeddings, by way of a reader trained for that receiver; a new model then needs only its own interface (Section~\ref{sec:res-reuse}). The two models share no hidden coordinates, so training compares them in the receiver's output space: the latent message should make the receiver behave as a good written message does. Two further choices set which written message is the teacher and how the channel is trained (Section~\ref{sec:res-why}).

\paragraph{Inference.}
\method constructs its message from the sender's prefill computation. Given evidence $c$ and a question $q$, the LoRA-adapted sender processes their prompt once, producing token states $H_S$. A Perceiver-style encoder \citep{jaegle2021perceiver} compresses these states into latent slots, and a frozen receiver-specific reader converts the slots into soft-token inputs:
\[
  H_S = S_{\theta,\Delta}(c,q),\qquad Z = E_\phi(H_S),\qquad \hat{Z}_R = D_R(Z),
\]
where $\theta$ are the sender's frozen base weights and $\Delta$ its LoRA adapters. The two message operators are separate modules: $E_\phi$ is the trainable encoder, ending in a linear output projection ($512\to2560$), and $D_R$ is the frozen reader, which applies a LayerNorm with affine parameters retained from Stage~1, a linear map, and a per-vector RMS rescaling to the receiver's embedding scale. The receiver answers from these inputs and $q$, without reading $c$ (Figure~\ref{fig:method}). The sender reads the question with the evidence, so that its states can reflect what the question asks.
Written messages are capped at 128 sender tokens, and the encoder has 144 receiver slots, enough for all but \devresult{0.23}--\devresult{1.48}\% of the greedy training messages per dataset. At inference each dataset uses a fixed number $n$ of these slots, the median receiver-token length of its training messages, not an inferred per-item length. Message budgets and slot construction are detailed in Appendix~\ref{app:method-n}; model and implementation details are in Appendix~\ref{app:method}.

\subsection{Teacher selection and distillation}
\paragraph{Teacher selection.}
For each training item, the base sender without the communication adapter writes candidate reference messages from the evidence and question: its greedy message and four samples (temperature 0.7). The frozen receiver reads each candidate with the question, and the candidate under which it gives the gold answer the lowest mean negative log-likelihood becomes the reference message $m_i$ (the greedy message on ties). Because the latent message is trained to reproduce the receiver's behaviour with this reference (Equation~\ref{eq:kl}), a reference that the receiver uses better is a better target. This teacher selection replaces the greedy message for 81\% of the training items and raises the receiver's training-pool F1 with the reference message from 75.7, 44.8 and 68.3 to 87.4, 64.7 and 85.0 on HotpotQA, MuSiQue and 2WikiMultiHopQA (2Wiki; Appendix~\ref{app:bok}). Section~\ref{sec:res-why} compares it with a \emph{greedy teacher}, which always uses the greedy message; an earlier version of the recipe used that teacher (Appendix~\ref{app:greedy}).

\paragraph{Text-conditioned distillation.}
The frozen receiver processes either $m_i$ or the latent message. Let $p^{\mathrm{txt}}_{i,t}$ and $p^{\mathrm{lat}}_{i,t}$ be its next-token distributions at answer position $t$, conditioned on the same question and preceding gold answer tokens. With $Y$ the answer-token positions of a batch, we minimise
\begin{equation}
  \mathcal{L}=\frac{1}{|Y|}\sum_{(i,t)\in Y}\mathrm{KL}\big(p^{\mathrm{txt}}_{i,t}\,\big\|\,p^{\mathrm{lat}}_{i,t}\big).
  \label{eq:kl}
\end{equation}
The text route supplies a behavioural target in the receiver's output space; it does not require shared raw hidden coordinates across model families. The main objective uses no answer cross-entropy, but teacher selection, gold-answer prefixes, reader pretraining and checkpoint selection use labels. The written message is a training reference, not a task-score upper bound.

\subsection{Training recipe and cost}
\definecolor{plBlue}{HTML}{0F4D92}\definecolor{plTeal}{HTML}{42949E}\definecolor{plViolet}{HTML}{9A4D8E}
\begin{figure*}[t]
  \centering
  \begin{tikzpicture}[
      x=1cm, y=1cm, font=\footnotesize, >={Stealth[length=3.6pt]},
      cell/.style={rounded corners=1.5pt, align=center, inner sep=2pt, line width=0.55pt,
        minimum height=0.78cm},
      fz/.style={cell, draw=black!45, fill=white},
      tr/.style={cell, draw=plBlue, fill=plBlue!12},
      tag/.style={rounded corners=1pt, font=\scriptsize, inner sep=1.2pt, line width=0.5pt},
      sub/.style={font=\scriptsize, text=black!60, fill=white, inner sep=1pt},
      flow/.style={->, line width=0.6pt, black!75},
      keep/.style={->, line width=0.6pt, black!45},
      hdr/.style={font=\footnotesize\bfseries, align=center, anchor=north},
    ]
    \def\xin{3.62} \def\xs{5.62} \def\xm{8.22} \def\xr{10.68} \def\xv{12.75} \def\xt{15.55}
    \node[hdr] at (\xin,5.80) {Sender input};
    \node[hdr] at (\xs,5.80) {Sender};
    \node[hdr] at (\xm,5.80) {Message encoder};
    \node[hdr] at (\xr,5.80) {Reader};
    \node[hdr] at (\xv,5.80) {Receiver};
    \node[hdr] at (\xt,5.80) {Training target\\[-1pt]\mdseries\scriptsize $p^{\mathrm{txt}}$: receiver reads $m$ and $q$};
    \draw[black!30, line width=0.4pt] (0,4.95) -- (17.0,4.95);

    \node[anchor=west, align=left, inner sep=0pt] at (0,4.40) {\textbf{Stage 1}\\Reader pretraining\\[-1pt]{\scriptsize\color{black!55}HotpotQA, 20k items}};
    \node[align=center] (i1) at (\xin,4.40) {$c,\ q,\ m$\\[-1pt]{\scriptsize\color{black!60}teacher-forced}};
    \node[fz, minimum width=1.85cm] (s1) at (\xs,4.40) {Sender\\[-1pt]{\scriptsize\color{black!60}states at $m$}};
    \node[tr, minimum width=2.85cm] (m1) at (\xm,4.40) {Bridge network\\[-1pt]{\scriptsize\color{black!60}one vector per token of $m$}};
    \node[tr, minimum width=1.5cm] (r1) at (\xr,4.40) {Reader};
    \node[fz, minimum width=1.85cm] (v1) at (\xv,4.40) {Receiver\\[-1pt]{\scriptsize\color{black!60}+ question $q$}};
    \node[align=left, anchor=west] (t1) at (14.12,4.40) {KL at answer tokens\\[-1pt]+ hidden-state match};
    \draw[flow] (i1) -- (s1); \draw[flow] (s1) -- (m1); \draw[flow] (m1) -- (r1); \draw[flow] (r1) -- (v1); \draw[flow] (v1) -- (t1);

    \draw[black!15, line width=0.4pt] (0,3.73) -- (17.0,3.73);
    \node[anchor=west, align=left, inner sep=0pt] at (0,3.06) {\textbf{Stage 2}\\Message-conditioned\\[-1pt]{\scriptsize\color{black!55}three-dataset mixture}};
    \node[align=center] (i2) at (\xin,3.06) {$c,\ q,\ m$};
    \node[fz, minimum width=1.85cm] (s2) at (\xs,3.06) {Sender};
    \node[tag, draw=plBlue, fill=plBlue!22] at (s2.south east) [anchor=center, xshift=-12pt] {LoRA};
    \node[tr, minimum width=2.85cm] (m2) at (\xm,3.06) {Encoder\\[-1pt]{\scriptsize\color{black!60}new; states $\to$ latent slots}};
    \node[fz, minimum width=1.5cm] (r2) at (\xr,3.06) {Reader};
    \node[fz, minimum width=1.85cm] (v2) at (\xv,3.06) {Receiver\\[-1pt]{\scriptsize\color{black!60}+ question $q$}};
    \node[align=left, anchor=west] (t2) at (14.12,3.06) {KL at answer tokens};
    \draw[flow] (i2) -- (s2); \draw[flow] (s2) -- (m2); \draw[flow] (m2) -- (r2); \draw[flow] (r2) -- (v2); \draw[flow] (v2) -- (t2);
    \draw[keep] (r1.south) -- node[sub, right=1pt] {kept, frozen} (r2.north);

    \draw[black!15, line width=0.4pt] (0,2.39) -- (17.0,2.39);
    \node[anchor=west, align=left, inner sep=0pt] at (0,1.72) {\textbf{Stage 3}\\Prompt-only\\[-1pt]{\scriptsize\color{black!55}same data and target}};
    \node[align=center] (i3) at (\xin,1.72) {$c,\ q$\\[-1pt]{\scriptsize\color{black!60}paragraph order}\\[-2pt]{\scriptsize\color{black!60}shuffled}};
    \node[fz, minimum width=1.85cm] (s3) at (\xs,1.72) {Sender};
    \node[tag, draw=plBlue, fill=plBlue!22] at (s3.south east) [anchor=center, xshift=-12pt] {LoRA};
    \node[tr, minimum width=2.85cm] (m3) at (\xm,1.72) {Encoder};
    \node[fz, minimum width=1.5cm] (r3) at (\xr,1.72) {Reader};
    \node[fz, minimum width=1.85cm] (v3) at (\xv,1.72) {Receiver\\[-1pt]{\scriptsize\color{black!60}+ question $q$}};
    \node[align=left, anchor=west] (t3) at (14.12,1.72) {KL at answer tokens};
    \draw[flow] (i3) -- (s3); \draw[flow] (s3) -- (m3); \draw[flow] (m3) -- (r3); \draw[flow] (r3) -- (v3); \draw[flow] (v3) -- (t3);
    \draw[keep] (m2.south) -- node[sub, right=1pt] {init.\ from the selected Stage-2 checkpoint} (m3.north);

    \draw[black!30, line width=0.4pt] (0,1.05) -- (17.0,1.05);
    \node[anchor=west, align=left, inner sep=0pt] at (0,0.45) {\textbf{Inference}\\[-1pt]{\scriptsize\color{black!55}one prefill, no text decoded}};
    \node[align=center] (i4) at (\xin,0.45) {$c,\ q$};
    \node[fz, minimum width=1.85cm] (s4) at (\xs,0.45) {Sender};
    \node[tag, draw=black!45, fill=white] at (s4.south east) [anchor=center, xshift=-12pt] {LoRA};
    \node[fz, minimum width=2.85cm] (m4) at (\xm,0.45) {Encoder};
    \node[fz, minimum width=1.5cm] (r4) at (\xr,0.45) {Reader};
    \node[fz, minimum width=1.85cm] (v4) at (\xv,0.45) {Receiver\\[-1pt]{\scriptsize\color{black!60}+ question $q$}};
    \node[align=left, anchor=west] (t4) at (14.12,0.45) {answer};
    \draw[flow] (i4) -- (s4); \draw[flow] (s4) -- (m4); \draw[flow] (m4) -- (r4); \draw[flow] (r4) -- (v4); \draw[flow] (v4) -- (t4);

  \end{tikzpicture}
  \caption{\textbf{Training stages of \method.} Each row is one stage; blue modules are trained in it, white ones are frozen; $c$: evidence, $q$: question, $m$: message written by the base sender (training only). Stage~1 pretrains a bridge from the sender's states at the written message $m$ to receiver inputs and keeps only its reader; Stages~2 and~3 distil the receiver's answer-token distributions under $m$ (Eq.~\ref{eq:kl}), first with $m$ in the sender's input, then without it and with shuffled paragraphs, as at inference.}
  \label{fig:stages}
\end{figure*}
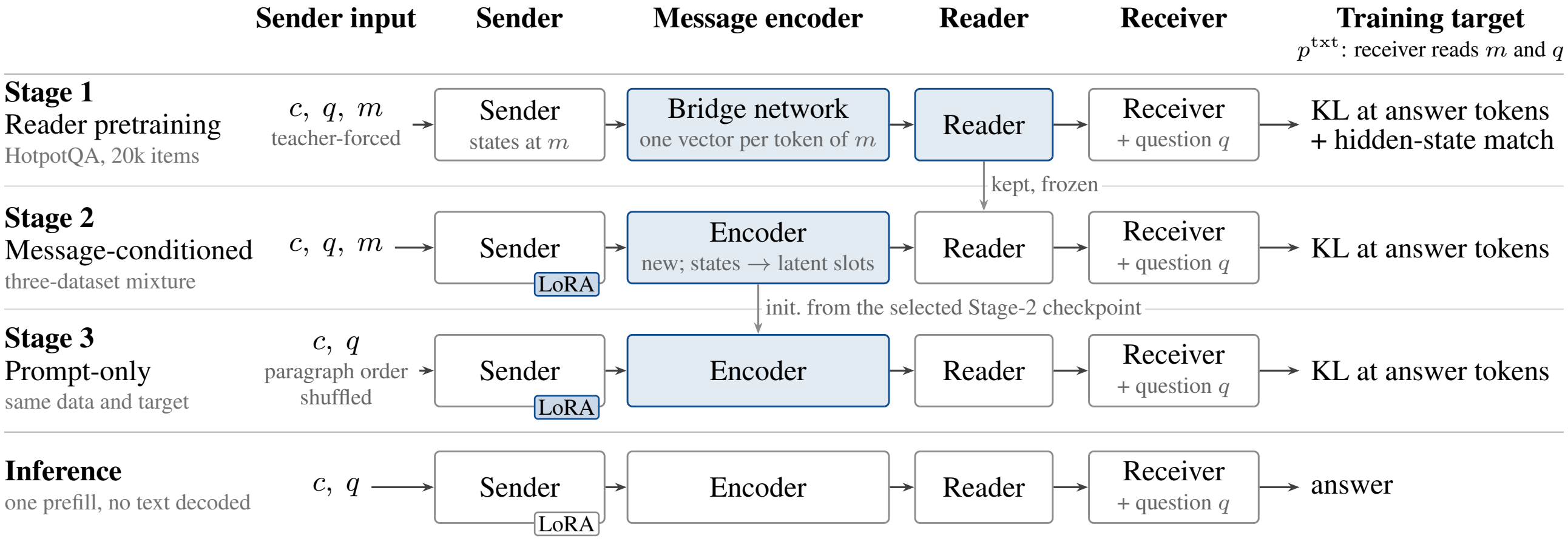

\paragraph{Training recipe.}
The full recipe uses reader pretraining followed by two stages of communication training (Stages~2 and~3; Figure~\ref{fig:stages}). %
Stage~1 pretrains a per-token bridge from the sender's written-message states to receiver inputs; \method keeps its final normalization and linear map as the frozen reader $D_R$, which gives communication training a fixed entry into the receiver's embedding space. Stages~2 and~3 train only the sender adapters and the encoder, and move from an easier task to the deployed one: with the reference message in its input, the sender first learns to pass on content it is given; without it, the sender must produce that content from the evidence alone, as at inference, and permuting the paragraphs discourages a message that depends on their order. Section~\ref{sec:res-why} tests the recipe; Appendices~\ref{app:method-stage1} and~\ref{app:method-select} describe Stage~1 and checkpoint selection.

\paragraph{Adding a model.}
A new model trains only its own side while the connected models stay frozen: a new receiver trains a reader against the frozen sending interface, and a new sender trains a LoRA adapter and, if needed, an input projection into the frozen encoder. Nothing in the recipe asks two senders' messages to agree, so a new sender's Stage~3 adds an alignment term, the squared distance between its encoder output $Z$ and the frozen Llama sender's for the same input, relative to the latter's norm: $\mathcal{L}_{\mathrm{align}}=\sum\lVert Z^{\mathrm{new}}-Z^{\mathrm{Llama}}\rVert_2^2\,/\sum\lVert Z^{\mathrm{Llama}}\rVert_2^2$. A new model can also be trained against a fixed panel of two connected partners: a panel sender adds to Stage~3 the distillation loss through a second receiver behind its frozen reader, and a panel reader is trained on two senders' messages. The panel does not grow with the number of connected models, so the cost stays $O(1)$, and inference is unchanged (Section~\ref{sec:res-reuse}).

\paragraph{Implementation and cost.}
The sender's LoRA adapter (rank 16 on the query, key, value and output projections) and the encoder hold \devresult{39.47}M
trainable parameters; the receiver and the reader stay frozen. Training uses all 77,560 pool items, in batches of 64 drawn from the
three datasets. Stage~1 takes \devresult{2.06} GPU-hours and is shared by the three seeds. Stages~2 and~3 stop early (after 7,600 and 4,400
steps for seed~0) and take \devresult{63.66} GPU-hours together on one RTX PRO 6000, including checkpoint selection. Writing and
scoring the candidates takes \devresult{9.85} RTX PRO 6000 GPU-hours; the HotpotQA samples are reused from an earlier B200 run
(Appendix~\ref{app:teacher}).

\section{Experiments on a Single Model Pair}\label{sec:results}
\subsection{Setup and evaluation}\label{sec:res-setup}\label{sec:audit}\label{sec:protocol}

\paragraph{Setup.}
The Llama$\to$Gemma pair uses Llama-3.2-3B-Instruct \citep{grattafiori2024llama3} as sender and gemma-3-4b-it \citep{gemmateam2025gemma3} as receiver; Section~\ref{sec:res-reuse} adds three senders and three receivers. %
\method trains on the pools of HotpotQA bridge, MuSiQue 2-hop and 2WikiMultiHopQA (2Wiki) \citep{yang2018hotpotqa,trivedi2022musique,ho2020twowiki}, deduplicated against evaluation items; the 20,000 labelled HotpotQA items that train Stage~1 count among the training data. Checkpoints are screened and selected on development splits, so development results are optimistic. All splits come from the datasets' public training and development files (no official test split); the held-out \emph{test splits} (the locked tests of the appendix) take no part in training or checkpoint selection (Appendix~\ref{app:splits}). Unless a seed is named, results are means over three training seeds of \method, each trained and scored on one RTX PRO 6000 GPU; test results are marked as such, and all others come from development. We call a difference significant when its 95\% paired bootstrap interval excludes zero; a non-significant difference does not establish equivalence; the intervals, per-seed values and run configurations are in Appendix~\ref{app:bok}.
\begin{table}[!tb]
\centering
\footnotesize
\setlength{\tabcolsep}{2pt}
\caption{\textbf{Main results on the held-out test splits (answer F1).} HotpotQA ($N=1{,}000$), MuSiQue (790) and 2Wiki (1,000), permuted paragraph order; Macro: unweighted mean. $\pm$: SD over three training seeds; \method, swapped: three-seed mean; other rows: single runs. SFT: the base sender with a LoRA adapter fine-tuned on \method's selected messages (rank 16 or 69) or on its own gold-reaching samples. Swapped: another item's message. Bold: column maximum.}
\label{tab:main-results}
\begin{tabular}{@{}l*{4}{r@{}l}@{}}
\toprule
Message & \multicolumn{2}{c}{HotpotQA} & \multicolumn{2}{c}{MuSiQue} & \multicolumn{2}{c}{2Wiki} & \multicolumn{2}{c@{}}{Macro} \\
\midrule
No message & 14.92 & & 9.93 & & 12.21 & & 12.36 & \\
\midrule
\multicolumn{9}{@{}l}{\emph{Text messages}} \\
Base sender & 66.01 & & 38.12 & & 51.27 & & 51.80 & \\
SFT, rank 16 & 68.87 & {\fontsize{6}{7}\selectfont$\pm$0.66} & 38.82 & {\fontsize{6}{7}\selectfont$\pm$1.54} & 55.81 & {\fontsize{6}{7}\selectfont$\pm$1.53} & 54.50 & {\fontsize{6}{7}\selectfont$\pm$0.87} \\
SFT, rank 69 & 69.31 & {\fontsize{6}{7}\selectfont$\pm$0.61} & 40.28 & {\fontsize{6}{7}\selectfont$\pm$2.05} & 60.01 & {\fontsize{6}{7}\selectfont$\pm$1.01} & 56.54 & {\fontsize{6}{7}\selectfont$\pm$1.08} \\
SFT, gold-reaching & 69.90 & & \textbf{41.18} & & 62.40 & & 57.83 & \\
\midrule
\multicolumn{9}{@{}l}{\emph{Latent messages}} \\
\method, swapped & 6.82 & & 5.72 & & 3.52 & & 5.35 & \\
\textbf{\method} & \textbf{71.11} & {\fontsize{6}{7}\selectfont$\pm$0.43} & 41.10 & {\fontsize{6}{7}\selectfont$\pm$1.18} & \textbf{64.94} & {\fontsize{6}{7}\selectfont$\pm$0.57} & \textbf{59.05} & {\fontsize{6}{7}\selectfont$\pm$0.17} \\
\bottomrule
\end{tabular}
\end{table}

\begin{figure}[t]
\centering
\includegraphics[width=\columnwidth]{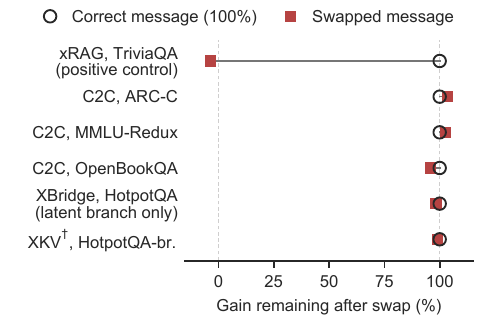}
\caption{\textbf{Task gains can survive message substitution.} For each audited configuration with a significant gain over no message, the gain with the correct message is set to 100\% and the square shows the share that remains when the message comes from another item. Tasks and metrics differ across rows; XBridge swaps only its latent branch, leaving its lexical anchors intact. $^{\dagger}$Reimplementation. All audited configurations, including those without a significant gain: Table~\ref{tab:audit-cells}.}
\label{fig:audit_swap}
\end{figure}

\paragraph{Why a swap control.}\label{sec:audit-results}
The evidence can reach the receiver only through the message (Section~\ref{sec:setting}), but a net gain alone does not show that the receiver uses the message's content: an added input can shift the
receiver's behaviour without carrying item-specific evidence. In a diagnostic audit of one
configuration each of six existing channels, with xRAG as a positive control (Appendix~\ref{app:audit-repro}), three
configurations keep 96--104\% of a significant gain over no message when the message comes from another item, whereas
xRAG loses its gain (Figure~\ref{fig:audit_swap}).

\paragraph{Measured quantities.}
We write $\varnothing$ for no message and $Q_i(m)$ for the score (F1, exact match or accuracy, 0--100) of $R(q_i, m)$
against $y_i$; $Q$ without a subscript is a mean over items.
We report two quantities.
The \emph{net gain} $Q(z) - Q(\varnothing)$ measures task improvement over the receiver answering without the evidence. The \emph{pairing effect} keeps every parameter
and the receiver's side of item $i$ fixed, and lets the sender read another item of the same dataset, $\pi(i)\neq i$:
\begin{equation}
  \dpair \;=\; \frac{1}{N}\sum_{i=1}^{N}\Big[\,Q_i(z_i) \;-\; \frac{1}{|\Pi|}\sum_{\pi\in\Pi} Q_i\big(z_{\pi(i)}\big)\Big],
  \label{eq:dpair}
\end{equation}
with $\Pi$ three donor assignments; for \method, three donors whose text messages match item $i$'s length; for the audited methods,
cyclic shifts (Appendix~\ref{app:audit-repro}). We call this
replacement the \emph{swap control} and the replacing item the \emph{donor}.
A wrong message can also harm the receiver, so a large $\dpair$ alone does not measure a useful gain; we report it next
to the net gain and the swapped score itself.

\paragraph{Gain recovery.} Relative to a specified text route $z^{\text{text}}$,
\begin{equation}
  \GR \;=\; \frac{Q(z^{\text{latent}}) - Q(\varnothing)}{Q(z^{\text{text}}) - Q(\varnothing)}.
  \label{eq:gr}
\end{equation}
For \method, $z^{\text{text}}$ is always the base sender's \emph{untrained} greedy message of at most 128 tokens, read
by the same receiver (Section~\ref{sec:method}); a trained text sender and the receiver reading the full evidence are
separate references and never the denominator. With a small or non-positive denominator the ratio is not interpreted.

\paragraph{Other controls and statistics.}
Other controls replace the message with per-dimension matched Gaussian noise or a constant vector, or change the
sender's input (gold paragraphs deleted, no evidence, paragraph order permuted).  As a reference we use the receiver reading the evidence itself ($R_{\text{full}}$).
Intervals are 95\% paired percentile bootstraps over items (10,000 resamples; Appendix~\ref{app:method-select}); the audit of other channels corrects for multiple comparisons (Appendix~\ref{app:audit-protocol}).

\subsection{Does the message carry the sender's evidence?}\label{sec:res-valid}\label{sec:res-communicate}\label{sec:res-generalize}
On the test splits, correctly paired \method messages raise the receiver's F1 far above no message on HotpotQA, MuSiQue and 2Wiki, whereas messages built from another item score below no message on every dataset (Table~\ref{tab:main-results}); the pairing effect is therefore large and significant in every seed. For seed~0, it persists on the test items that share no ID, question 13-gram or gold paragraph with the recorded training sources (Appendix~\ref{app:bok-test}). Interventions tie the gain to the evidence: removing the gold paragraphs or giving the sender only the question leaves \method at most 4.1 F1 above no message on every set and seed, and in development, matched noise and constant inputs give no comparable gain (Appendix~\ref{app:bok-test}).
On two zero-shot test sets, correct messages again outperform mismatched ones by a wide margin, significantly in every seed (Table~\ref{tab:app-bok-zs-seeds}). The two sets are SQuAD-P4 \citep{rajpurkar2016squad}, where each question comes with its gold paragraph and three other paragraphs of its article, and the TriviaQA \citep{joshi2017triviaqa} test items whose answer appears in the passage and that the receiver answers incorrectly without a message, a filtered subset rather than the whole dataset. %
On all 1,000 TriviaQA test items, the pairing effect is smaller but still significant in every seed.

\subsection{How does \method compare with text messages?}\label{sec:res-retain}\label{sec:res-references}
Averaged over its three seeds, \method scores above the base sender's greedy text messages on all three datasets (Table~\ref{tab:main-results}; mean $\GR$ 1.10 to 1.35, Table~\ref{tab:app-bok-seeds}). Each seed is significantly above text in eight of the nine seed--dataset cells; in the ninth, seed~2 on MuSiQue, the difference is not significant (Appendix~\ref{app:bok-test}). %
On the test items that share no ID, question 13-gram or gold paragraph with the training sources, seed~0 stays above text on MuSiQue and 2Wiki and shows no significant difference from it on HotpotQA's 142 such items. A recovery above one is relative to the base text route, not to the teacher: the selected teacher messages, chosen with the gold answer, score higher still in development (Appendix~\ref{app:bok}).
Text senders fine-tuned on \method's selected messages are a stronger reference than the base text route, yet on the test splits \method is above both in macro F1 (by 4.55 and 2.52; Table~\ref{tab:main-results}), with three training seeds on each side and both differences significant (Appendix~\ref{app:bok-test}); in development, at seed~0, the parameter-matched sender (rank 69, about as many trainable parameters as \method) shows no significant difference from \method (Appendix~\ref{app:bok-dev}). %
With the same teacher messages, the latent route thus matches or exceeds these two text fine-tuning recipes. A stronger text sender, rejection-sampling fine-tuned on its own samples that led the receiver to the gold answer (``SFT, gold-reaching''; Table~\ref{tab:main-results}), shows no significant difference from \method's seed~0; only a text system that additionally trains receiver-side vectors on gold answers is above it (Appendix~\ref{app:bok-text}). Continuous prefill messages therefore reach the quality of fine-tuned text senders that leave the receiver untouched without paying for autoregressive decoding (Section~\ref{sec:res-latency}). These comparisons evaluate complete training recipes, which also differ in objective, reader pretraining and compute (Appendix~\ref{app:bok-text}); they do not show that continuous messages are more expressive than text under every training recipe.
\subsection{Which parts of the recipe matter?}\label{sec:res-why}\label{sec:res-mechanism}\label{sec:res-data}
\begin{table}[t]
\centering
\footnotesize
\setlength{\tabcolsep}{3.5pt}
\caption{\textbf{Removing parts of \method} (development, seed~0): paired macro-F1 difference from the full recipe (\devresult{59.86}); $\pm$: half the width of its paired 95\% bootstrap interval (intervals in Appendix~\ref{app:ablations}).}
\label{tab:abl-main}
\begin{tabular}{lc}
\toprule
Variant & $\Delta$ macro F1 \\
\midrule
No question in the sender prompt & \devresult{$-$14.54} $\pm$ \devresult{2.43} \\
No reader pretraining (Stage~1) & \devresult{$-$2.36} $\pm$ \devresult{2.01} \\
No message-conditioned Stage~2 & \devresult{$-$1.50} $\pm$ \devresult{2.12} \\
One-stage recipe (neither stage) & \devresult{$-$2.95} $\pm$ \devresult{2.14} \\
\bottomrule
\end{tabular}
\end{table}
Teacher selection gives the largest gain, and the full recipe adds to it with either teacher (paired development comparisons at seed~0, all significant; Table~\ref{tab:app-bok-2x2}). Teacher selection decides what the messages should carry: with the selected teacher, even the one-stage recipe (one prompt-only stage, no Stage~1 or~2) scores above the full recipe with the greedy teacher. Removing one part at a time (Table~\ref{tab:abl-main}) shows that question-conditioned prefill is the main driver; removing Stage~1 lowers the score significantly, removing Stage~2 alone does not. On the test splits the one-stage recipe stays significantly below the full recipe's seed~0 and shows no significant difference from the rank-matched text sender (rank 16; Appendix~\ref{app:bok-test}), which every full-recipe seed exceeds.

\subsection{How much faster is \method than text?}\label{sec:res-latency}\label{sec:res-efficiency}
\begin{figure}[t]
\centering
\includegraphics[width=\columnwidth]{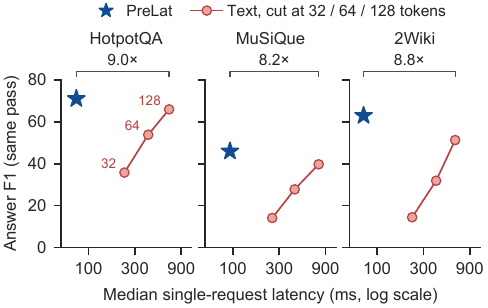}
\caption{\textbf{Answer quality versus single-request latency.} Median end-to-end latency of batch-1 requests (log scale) against the
F1 of the same timed pass, on the same development items (800, 251 and 500; seed~0; RTX PRO 6000). Circles: the base sender's
text messages cut at 32, 64 and 128 tokens. Brackets: latency of 128-token text over \method's. The 32- and 64-token points are
from a second run (Appendix~\ref{app:bok-latency}).}
\label{fig:latency_bok}
\end{figure}

Figure~\ref{fig:latency_bok} places each route by its median single-request (batch-1) latency, timed from sender input to the receiver's answer on one RTX PRO 6000, and by the F1 of the same timed pass. On every dataset \method is both faster and more accurate than the base sender's 128-token text messages, with \devresult{8.2} to \devresult{9.0} times lower latency, because it replaces up to 128 sequential decoding steps with a single sender prefill and one encoder pass. Truncating the text messages to 32 or 64 tokens does not close the gap: they remain slower than \method and score lower (Appendix~\ref{app:bok-latency}). Across 32 to 144 active slots, \method's median latency varies by less than \devresult{2}~ms, because our fixed-capacity implementation always computes all 144 slots.

Two system boundaries merit noting (Table~\ref{tab:app-bok-latency-rfull}). First, in our implementation the text route runs entirely in vLLM, whereas \method's sender and encoder run as unoptimised eager Hugging Face code; the single-request speedup does not carry over to batched whole-queue throughput, where \method is within \devresult{6.2}\% of text. \method's measured advantage is therefore in interactive single-request latency, which matters in sequential multi-agent workflows; a throughput gain would need the encoder integrated into the serving engine. Second, passing the full raw evidence to the receiver ($R_{\text{full}}$, which breaks the sender-only evidence constraint) is \devresult{11}--\devresult{17}\% faster per request than \method but scores lower on every dataset: the frozen receiver answers better from the sender's message than from the raw multi-hop evidence.

\section{Adding Models at $O(1)$ Training Cost}\label{sec:res-reuse}
Adding a sender or a receiver trains one interface while the others stay frozen (Section~\ref{sec:method}): an $O(1)$ training cost in the number of connected models, with model size, training data and adaptation protocol held fixed (Table~\ref{tab:model-grid}; Appendix~\ref{app:bok-reuse}).
\begin{table}[t]
\centering
\footnotesize
\setlength{\tabcolsep}{5pt}
\caption{\textbf{Macro $\GR$ of the scored sender--receiver combinations} (one seed each; relative to each pair's own text route). Upright: directly trained pairs, development. \emph{Italic}: composed links (never trained together), sender with the alignment term, held-out test splits (one look; Table~\ref{tab:app-bok-links-locked}).}
\label{tab:model-grid}
\begin{tabular}{lcccc}
\toprule
\multicolumn{1}{r}{Receiver} & Gemma-3 & Mistral & Llama-3.2 & OLMo-3 \\[-1.5pt]
Sender & 4B & 7B & 3B & 7B \\
\midrule
Llama-3.2-3B & \devresult{1.19} & \devresult{1.12} & \devresult{1.21} & \devresult{1.17} \\
Phi-4-mini & \devresult{1.10} & \emph{0.84} & \emph{0.87} & \emph{0.87} \\
Gemma-3-4B & \devresult{1.21} & \emph{0.88} & \emph{0.87} & \emph{0.84} \\
Falcon3-3B & \devresult{1.12} & \emph{0.86} & \emph{0.72} & \emph{0.72} \\
\bottomrule
\end{tabular}
\end{table}

\paragraph{Adding one model.} A new receiver trains only a linear reader: Mistral-7B-Instruct-v0.3 (\citealp{jiang2023mistral}; \devresult{10.5}M parameters, \devresult{11.2} GPU hours), Llama-3.2-3B-Instruct (\devresult{7.9}M) and Olmo-3-7B-Instruct (\citealp{teamolmo2025olmo3}; \devresult{10.5}M). The new senders are Phi-4-mini \citep{abouelenin2025phi4mini}, gemma-3-4b-it and Falcon3-3B-Instruct \citep{falconteam2024falcon3}. Each directly trained pair beats its text route (Table~\ref{tab:model-grid}, first row and column), with positive pairing throughout.

\paragraph{Composed links.} A new sender can be linked to a reader that was trained with the Llama sender only. Each side was trained, but no training step used the two together; we call such a pair a \emph{composed link}. Linked in this way, the three new senders keep positive pairing on every dataset and recover \devresult{0.50}--\devresult{0.76} of the text gain on the seven links scored in development. %
With the alignment term (Section~\ref{sec:method}), they recover 0.72--0.88 on the nine links scored on the test splits (italic cells of Table~\ref{tab:model-grid}), with significantly positive pairing on every link (Table~\ref{tab:app-bok-links-locked}); in development, on the seven links also scored without the term, the matched-step gain is \devresult{0.08}--\devresult{0.27}, significant on every link.

\paragraph{Training against a panel.} A sender trained against a panel (Section~\ref{sec:method}) is read better by receivers outside its panel. At matched training steps the gain is \devresult{0.07}--\devresult{0.19} and significant in each of four tests; between the selected checkpoints, three of the four gains are significant. On the test splits each of the four panel senders' composed links is above that of the sender with the alignment term (e.g.\ Falcon$\to$Llama 0.81 versus 0.72; not tested pairwise). A panel reader helps in some cells: Phi$\to$Llama reaches 0.98 on the test splits with the panel sender, and on Mistral the single-receiver sender's link rises, with no significant gain on a panel sender. No link to a training partner drops (Appendix~\ref{app:bok-panel}).

\paragraph{Where the gap remains.} On the test splits, composed links remain weakest on MuSiQue: with the alignment term they recover 0.77--1.10 of the text gain on HotpotQA and 2Wiki, but 0.35--0.82 on MuSiQue (0.48--0.85 in the panel cells). Where we also train a pair directly (Phi$\to$Mistral), the composed link using both panels still trails the directly trained pair on every dataset, in development (macro \devresult{0.97} versus \devresult{1.13}, a significant difference; Table~\ref{tab:app-bok-panel-steps}) and on the test splits (0.96 versus 1.09, not tested pairwise; Tables~\ref{tab:app-bok-links-locked} and~\ref{tab:app-bok-pairpm}). While $\mathcal{L}_{\mathrm{align}}$ preserves the $O(1)$ per-model training cost, it introduces a canonical anchor, the frozen Llama sender, whose representations could limit much stronger future senders; panel training ties a new interface to more than one partner. All results in this section have one seed; apart from the test values of the fifteen composed links, they come from the development split used for checkpoint selection, although no composed link takes part in selection. This shows that adding a model at $O(1)$ training cost is feasible, not a scaling law.

\section{Limitations and Conclusion}
\label{sec:limits}

\paragraph{Limitations.}
(i)~\emph{Evaluation.} The test splits cover Llama$\to$Gemma (three seeds), the directly trained Phi$\to$Mistral pair and the fifteen composed links of Section~\ref{sec:res-reuse} (one seed, one look each); they were used before for an earlier recipe (Appendix~\ref{app:greedy}), and for one seed MuSiQue shows no significant difference from text. All other results come from development splits that took part in checkpoint selection, and the added models, panel training, the latency measurement and the ablations have one seed. In one seed, \method transfers weakly to numerical, yes/no and biomedical questions; training on two such sets reaches text level on them without lowering the original sets (Appendix~\ref{app:bok-tasks}). (ii)~\emph{Supervision.} Teacher selection, the objective's gold-answer positions, Stage~1 and checkpoint selection use labels, and supporting paragraphs can overlap training sources beyond the checks we ran. (iii)~\emph{Scope of comparisons.} Text comparisons concern complete training recipes (Section~\ref{sec:res-retain}); the efficiency gain is single-request latency on one GPU type, not batched throughput (Section~\ref{sec:res-latency}). (iv)~\emph{Fidelity and composition.} When the gold answer in the sender's evidence is replaced by a counterfactual of the same kind, the receiver outputs the edited string less often with \method than with text messages (18.96\% versus 26.00\% of test items, three-seed mean; Table~\ref{tab:app-bok-zs-seeds}), so applications that must pass edits on verbatim should keep a text fallback; and composed links trail a directly trained pair, most on MuSiQue (Section~\ref{sec:res-reuse}).

\paragraph{Conclusion.}
\method constructs cross-family messages for question-conditioned, evidence-grounded information transfer directly from a sender's prefill states, without decoding, for a frozen receiver that never sees the evidence. On held-out test splits, the Llama$\to$Gemma receiver's gain depends on correctly paired evidence, exceeds the base sender's own text (three-seed mean) and matches or exceeds two text fine-tuning recipes trained on the same messages, at \devresult{8.2}--\devresult{9.0} times lower single-request latency in development. A new model joins by training one model-specific interface, and the nine pairs never trained together recover 0.72--0.88 of the text gain on these splits. Prefill states are thus fast, reusable messages for what one model read about a question; verbatim edits still favour text.

\label{end-of-main}%
\section*{Impact Statement}
This paper studies how language models can pass information to each other through continuous vectors instead of
text, and how to check whether such a channel transmits anything.
People cannot read such messages, so systems that communicate this way are harder to oversee than systems that exchange
text; training a latent link has been shown to raise harmful
compliance relative to text \citep{huzaifa2026safety}, latent handoffs can be attacked
\citep{wang2026latentattack,brito2026latentagentslie}, and shared KV caches can leak agents' inputs \citep{asif2026lcguard}.
We have not tested whether our messages leak the sender's private evidence.
Passing the swap control shows that the receiver's output depends on correctly paired messages, but it does not reveal
what the messages contain, so where oversight or privacy matters we suggest keeping a text route or another way to inspect the
messages.
Our experiments use public benchmarks and publicly released models.

\bibliography{references,refs_v2_related,refs_v2_datasets}

\begin{thebibliography}{63}
\providecommand{\natexlab}[1]{#1}
\providecommand{\url}[1]{\texttt{#1}}
\expandafter\ifx\csname urlstyle\endcsname\relax
  \providecommand{\doi}[1]{doi: #1}\else
  \providecommand{\doi}{doi: \begingroup \urlstyle{rm}\Url}\fi

\bibitem[Abouelenin et~al.(2025)Abouelenin, Ashfaq, Atkinson, Awadalla,
  et~al.]{abouelenin2025phi4mini}
Abouelenin, A., Ashfaq, A., Atkinson, A., Awadalla, H., et~al.
\newblock Phi-4-mini technical report: Compact yet powerful multimodal language
  models via mixture-of-{LoRAs}.
\newblock \emph{arXiv preprint arXiv:2503.01743}, 2025.

\bibitem[Alabdulkareem et~al.(2026)Alabdulkareem, Tenison, Zhang, Zhu, Katz,
  and Gutfreund]{alabdulkareem2026swat}
Alabdulkareem, A., Tenison, I., Zhang, Y., Zhu, Y., Katz, B., and Gutfreund, D.
\newblock Swarm telepathy: Prefill-free {KV}-cache transfer across families.
\newblock arXiv preprint arXiv:2610.15095, 2026.
\newblock URL \url{https://arxiv.org/abs/2610.15095}.

\bibitem[Asif et~al.(2026)Asif, Amiri, Abbas, Sattigeri, and
  Ramamurthy]{asif2026lcguard}
Asif, S., Amiri, M.~M., Abbas, M., Sattigeri, P., and Ramamurthy, K.~N.
\newblock {LCGuard}: Latent communication guard for safe {KV} sharing in
  multi-agent systems.
\newblock arXiv preprint arXiv:2605.22786, 2026.
\newblock URL \url{https://arxiv.org/abs/2605.22786}.

\bibitem[Bao et~al.(2026)Bao, Wang, Wang, Wang, Wang, and Shang]{bao2026tflow}
Bao, W., Wang, H., Wang, J., Wang, Z., Wang, K., and Shang, Y.
\newblock Good agentic friends do not just give verbal advice: They can update
  your weights.
\newblock arXiv preprint arXiv:2605.13839, 2026.
\newblock URL \url{https://arxiv.org/abs/2605.13839}.

\bibitem[Baquero \& Brito(2026)Baquero and Brito]{baquero2026cachemerging}
Baquero, C. and Brito, L.
\newblock Cache merging as a convergent replicated state for multi-agent latent
  reasoning.
\newblock arXiv preprint arXiv:2607.01308, 2026.
\newblock URL \url{https://arxiv.org/abs/2607.01308}.

\bibitem[Brito \& Baquero(2026)Brito and Baquero]{brito2026latentagentslie}
Brito, L. and Baquero, C.
\newblock When latent agents lie: {KV}-cache integrity in multi-agent {LLM}
  collaboration.
\newblock arXiv preprint arXiv:2606.28958, 2026.
\newblock URL \url{https://arxiv.org/abs/2606.28958}.

\bibitem[Castin et~al.(2026)Castin, Sakamoto, Filippova, Monteiro, Cuturi, and
  Ablin]{castin2026kvlingo}
Castin, V., Sakamoto, K., Filippova, A., Monteiro, J., Cuturi, M., and Ablin,
  P.
\newblock {KV-Lingo}: Learning {KV}-cache translators with distillation.
\newblock arXiv preprint arXiv:2609.32610, 2026.
\newblock URL \url{https://arxiv.org/abs/2609.32610}.

\bibitem[Chen et~al.(2026{\natexlab{a}})Chen, Yang, Wang, Yan, Wang, Liang, and
  Hao]{chen2026latentguided}
Chen, H., Yang, L., Wang, J., Yan, J., Wang, Z., Liang, X., and Hao, J.
\newblock Latent-guided reasoning: Empowering small {LLMs} with large-model
  thinking.
\newblock In \emph{International Conference on Learning Representations},
  2026{\natexlab{a}}.
\newblock URL \url{https://openreview.net/forum?id=jqGWLxbghD}.

\bibitem[Chen et~al.(2026{\natexlab{b}})Chen, Wu, Zhao, and
  Fan]{chen2026condenseflow}
Chen, X., Wu, F., Zhao, J., and Fan, Y.
\newblock {CondenseFlow}: Scalable latent space collaboration via semantic
  compression for multi-agent systems.
\newblock In \emph{Findings of the Association for Computational Linguistics:
  {ACL} 2026}, pp.\  13694--13712. Association for Computational Linguistics,
  2026{\natexlab{b}}.
\newblock \doi{10.18653/v1/2026.findings-acl.669}.
\newblock URL \url{https://aclanthology.org/2026.findings-acl.669/}.

\bibitem[Cheng et~al.(2026)Cheng, Das, and Ramnath]{cheng2026latentpay}
Cheng, J., Das, S., and Ramnath, R.
\newblock When does latent communication pay? {A} causal audit of relayed {KV}
  caches in multi-agent {LLM}s.
\newblock \emph{arXiv preprint arXiv:2608.04893}, 2026.
\newblock URL \url{https://arxiv.org/abs/2608.04893}.

\bibitem[Cheng et~al.(2024)Cheng, Wang, Zhang, Ge, Chen, Wei, Zhang, and
  Zhao]{xrag2024}
Cheng, X., Wang, X., Zhang, X., Ge, T., Chen, S.-Q., Wei, F., Zhang, H., and
  Zhao, D.
\newblock {xRAG}: Extreme context compression for retrieval-augmented
  generation with one token.
\newblock In \emph{Advances in Neural Information Processing Systems}, 2024.
\newblock URL
  \url{https://proceedings.neurips.cc/paper_files/paper/2024/hash/c5cf13bfd3762821ef7607e63ee90075-Abstract.html}.

\bibitem[Clark et~al.(2018)Clark, Cowhey, Etzioni, Khot, Sabharwal, Schoenick,
  and Tafjord]{clark2018arc}
Clark, P., Cowhey, I., Etzioni, O., Khot, T., Sabharwal, A., Schoenick, C., and
  Tafjord, O.
\newblock Think you have solved question answering? {T}ry {ARC}, the {AI2}
  reasoning challenge.
\newblock \emph{arXiv preprint arXiv:1803.05457}, 2018.

\bibitem[Cobbe et~al.(2021)Cobbe, Kosaraju, Bavarian, Chen, Jun, Kaiser,
  Plappert, Tworek, Hilton, Nakano, Hesse, and Schulman]{cobbe2021gsm8k}
Cobbe, K., Kosaraju, V., Bavarian, M., Chen, M., Jun, H., Kaiser, L., Plappert,
  M., Tworek, J., Hilton, J., Nakano, R., Hesse, C., and Schulman, J.
\newblock Training verifiers to solve math word problems.
\newblock \emph{arXiv preprint arXiv:2110.14168}, 2021.

\bibitem[Du et~al.(2024)Du, Li, Torralba, Tenenbaum, and
  Mordatch]{du2024multiagentdebate}
Du, Y., Li, S., Torralba, A., Tenenbaum, J.~B., and Mordatch, I.
\newblock Improving factuality and reasoning in language models through
  multiagent debate.
\newblock In \emph{Proceedings of the 41st International Conference on Machine
  Learning}, 2024.

\bibitem[Du et~al.(2026)Du, Wang, Bai, Cao, Zhu, Cheng, Zheng, Chen, and
  Ying]{du2026interlat}
Du, Z., Wang, R., Bai, H., Cao, Z., Zhu, X., Cheng, Y., Zheng, B., Chen, W.,
  and Ying, H.
\newblock Enabling agents to communicate entirely in latent space.
\newblock In \emph{Proceedings of the 64th Annual Meeting of the Association
  for Computational Linguistics (Volume 1: Long Papers)}, pp.\  27106--27129,
  2026.
\newblock \doi{10.18653/v1/2026.acl-long.1248}.

\bibitem[{Falcon-LLM Team}(2024)]{falconteam2024falcon3}
{Falcon-LLM Team}.
\newblock The {Falcon} 3 family of open models.
\newblock Technology Innovation Institute,
  \url{https://huggingface.co/blog/falcon3}, 2024.

\bibitem[Fu et~al.(2026)Fu, Min, Zhang, Yan, Dai, Ouyang, and Wang]{fu2026c2c}
Fu, T., Min, Z., Zhang, H., Yan, J., Dai, G., Ouyang, W., and Wang, Y.
\newblock Cache-to-cache: Direct semantic communication between large language
  models.
\newblock In \emph{International Conference on Learning Representations}, 2026.
\newblock URL \url{https://openreview.net/forum?id=LeatkxrBCi}.

\bibitem[Gazzaev et~al.(2026)Gazzaev, Gavrilov, Muravyov, and
  Makarov]{gazzaev2026hiddenmessages}
Gazzaev, A.-B., Gavrilov, A., Muravyov, S., and Makarov, I.
\newblock Hidden messages between diffusion language model agents: Causal
  evidence for latent communication.
\newblock arXiv preprint arXiv:2610.28905, 2026.
\newblock URL \url{https://arxiv.org/abs/2610.28905}.

\bibitem[Gema et~al.(2025)Gema, Leang, Hong, Devoto, Mancino, Saxena, He, Zhao,
  Du, Ghasemi~Madani, Barale, McHardy, Harris, Kaddour, Van~Krieken, and
  Minervini]{gema2025mmluredux}
Gema, A.~P., Leang, J. O.~J., Hong, G., Devoto, A., Mancino, A. C.~M., Saxena,
  R., He, X., Zhao, Y., Du, X., Ghasemi~Madani, M.~R., Barale, C., McHardy, R.,
  Harris, J., Kaddour, J., Van~Krieken, E., and Minervini, P.
\newblock Are we done with {MMLU}?
\newblock In \emph{Proceedings of the 2025 Conference of the Nations of the
  Americas Chapter of the Association for Computational Linguistics: Human
  Language Technologies (Volume 1: Long Papers)}, pp.\  5069--5096, 2025.

\bibitem[{Gemma Team}(2025)]{gemmateam2025gemma3}
{Gemma Team}.
\newblock Gemma 3 technical report.
\newblock \emph{arXiv preprint arXiv:2503.19786}, 2025.

\bibitem[Golkar et~al.(2026)Golkar, Kovalic, and Ho]{golkar2026mindmeld}
Golkar, S., Kovalic, J., and Ho, S.
\newblock {AI} mindmeld: A latent interconnect protocol.
\newblock arXiv preprint arXiv:2610.30215, 2026.
\newblock URL \url{https://arxiv.org/abs/2610.30215}.

\bibitem[Grattafiori et~al.(2024)Grattafiori, Dubey,
  et~al.]{grattafiori2024llama3}
Grattafiori, A., Dubey, A., et~al.
\newblock The {Llama} 3 herd of models.
\newblock \emph{arXiv preprint arXiv:2407.21783}, 2024.

\bibitem[Guan et~al.(2026)Guan, Liu, Ye, and Tian]{guan2026thoughtblocks}
Guan, Z., Liu, X., Ye, H., and Tian, Z.
\newblock Thought blocks: Non-autoregressive latent communication for
  multi-agent systems via trajectory-to-state compilation.
\newblock arXiv preprint arXiv:2610.23056, 2026.
\newblock URL \url{https://arxiv.org/abs/2610.23056}.

\bibitem[Hendrycks et~al.(2021)Hendrycks, Burns, Basart, Zou, Mazeika, Song,
  and Steinhardt]{hendrycks2021mmlu}
Hendrycks, D., Burns, C., Basart, S., Zou, A., Mazeika, M., Song, D., and
  Steinhardt, J.
\newblock Measuring massive multitask language understanding.
\newblock In \emph{International Conference on Learning Representations}, 2021.

\bibitem[Ho et~al.(2020)Ho, Duong~Nguyen, Sugawara, and Aizawa]{ho2020twowiki}
Ho, X., Duong~Nguyen, A.-K., Sugawara, S., and Aizawa, A.
\newblock Constructing a multi-hop {QA} dataset for comprehensive evaluation of
  reasoning steps.
\newblock In \emph{Proceedings of the 28th International Conference on
  Computational Linguistics}, pp.\  6609--6625, 2020.

\bibitem[Hu et~al.(2022)Hu, Shen, Wallis, Allen-Zhu, Li, Wang, Wang, and
  Chen]{hu2022lora}
Hu, E.~J., Shen, Y., Wallis, P., Allen-Zhu, Z., Li, Y., Wang, S., Wang, L., and
  Chen, W.
\newblock {LoRA}: Low-rank adaptation of large language models.
\newblock In \emph{International Conference on Learning Representations}, 2022.

\bibitem[Huzaifa et~al.(2026)Huzaifa, Mavali, and
  Eisenhofer]{huzaifa2026safety}
Huzaifa, M., Mavali, S., and Eisenhofer, T.
\newblock Safety of latent communication in multi-agent systems.
\newblock arXiv preprint arXiv:2609.39788, 2026.
\newblock URL \url{https://arxiv.org/abs/2609.39788}.

\bibitem[Jaegle et~al.(2021)Jaegle, Gimeno, Brock, Vinyals, Zisserman, and
  Carreira]{jaegle2021perceiver}
Jaegle, A., Gimeno, F., Brock, A., Vinyals, O., Zisserman, A., and Carreira, J.
\newblock Perceiver: General perception with iterative attention.
\newblock In \emph{Proceedings of the 38th International Conference on Machine
  Learning}, volume 139 of \emph{Proceedings of Machine Learning Research},
  pp.\  4651--4664, 2021.

\bibitem[Jiang et~al.(2023)Jiang, Sablayrolles, Mensch, Bamford, Chaplot,
  de~las Casas, Bressand, Lengyel, Lample, Saulnier, Lavaud, Lachaux, Stock,
  Le~Scao, Lavril, Wang, Lacroix, and El~Sayed]{jiang2023mistral}
Jiang, A.~Q., Sablayrolles, A., Mensch, A., Bamford, C., Chaplot, D.~S., de~las
  Casas, D., Bressand, F., Lengyel, G., Lample, G., Saulnier, L., Lavaud,
  L.~R., Lachaux, M.-A., Stock, P., Le~Scao, T., Lavril, T., Wang, T., Lacroix,
  T., and El~Sayed, W.
\newblock Mistral {7B}.
\newblock \emph{arXiv preprint arXiv:2310.06825}, 2023.

\bibitem[Joshi et~al.(2017)Joshi, Choi, Weld, and
  Zettlemoyer]{joshi2017triviaqa}
Joshi, M., Choi, E., Weld, D., and Zettlemoyer, L.
\newblock {TriviaQA}: A large scale distantly supervised challenge dataset for
  reading comprehension.
\newblock In \emph{Proceedings of the 55th Annual Meeting of the Association
  for Computational Linguistics (Volume 1: Long Papers)}, pp.\  1601--1611,
  2017.

\bibitem[Lin et~al.(2026)Lin, Liu, Yu, and Zhao]{lin2026latcomm}
Lin, H., Liu, J., Yu, T., and Zhao, W.
\newblock {LatComm}: Reusable context compression for latent communication
  between large language models.
\newblock arXiv preprint arXiv:2610.26840, 2026.
\newblock URL \url{https://arxiv.org/abs/2610.26840}.

\bibitem[Liu et~al.(2026{\natexlab{a}})Liu, Zhang, Jia, Kan, and
  Wang]{liu2026xkv}
Liu, J., Zhang, Q., Jia, Y., Kan, Z., and Wang, S.
\newblock Dual-cache latent space communication between heterogeneous language
  models.
\newblock \emph{arXiv preprint arXiv:2608.20617}, 2026{\natexlab{a}}.
\newblock URL \url{https://arxiv.org/abs/2608.20617}.

\bibitem[Liu et~al.(2026{\natexlab{b}})Liu, Li, Fu, Wang, Xia, Li, Yan, and
  Li]{liu2026parallelsynthesis}
Liu, S., Li, M., Fu, D., Wang, H., Xia, Y., Li, H., Yan, H., and Li, P.
\newblock Towards direct latent-space synthesis for parallel branches in
  {LLM}-agent workflows.
\newblock In \emph{Advances in Neural Information Processing Systems},
  2026{\natexlab{b}}.
\newblock URL \url{https://arxiv.org/abs/2606.14672}.

\bibitem[Liu et~al.(2026{\natexlab{c}})Liu, Zhang, Yu, Xiong, He, Wu, Jung,
  Fredrikson, Wang, and Gao]{liu2026visionwormhole}
Liu, X., Zhang, R., Yu, W., Xiong, S., He, L., Wu, F., Jung, H., Fredrikson,
  M., Wang, X., and Gao, J.
\newblock The vision wormhole: Latent-space communication in heterogeneous
  multi-agent systems.
\newblock \emph{arXiv preprint arXiv:2602.15382}, 2026{\natexlab{c}}.
\newblock URL \url{https://arxiv.org/abs/2602.15382}.

\bibitem[Liu et~al.(2026{\natexlab{d}})Liu, Li, Qiu, Kong, and
  Kalnis]{liu2026mentorpulse}
Liu, Z., Li, G., Qiu, C., Kong, W., and Kalnis, P.
\newblock {MentorPulse}: Refreshing cross-model latent guidance for long-form
  generation.
\newblock arXiv preprint arXiv:2608.20927, 2026{\natexlab{d}}.
\newblock URL \url{https://arxiv.org/abs/2608.20927}.

\bibitem[Mihaylov et~al.(2018)Mihaylov, Clark, Khot, and
  Sabharwal]{mihaylov2018openbookqa}
Mihaylov, T., Clark, P., Khot, T., and Sabharwal, A.
\newblock Can a suit of armor conduct electricity? {A} new dataset for open
  book question answering.
\newblock In \emph{Proceedings of the 2018 Conference on Empirical Methods in
  Natural Language Processing}, pp.\  2381--2391, 2018.

\bibitem[Mou et~al.(2026)Mou, Wang, Li, He, and Wei]{mou2026hylat}
Mou, X., Wang, S., Li, Z., He, Y., and Wei, Z.
\newblock {HyLaT}: Efficient multi-agent communication via hybrid latent-text
  protocol.
\newblock In \emph{Proceedings of the 2026 Conference on Empirical Methods in
  Natural Language Processing}. Association for Computational Linguistics,
  2026.
\newblock URL \url{https://arxiv.org/abs/2605.25421}.

\bibitem[Peng et~al.(2026)Peng, Zhang, Wang, and Aletras]{peng2026statebridge}
Peng, Y., Zhang, D.~C., Wang, X., and Aletras, N.
\newblock {StateBridge}: Training-free hidden-state alignment for latent
  communication in {LLM} multi-agent systems.
\newblock In \emph{Conference on Language Modeling (COLM)}, 2026.
\newblock URL \url{https://arxiv.org/abs/2608.13317}.

\bibitem[Pilchen et~al.(2026)Pilchen, Grave, and
  P{\'e}rez]{pilchen2026arcencoder}
Pilchen, H., Grave, E., and P{\'e}rez, P.
\newblock {ARC-Encoder}: learning compressed text representations for large
  language models.
\newblock \emph{Transactions on Machine Learning Research}, 2026.
\newblock URL \url{https://openreview.net/forum?id=lU1P9dsqfn}.

\bibitem[Rajpurkar et~al.(2016)Rajpurkar, Zhang, Lopyrev, and
  Liang]{rajpurkar2016squad}
Rajpurkar, P., Zhang, J., Lopyrev, K., and Liang, P.
\newblock {SQuAD}: 100,000+ questions for machine comprehension of text.
\newblock In \emph{Proceedings of the 2016 Conference on Empirical Methods in
  Natural Language Processing}, pp.\  2383--2392, 2016.

\bibitem[Ramesh \& Li(2025)Ramesh and Li]{ramesh2025activations}
Ramesh, V. and Li, K.
\newblock Communicating activations between language model agents.
\newblock In \emph{Proceedings of the 42nd International Conference on Machine
  Learning}, volume 267 of \emph{Proceedings of Machine Learning Research},
  pp.\  51094--51116. PMLR, 2025.

\bibitem[Rossi et~al.(2026)Rossi, Raghunath, Xuan, Zhang, and
  Wu]{rossi2026cacheback}
Rossi, M., Raghunath, P., Xuan, H., Zhang, Y., and Wu, E.
\newblock Receiver-conditioned latent communication gives 94\% {CacheBack}.
\newblock arXiv preprint arXiv:2609.32046, 2026.
\newblock URL \url{https://arxiv.org/abs/2609.32046}.

\bibitem[Seddik \& Fard(2026)Seddik and Fard]{seddik2026rest}
Seddik, F. and Fard, F.
\newblock Principled thoughts for latent recursive {LLM} systems.
\newblock arXiv preprint arXiv:2609.36159, 2026.
\newblock URL \url{https://arxiv.org/abs/2609.36159}.

\bibitem[Shi et~al.(2026)Shi, Chiesa, Maguire~Jr., and Kostic]{shi2026kvcomm}
Shi, X., Chiesa, M., Maguire~Jr., G.~Q., and Kostic, D.
\newblock {KVComm}: Enabling efficient {LLM} communication through selective
  {KV} sharing.
\newblock In \emph{International Conference on Learning Representations}, 2026.

\bibitem[Shridhar et~al.(2021)Shridhar, Yuan, C{\^o}t{\'e}, Bisk, Trischler,
  and Hausknecht]{shridhar2021alfworld}
Shridhar, M., Yuan, X., C{\^o}t{\'e}, M.-A., Bisk, Y., Trischler, A., and
  Hausknecht, M.
\newblock {ALFWorld}: Aligning text and embodied environments for interactive
  learning.
\newblock In \emph{International Conference on Learning Representations}, 2021.

\bibitem[Tang et~al.(2025)Tang, Su, Zhou, Liu, Zhang, Ma, and
  Ai]{tang2025state}
Tang, Y., Su, W., Zhou, Y., Liu, Y., Zhang, M., Ma, S., and Ai, Q.
\newblock Augmenting multi-agent communication with state delta trajectory.
\newblock In \emph{Proceedings of the 2025 Conference on Empirical Methods in
  Natural Language Processing}, pp.\  10219--10240, 2025.
\newblock \doi{10.18653/v1/2025.emnlp-main.518}.

\bibitem[{Team Olmo}(2025)]{teamolmo2025olmo3}
{Team Olmo}.
\newblock Olmo 3.
\newblock \emph{arXiv preprint arXiv:2512.13961}, 2025.

\bibitem[Trivedi et~al.(2022)Trivedi, Balasubramanian, Khot, and
  Sabharwal]{trivedi2022musique}
Trivedi, H., Balasubramanian, N., Khot, T., and Sabharwal, A.
\newblock {MuSiQue}: Multihop questions via single-hop question composition.
\newblock \emph{Transactions of the Association for Computational Linguistics},
  10:\penalty0 539--554, 2022.

\bibitem[Villani(2026)]{villani2026latentport}
Villani, S.~P.
\newblock {LatentPort}: Beyond {KV} cache -- cross-model transfer of recurrent
  memory in hybrid language models: A {4B}-to-{9B} hybrid-state handoff without
  target prefix replay.
\newblock arXiv preprint arXiv:2609.25053, 2026.
\newblock URL \url{https://arxiv.org/abs/2609.25053}.

\bibitem[Wang et~al.(2026{\natexlab{a}})Wang, Huang, Sun, Wei, and
  Wu]{wang2026latentattack}
Wang, C., Huang, R., Sun, J., Wei, L., and Wu, Y.
\newblock Out of sight, not out of mind: Unveiling latent attack in
  latent-based multi-agent systems.
\newblock arXiv preprint arXiv:2605.28214, 2026{\natexlab{a}}.
\newblock URL \url{https://arxiv.org/abs/2605.28214}.

\bibitem[Wang et~al.(2026{\natexlab{b}})Wang, Wang, Seneviratne, Chen, Xia,
  Wang, and Halgamuge]{wang2026jcomm}
Wang, X., Wang, W., Seneviratne, S., Chen, K., Xia, Y., Wang, P., and
  Halgamuge, S.
\newblock {J-Comm}: Jacobian-guided latent communication between {LLM} agents.
\newblock arXiv preprint arXiv:2610.32871, 2026{\natexlab{b}}.
\newblock URL \url{https://arxiv.org/abs/2610.32871}.

\bibitem[Wang \& Dou(2026)Wang and Dou]{wang2026mii}
Wang, Y. and Dou, D.
\newblock Machine-interpretable information: Compiling documents into
  searchable and readable protocol states.
\newblock arXiv preprint arXiv:2609.23371, 2026.
\newblock URL \url{https://arxiv.org/abs/2609.23371}.

\bibitem[Wang et~al.(2026{\natexlab{c}})Wang, Zhao, and Ding]{wang2026latentdx}
Wang, Z., Zhao, L., and Ding, K.
\newblock {LatentDx}: Latent multi-agent communication for cross-hospital
  rare-disease diagnosis.
\newblock arXiv preprint arXiv:2606.13945, 2026{\natexlab{c}}.
\newblock URL \url{https://arxiv.org/abs/2606.13945}.

\bibitem[Wu et~al.(2026)Wu, Meng, Jiang, Yang, Zhong, Zhu, Peng, Song, Keung,
  and Zhang]{wu2026draftkv}
Wu, L., Meng, S., Jiang, T., Yang, H., Zhong, P., Zhu, F., Peng, X., Song, L.,
  Keung, J., and Zhang, J.
\newblock {Draft-KV}: Learning useful latent communication between language
  models.
\newblock arXiv preprint arXiv:2609.34754, 2026.
\newblock URL \url{https://arxiv.org/abs/2609.34754}.

\bibitem[Yang et~al.(2026)Yang, Huang, Zhang, Wang, Yu, and
  Lee]{yang2026xbridge}
Yang, W., Huang, W.-C., Zhang, W., Wang, Y., Yu, P.~S., and Lee, J.
\newblock {XBridge}: Entity-grounded latent bridge for heterogeneous {LLM}
  communication.
\newblock In \emph{Advances in Neural Information Processing Systems}, 2026.
\newblock URL \url{https://arxiv.org/abs/2608.11676}.

\bibitem[Yang et~al.(2018)Yang, Qi, Zhang, Bengio, Cohen, Salakhutdinov, and
  Manning]{yang2018hotpotqa}
Yang, Z., Qi, P., Zhang, S., Bengio, Y., Cohen, W., Salakhutdinov, R., and
  Manning, C.~D.
\newblock {HotpotQA}: A dataset for diverse, explainable multi-hop question
  answering.
\newblock In \emph{Proceedings of the 2018 Conference on Empirical Methods in
  Natural Language Processing}, pp.\  2369--2380, 2018.

\bibitem[Yu et~al.(2026)Yu, Liu, Jin, Yuan, Kuang, and Wang]{yu2026diffmas}
Yu, Y., Liu, H., Jin, H., Yuan, X., Kuang, P., and Wang, H.
\newblock Learning to communicate: Toward end-to-end optimization of
  multi-agent language systems.
\newblock arXiv preprint arXiv:2604.21794, 2026.
\newblock URL \url{https://arxiv.org/abs/2604.21794}.

\bibitem[Zhang \& Emu(2026)Zhang and Emu]{zhang2026latentchannels}
Zhang, H. and Emu, M.
\newblock Do latent channels actually communicate? {A} causal audit of latent
  multi-agent {LLM} communication.
\newblock arXiv preprint arXiv:2607.26773, 2026.
\newblock URL \url{https://arxiv.org/abs/2607.26773}.

\bibitem[Zhang et~al.(2026)Zhang, Zhang, Zhu, Zhang, Jin, Hou, Chen, Tan,
  Zheng, and Yang]{zhang2026latcom}
Zhang, S., Zhang, T., Zhu, Q., Zhang, M., Jin, D., Hou, Y., Chen, S., Tan, X.,
  Zheng, Q., and Yang, J.
\newblock {LatCom}: Cross-agent latent compression for efficient multi-agent
  collaboration.
\newblock arXiv preprint arXiv:2609.37017, 2026.
\newblock URL \url{https://arxiv.org/abs/2609.37017}.

\bibitem[Zheng et~al.(2025)Zheng, Zhao, Li, Xie, Gao, Zhang, and
  Zhang]{zheng2025thoughtcomm}
Zheng, Y., Zhao, Z., Li, Z., Xie, Y., Gao, M., Zhang, L., and Zhang, K.
\newblock Thought communication in multiagent collaboration.
\newblock In \emph{Advances in Neural Information Processing Systems}, 2025.

\bibitem[Zhu et~al.(2026)Zhu, Li, Chen, Qu, and Zhang]{zhu2026latbridge}
Zhu, J., Li, H., Chen, Z., Qu, H., and Zhang, W.
\newblock {LatBridge}: Efficient and stable model replacement in
  latent-communication multi-agent systems.
\newblock arXiv preprint arXiv:2610.27813, 2026.
\newblock URL \url{https://arxiv.org/abs/2610.27813}.

\bibitem[Zou et~al.(2026{\natexlab{a}})Zou, Pan, Qiu, Lu, Diao, Jiang, Tong,
  Zhang, Buehler, He, and Zou]{zou2026recursivemas}
Zou, J., Pan, R., Qiu, R., Lu, P., Diao, S., Jiang, J., Tong, H., Zhang, T.,
  Buehler, M.~J., He, J., and Zou, J.
\newblock Recursive multi-agent systems.
\newblock In \emph{Advances in Neural Information Processing Systems},
  2026{\natexlab{a}}.
\newblock URL \url{https://arxiv.org/abs/2604.25917}.

\bibitem[Zou et~al.(2026{\natexlab{b}})Zou, Qiu, Li, Yang, Tieu, Lu, Shen,
  Tong, Choi, He, Zou, Wang, and Yang]{zou2026latentmas}
Zou, J., Qiu, R., Li, G., Yang, X., Tieu, K., Lu, P., Shen, K., Tong, H., Choi,
  Y., He, J., Zou, J., Wang, M., and Yang, L.
\newblock Latent collaboration in multi-agent systems.
\newblock In \emph{Proceedings of the 43rd International Conference on Machine
  Learning}, volume 306 of \emph{Proceedings of Machine Learning Research},
  pp.\  168813--168847. PMLR, 2026{\natexlab{b}}.

\end{thebibliography}

\newpage
\appendix
\onecolumn
\ifdefined\PreLatSavedAddContentsLine\let\addcontentsline\PreLatSavedAddContentsLine\fi
\section*{Appendix}
\pdfbookmark[0]{Appendix}{appendix-overview}

\paragraph{Appendix overview.}
Appendix~\ref{app:setup} specifies \method's architecture, teacher selection, training procedure, data splits and evaluation
protocol. Appendix~\ref{app:audit-repro} documents the diagnostic audit of existing channels. Appendix~\ref{app:bok} reports
\method's results: the test-set evaluation, development results, the text senders trained on the same messages, the zero-shot and
answer-edit tests, latency and interface reuse. Appendix~\ref{app:ablations} reports single-component ablations of \method. PreLat-G, an earlier recipe with greedy teacher
messages, is defined in Appendix~\ref{app:greedy}; unqualified \method denotes the selected-teacher recipe throughout. Development results and locked-test results are labelled as such.
Training stages are numbered as in Section~\ref{sec:method}: Stage~1 is reader pretraining, and Stages~2 and~3 are the
message-conditioned and prompt-only stages of communication training. Run identifiers keep
earlier names: phase~1 and phase~2 (suffixes \texttt{\_P1} and \texttt{\_P2}, as in \texttt{MIX3\_ALL\_s0\_P2}) are
Stages~2 and~3.
\expandafter\def\csname l@section\endcsname#1#2{\par\addvspace{5pt}{\leftskip 0pt\rightskip 2.55em plus 1fil
  \parfillskip -2.55em\noindent\csname @tempdima\endcsname 1.6em\bfseries #1\nobreak
  {\normalfont\leaders\hbox{$\mkern 4.5mu\hbox{.}\mkern 4.5mu$}\hfill}\nobreak\hbox to 1.55em{\hss #2}\par}}
\renewcommand{\contentsname}{Contents of the Appendix}
\setcounter{tocdepth}{2}
{\setlength{\parskip}{0pt}\tableofcontents}

\renewcommand{\topfraction}{0.9}\renewcommand{\bottomfraction}{0.6}\renewcommand{\textfraction}{0.08}\renewcommand{\floatpagefraction}{0.85}
\setcounter{topnumber}{3}\setcounter{totalnumber}{5}
\widowpenalty=10000\clubpenalty=10000
\section{Implementation and Evaluation Setup}
\label{app:setup}\label{app:method}

This section gives the sender adapter, encoder, frozen receiving interface and message layout, then reader pretraining and
the communication curriculum, and then the data splits, overlap checks, checkpoint-selection rule and statistical procedures.

\subsection{Model Configurations and Message Interface}
\label{app:interface}\label{app:method-arch}\label{app:method-n}

\paragraph{Models.}
The sender and receiver are frozen Llama-3.2-3B-Instruct \citep{grattafiori2024llama3} and gemma-3-4b-it \citep{gemmateam2025gemma3}; Table~\ref{tab:app-arch} gives the architecture.
Of the models added in Section~\ref{sec:res-reuse}, Falcon3-3B-Instruct is released under TII's Falcon-LLM License and Olmo-3-7B-Instruct under Apache~2.0.
This is the \emph{Llama$\to$Gemma pair}; the new readers and senders that reuse its trained sending interface, and the directly trained Phi$\to$Mistral pair, are described in Appendix~\ref{app:bok-reuse}.
The sender reads the prompt from which the text route's message is generated (evidence, question, the instruction ``State the facts from the passage above that help answer the question:'' and the assistant header), with the chat template's date pinned to one fixed day (13 September 2026), as when the messages were generated.
Prompts above the length limit are removed when the splits are built (Appendix~\ref{app:data}).

\paragraph{Adapter, read layer and encoder.}
The LoRA factor $A$ is drawn from $\mathcal{N}(0,1/d_{\mathrm{in}})$ with a fixed generator and $B=0$, so training starts from the unmodified sender; the low-rank update is computed in float32.
The language-model head is never run.
Prompt padding is masked in the encoder's cross-attention; its 144 queries correspond to receiver span positions (the derivation below relates them to the 128-token message budget).

\paragraph{Reader and receiver input.}
The frozen Stage-1 reader rescales each output to the mean RMS of gemma's scaled token embeddings (Table~\ref{tab:app-arch}).
The receiver row is its own chat template with a 144-position span in place of the context: the user-turn header, the span, then the question, the instruction to answer with the short answer only, and the model-turn header.
The first $n$ slots fill the last $n$ span positions; the other positions hold the padding token's embedding with attention mask 0, and every position keeps its absolute index, so the question and answer tokens sit at the same positions in the latent, text and no-message routes.
The receiver decodes greedily, at most 32 new tokens, and the first line of its output is the answer.

\begin{table}[h]
  \centering
  \footnotesize
  \caption{\textbf{Architecture of \method.} Trainable parts: the LoRA adapters and the encoder $E_\phi$, including its output
    projection; everything else is frozen.}
  \label{tab:app-arch}
  \begin{tabularx}{\textwidth}{@{}l>{\raggedright\arraybackslash}X@{}}
    \toprule
    Component & Specification \\
    \midrule
    Sender & Llama-3.2-3B-Instruct, bfloat16, frozen; LoRA $r=16$, $\alpha=32$ on q/k/v/o of layers 0--27 (trainable) \\
    Read-out & output of layer 28 (last layer, before the final norm), every prompt token, width 3072 \\
    Encoder input & LayerNorm(3072), Linear(3072$\to$512), learned distance-from-end embedding (4,096 entries, init $\mathcal{N}(0,0.4^2)$) \\
    Queries & 144 learned vectors of width 512, init $\mathcal{N}(0,1)$ \\
    Encoder blocks & 6 pre-LN blocks: cross-attention to the prompt (8 heads), self-attention over slots (8 heads), MLP 512$\to$2048$\to$512 (GELU) \\
    Encoder output projection & part of $E_\phi$: trainable Linear(512$\to$2560) \\
    Reader $D_R$, normalization & LayerNorm with the retained Stage-1 affine (frozen) \\
    Reader $D_R$, linear map & frozen linear map, the Stage-1 Linear(2560$\to$2560), followed by per-vector RMS rescaling to $\rho=0.9964$ \\
    Receiver & gemma-3-4b-it, bfloat16, frozen; input $[$header; 144-position span with $n$ active; question$]$ \\
    \bottomrule
  \end{tabularx}
\end{table}

\paragraph{From the message budget to 144 slots.}
The design parameter is the message budget: the base sender writes each text message greedily with at most 128 tokens of its own tokenizer (Section~\ref{sec:method}).
The receiver reads a message in its own tokenization, one token per position of the span that the slots fill, and the same text often takes more receiver tokens than sender tokens: of the base sender's greedy messages in the MIX3-ALL pools, \devresult{21,526} of 77,560 (\devresult{27.8}\%) are longer than 128 receiver tokens, so a 128-position span would cut them.
The slot count is the span length that holds nearly every message written within this budget: \devresult{492} of 50,812 (\devresult{0.97}\%) on HotpotQA, \devresult{189} of 12,748 (\devresult{1.48}\%) on MuSiQue and \devresult{32} of 14,000 (\devresult{0.23}\%) on 2WikiMultiHopQA are longer than 144 receiver tokens, \devresult{713} of 77,560 in all (\devresult{0.92}\%), so a 144-position span holds the whole greedy message for \devresult{99.1}\%.
\method's encoder therefore has 144 learned queries, one slot per span position: a message of $n$ receiver tokens occupies the last $n$ positions before the question and the other $144-n$ are masked, so 144 is the capacity, not the number of active slots, and a longer message keeps its first 144 receiver tokens in the text route and in the teacher.
These are tokenizer counts only, taken on the mixture's pools after its recipe was fixed; the 144-position span is also the one Stage~1 was trained with, where \devresult{199} of the 20,000 HotpotQA training messages are longer (Appendix~\ref{app:method-stage1}).
The count is derived with the Llama$\to$Gemma pair's receiver (gemma-3-4b-it).

\paragraph{The span length $n$.}
Training places each item's latent at its own $n$, the receiver-token length of its text message (at most 144).
At evaluation and in every number the selection rule reads, $n$ is fixed per dataset to the median of that length over the model's training pool (non-empty messages, rounded down).
For a dataset the model was not trained on, the median is taken over all of its pools together.
For \method, the fixed numbers of active slots are 115, 127, and 102 for HotpotQA, MuSiQue, and 2Wiki, respectively.

\subsection{Training Objective, Reader Pretraining, and Curriculum}
\label{app:training}\label{app:method-objective}\label{app:method-opt}

\method trains on all items of the HotpotQA, MuSiQue and 2WikiMultiHopQA pools (Section~\ref{sec:res-setup}) with selected
teacher messages.
\label{app:greedy}PreLat-G, an earlier recipe of the same architecture and stages, used the base sender's greedy message for every
training item instead; its training jobs ran on B200 GPUs. Its three seeds
and several of its variants were scored on the locked tests, and \method was developed after those results had been read.
PreLat-G's three-seed development mean and SD appear next to \method's seeds in Table~\ref{tab:app-bok-dev}; its other results
are not included in this version.

\paragraph{Teacher.}\label{app:teacher}
For each of the 77,560 training-pool items, the base sender (no adapter) writes candidate messages from the prompt above: its
greedy message (at most 128 tokens; PreLat-G's reference) and four messages sampled from the base sender with the same prompt and budget (temperature 0.7, top-$p$ 1.0,
no top-$k$). The four HotpotQA samples per item come from an earlier sampling round with the same sampler on a B200; the MuSiQue and
2Wiki candidates were drawn on an RTX PRO 6000. The frozen receiver scores every distinct non-empty candidate by the teacher-forced
mean negative log-likelihood of the gold answer, reading the question and the candidate's first 144 receiver tokens as in the text
route of the KL target; the lowest score wins, and the greedy message wins ties. The chosen message replaces the greedy one only in
the training pools, both as the Stage-2 sender input and as the text route of the KL target. The development splits keep the greedy
messages, so the development monitor, checkpoint selection and $\GR$ use the greedy text route as before. Because the fixed message
length $n$ is the median span of the training messages, it changes from 112, 125 and 96 to 115, 127 and 102 slots. Apart from the
teacher, \method is trained exactly as PreLat-G: the frozen Stage-1 reader, Stage~2 and Stage~3 with the same hyperparameters,
seeds and selection rule.
Generation and scoring took \devresult{9.85} RTX PRO 6000 GPU-hours (job wall-clock of 24 array tasks, of which
\devresult{0.71} hours wrote candidates for the development splits). The reused HotpotQA samples came from four earlier B200
jobs that took \devresult{11.76} B200 GPU-hours and sampled 72,191 items, of which the pool uses 50,812; the two costs are on
different hardware and are not added.

\begin{table}[!htbp]
\centering
\footnotesize
\setlength{\tabcolsep}{4pt}
\caption{\textbf{Teacher-message selection.} Selected $\neq$ greedy: share of items whose reference message changes (\%). F1, EM and gold NLL: the receiver reading the greedy or the selected message (original paragraph order, the order the messages are written in). Only the training pools are replaced; on the development splits the selected message is an oracle text route (it uses the gold answer), shown for reference only. Selection rule and cost: Appendix~\ref{app:teacher}.}
\label{tab:app-bok-teacher}
\begin{tabular}{llrrrrrrrr}
\toprule
Dataset & Split & Items & Selected $\neq$ greedy & \multicolumn{2}{c}{F1} & \multicolumn{2}{c}{EM} & \multicolumn{2}{c}{Gold NLL} \\
 & & & (\%) & greedy & selected & greedy & selected & greedy & selected \\
\midrule
HotpotQA & training pool & 50{,}812 & \devresult{80.9} & \devresult{75.68} & \devresult{87.45} & \devresult{65.95} & \devresult{81.05} & \devresult{3.37} & \devresult{1.65} \\
 & dev\_sel (oracle) & 200 & \devresult{80.0} & \devresult{66.11} & \devresult{77.33} & \devresult{48.00} & \devresult{65.50} & \devresult{5.34} & \devresult{2.82} \\
 & dev\_rs (oracle) & 800 & \devresult{80.8} & \devresult{68.60} & \devresult{78.78} & \devresult{54.50} & \devresult{67.50} & \devresult{4.79} & \devresult{2.78} \\
\midrule
MuSiQue & training pool & 12{,}748 & \devresult{81.1} & \devresult{44.83} & \devresult{64.66} & \devresult{35.17} & \devresult{55.99} & \devresult{6.90} & \devresult{3.57} \\
 & dev\_sel (oracle) & 200 & \devresult{83.0} & \devresult{45.17} & \devresult{58.94} & \devresult{33.50} & \devresult{47.50} & \devresult{7.07} & \devresult{3.71} \\
 & dev\_rs (oracle) & 251 & \devresult{83.3} & \devresult{42.65} & \devresult{60.28} & \devresult{33.86} & \devresult{51.39} & \devresult{7.43} & \devresult{4.24} \\
\midrule
2Wiki & training pool & 14{,}000 & \devresult{81.0} & \devresult{68.26} & \devresult{84.96} & \devresult{57.09} & \devresult{78.56} & \devresult{6.23} & \devresult{2.69} \\
 & dev\_sel (oracle) & 200 & \devresult{85.5} & \devresult{45.35} & \devresult{70.15} & \devresult{33.00} & \devresult{60.50} & \devresult{9.98} & \devresult{4.54} \\
 & dev\_rs (oracle) & 500 & \devresult{82.4} & \devresult{51.36} & \devresult{68.24} & \devresult{38.00} & \devresult{58.80} & \devresult{8.96} & \devresult{4.58} \\
\bottomrule
\end{tabular}
\end{table}

\paragraph{What the selection changes.}
The reference message changes for 81\% of the pool items, and the receiver's F1 with it rises on every pool
(Table~\ref{tab:app-bok-teacher}). On the development
splits the same choice is an oracle text route, because it uses the gold answer; it is shown for reference only, and \method stays
below it (Section~\ref{sec:res-retain}).

The teacher is the frozen receiver reading the first ${\le}144$ receiver tokens of that message in the same span, right-aligned, with the same mask convention.
Items with an empty message are dropped and counted.
The cached message is generated from the original paragraph order; the Stage-3 permutation changes only the sender's input, so the teacher is the same for every order.

\paragraph{Loss.}
Both routes are teacher-forced on the same answer tokens $y$ (the receiver's own tokenisation of the answer followed by its end-of-turn token).
At each answer position the loss is $\mathrm{KL}(p_{\mathrm{text}}\,\|\,p_{\mathrm{latent}})$ over the full vocabulary at temperature 1, computed from float32 logits; it is summed over the answer positions of the batch and divided by their number.
The mixture recipe uses this KL alone, without answer cross-entropy, slot-level distillation or a hidden-state matching term ($\lambda_{\mathrm{state}}=0$ in Stages~2 and~3).
Training follows the two-stage curriculum of Section~\ref{sec:method}: in Stage~2 every item's sender input holds the prompt followed by its message (at most the message's first 128 tokens) at every step, in Stage~3 the prompt only.
There is no gradual removal of message tokens and no random message dropout within Stage~2 or Stage~3.

\paragraph{Gold labels.}
The answer tokens $y$ are those of the first gold answer, so the KL positions use gold labels.
The frozen Stage~1 was also trained with gold positions (Appendix~\ref{app:method-stage1}), and checkpoint selection uses labelled dev F1.

\paragraph{Reader pretraining (Stage~1).}\label{app:method-stage1}
Stage~1 maps the sender's layer-14 states at written-message tokens to receiver inputs, one slot per receiver token. The frozen sender reads the prompt and message without truncation in a teacher-forced pass; message tokens have nonempty spans starting at or after the message's first character. Each receiver token takes the state of the sender token covering its first character, or the preceding (otherwise first) token if none covers it. Split sender tokens repeat their state (\devresult{7.7}\% of active training slots); states are not pooled. Up to 144 receiver tokens are right-aligned and padding masked; \devresult{199} of 20,000 training messages exceed the span and are truncated. This alignment applies only to the bridge: the deployed encoder attends to sender states without generating text.
\method retains only components that act on the bridge network's 2560-dimensional output, not on sender states, so Stage~1's layer-14 input and the encoder's layer-28 read-out do not conflict: the encoder is trained to map layer-28 states into the space the retained reader expects. The read layer was chosen in an earlier HotpotQA-only recipe, where reading layer 28 gave \devresult{68.35} F1 on HotpotQA dev800 against \devresult{66.17}, \devresult{62.63} and \devresult{47.04} for layers 21, 14 and 7 (one seed each); a Stage~1 trained on layer-28 states has not been tested.

The bridge network is LayerNorm(3072), Linear(3072$\to$2560), GELU, Linear(2560$\to$2560), LayerNorm(2560) (14,434,304 parameters); the linear map is Linear(2560$\to$2560) with RMS rescaling (6,556,160 parameters). Training uses HotpotQA items 0--19,999 and the KL at gold-answer positions plus a hidden-state term ($\lambda_{\mathrm{state}}=1$), at question, instruction and answer-input positions, averaged over 34 receiver layers and normalised by the text-versus-no-message distance on the first 256 items. AdamW runs 4,000 steps at $2\times10^{-4}$, batch 64 ($16\times4$), weight decay 0.01, 10\% warmup followed by a constant rate, and clipping 1.0; the final seed-0 checkpoint is used. Stage~1 ran on an RTX PRO 6000. \method keeps the bridge network's output affine and the linear map, frozen, as the reader $D_R$.

\paragraph{Curriculum, optimisation and paragraph permutation.}
Table~\ref{tab:app-hparams} lists the training hyperparameters.

\begin{table}[h]
  \centering
  \footnotesize
  \caption{\textbf{Training hyperparameters of the mixture recipe.} Stages~2 and~3 unless stated.}
  \label{tab:app-hparams}
  \begin{tabularx}{\textwidth}{@{}l>{\raggedright\arraybackslash}X@{}}
    \toprule
    Item & Value \\
    \midrule
    Optimiser & AdamW, weight decay 0.01, global gradient-norm clipping at 1.0 (encoder and LoRA together) \\
    Peak learning rate & $2\times10^{-4}$ (Stage~2), $10^{-4}$ (Stage~3) \\
    Schedule & linear warmup over 5\% of 9,600 steps, then cosine decay to $0.1\times$ the peak at step 9,600 \\
    Length & at most 9,600 steps; patience stop after $\ge$2,400 steps when dev\_sel macro F1 has not improved by $\ge$0.3 over its best for 2,000 steps \\
    Batch & 64 items: 22/21/21 from the three datasets, the remainder rotating; micro-batches of $\le$8 items from one dataset \\
    Data (MIX3-ALL) & whole pools: HotpotQA 50,812, MuSiQue 12,748, 2WikiMultiHopQA 14,000 (77,560 items), the same in Stages~2 and~3 \\
    Sender input & Stage~2: prompt + first 128 tokens of the written message; Stage~3: prompt only \\
    Initialisation & Stage~2: fresh encoder, LoRA $B=0$; Stage~3: the selected Stage-2 checkpoint \\
    Permutation & Stage~3 only: every item's paragraphs re-shuffled at every step \\
    Dev monitor & every 200 steps: dev\_sel F1 at fixed $n$ and $\dpair$ with 3 length-matched donors; a checkpoint is saved \\
    Seeds & main run seed 0 (data-order seeds 0 and 1); replicate $s$ uses seed $s$ and order seeds $2s$, $2s+1$; pools fixed \\
    Precision & frozen models in bfloat16; LoRA update, encoder and loss in float32; TF32 disabled \\
    \bottomrule
  \end{tabularx}
\end{table}

\paragraph{Mixture sampling and paragraph permutation.}
Each dataset is sampled from its own shuffled order, reshuffled when exhausted, so no item appears twice in a batch.
Each step takes 21 items from every dataset and gives the remaining item to the datasets in turn, so every dataset supplies on average a third of each batch regardless of its pool size.
At the 9,600-step maximum this would be 4.0 epochs of HotpotQA, 14.6 of 2WikiMultiHopQA and 16.1 of MuSiQue; a stage can end earlier by the patience stop.
Micro-batches hold items of one dataset, sorted by prompt length; the loss is normalised by the whole batch, so the cut does not change the gradient.
The context is split into blocks at blank lines, and in Stage~3 each batch item draws a fresh block order from a generator seeded by the data-order seed and the step.
The code asserts that at least 95\% of a dataset's items have two or more blocks.
Evaluation uses one fixed permutation per item, seeded by its example id and identical on dev and test, so ``original minus permuted'' compares the same items.

\subsection{Datasets, Splits, and Overlap Checks}
\label{app:data}\label{app:splits}

\paragraph{Splits.}
Table~\ref{tab:app-splits} lists training pools, dev\_sel, dev\_rs and tests. \emph{dev\_sel} holds the development items per training dataset on which Stage-3 checkpoints are ranked and their pairing intervals checked; \emph{dev\_rs} is the development split on which the three best dev\_sel checkpoints are re-scored and one is selected, so results on it are selection-optimistic (Appendix~\ref{app:method-select}). PreLat-G's three seeds were scored on the locked tests before \method was developed (Appendix~\ref{app:greedy}), and \method's Phi$\to$Mistral pair was scored once on the locked tests (Appendix~\ref{app:bok-reuse}).

\paragraph{Sources.}
Every split is drawn from public files and fixed by a list of IDs; no official test split of HotpotQA, MuSiQue, 2Wiki or SQuAD is used.
HotpotQA uses the bridge questions of the distractor setting. Stage~1's 20,000 items, the pool, dev\_rs and the locked test split are disjoint parts of the official training file: Stage~1 takes its first 20,000 bridge questions, and the pool takes the later ones that are not in dev\_rs or the test split; dev\_rs is 800 hard-level bridge questions at the end of the file, and the test split is 1,000 other hard-level bridge questions after the first 40,000, drawn at random (seed~0) and kept out of every pool.
Hard is the level of every question in the official development file, from which dev\_sel takes 200 bridge questions.
MuSiQue uses the answerable 2-hop questions: the pool comes from the official training file, and dev\_sel, dev\_rs and the test are three consecutive ranges of the official development file.
2Wiki uses the compositional and inference questions: the pool comes from the official training file and the three evaluation splits from the official development file, each in a seeded order stratified by question type.
SQuAD-P4's evaluation splits divide the articles of SQuAD~v1.1's development file into three disjoint groups.
The TriviaQA test is 1,000 questions drawn at random (seed~0) from the 11,313 TriviaQA test questions in xRAG's evaluation data \citep{xrag2024}, each with xRAG's top retrieved passage.

\begin{table}[!htbp]
\centering
\footnotesize
\caption{\textbf{Splits of the multi-dataset study (items).} Sizes after the length filter and de-duplication; each split is a
fixed list of IDs. Training sets have a pool and are trained on; the zero-shot sets never are (SQuAD-P4's pool is built but
unused, and its development splits are never read during selection).}
\label{tab:app-splits}
\begin{tabular}{lllrrrl}
\toprule
Set & Role & Pool & dev\_sel & dev\_rs & Test & Notes \\
\midrule
HotpotQA (bridge) & training & 50,812 & 200 & 800 & 1,000 & \\
MuSiQue (2-hop) & training & 12,748 & 200 & 251 & 790 & \\
2Wiki (comp., inference) & training & 14,000 & 200 & 500 & 1,000 & \\
SQuAD-P4 & zero-shot & -- & 200 & 386 & 1,000 & \\
TriviaQA, retrieved passage & zero-shot & -- & -- & -- & 1,000 & filtered subset (Section~\ref{sec:res-valid}) \\
\bottomrule
\end{tabular}
\end{table}

\paragraph{Length filter and de-duplication.}
Prompts longer than 3,968 sender tokens (4,096 minus the 128-token Stage-2 message prefix) are removed. Within each dataset family, pool, development and test are disjoint in ID and normalised question; pools also exclude evaluation question 13-grams. Across families, pool question 13-grams and all context-paragraph hashes are matched against evaluation questions and gold paragraphs. Evaluation splits are not shrunk. Within-family shared paragraphs remain: removing them would cut about 9\% of the HotpotQA pool and 27\% of 2Wiki candidates. Exposure is reported, including the unexposed test subsets.

\paragraph{Exposure.}
An item is exposed when its ID, question 13-gram or gold-paragraph hash matches a training-source ID, question key or context paragraph. Against the three MIX3-ALL communication pools alone, \devresult{801}/1,000 HotpotQA, \devresult{382}/790 MuSiQue and \devresult{501}/1,000 2Wiki test items are exposed; counting also the frozen Stage~1's 20k-item HotpotQA frame, on which every frozen-Stage-1 cell was trained, gives \devresult{858}, \devresult{388} and \devresult{510} (Table~\ref{tab:app-exposure-breakdown}). Every exposed item of these three test splits is exposed through a gold paragraph, mostly one that appears under another question; none shares an ID or a question 13-gram with the training data. The unexposed subsets are unexposed to both the pools and the frame. They (\devresult{102}--\devresult{490} items per in-mixture split; \devresult{995}--\devresult{1,000} of 1,000 zero-shot test items) can still share non-gold paragraphs, and base-model pretraining exposure is unassessed.
\begin{table}[h]
\centering
\footnotesize
\caption{\textbf{Overlap of each evaluation split with the training data, by type (item counts).} Each item is counted once, under its strongest overlap with the training sources of the cell scored on it: the frozen Stage~1's 20k-item frame plus the MIX3-ALL pools. Question: a shared 13-word span (no evaluation question equals a training question); gold / other paragraph: a shared gold, or only a non-gold, evidence paragraph; unexposed: none of ID, question or gold paragraph (Appendix~\ref{app:splits}).}
\label{tab:app-exposure-breakdown}
\begin{tabular}{lrrrrrrr}
\toprule
Split & $n$ & Same id & Question & Gold par. & Other par. only & None & Unexposed \\
\midrule
\multicolumn{8}{@{}l}{\emph{Development splits (dev\_rs)}} \\
HotpotQA dev\_rs & 800 & \devresult{0} & \devresult{0} & \devresult{698} & \devresult{93} & \devresult{9} & \devresult{102} \\
MuSiQue dev\_rs & 251 & \devresult{0} & \devresult{0} & \devresult{125} & \devresult{114} & \devresult{12} & \devresult{126} \\
2Wiki dev\_rs & 500 & \devresult{0} & \devresult{0} & \devresult{242} & \devresult{242} & \devresult{16} & \devresult{258} \\
\midrule
\multicolumn{8}{@{}l}{\emph{Locked in-mixture tests}} \\
HotpotQA test & 1,000 & \devresult{0} & \devresult{0} & \devresult{858} & \devresult{129} & \devresult{13} & \devresult{142} \\
MuSiQue test & 790 & \devresult{0} & \devresult{0} & \devresult{388} & \devresult{359} & \devresult{43} & \devresult{402} \\
2Wiki test & 1,000 & \devresult{0} & \devresult{0} & \devresult{510} & \devresult{463} & \devresult{27} & \devresult{490} \\
\midrule
\multicolumn{8}{@{}l}{\emph{Locked zero-shot tests}} \\
SQuAD-P4 test (zero-shot) & 1,000 & \devresult{0} & \devresult{0} & \devresult{0} & \devresult{0} & \devresult{1,000} & \devresult{1,000} \\
TriviaQA test (zero-shot) & 1,000 & \devresult{0} & \devresult{0} & \devresult{5} & \devresult{0} & \devresult{995} & \devresult{995} \\
\bottomrule
\end{tabular}
\end{table}

\subsection{Checkpoint Selection, Controls, and Statistical Analysis}
\label{app:eval-protocol}\label{app:method-select}

\paragraph{Scores and arms.}
Answers are scored by F1 (and exact match where stated) against the gold answers. Headline arms present the sender's
paragraphs in the fixed evaluation permutation (Appendix~\ref{app:training}) and place the latent at the fixed per-dataset
$n$ (Appendix~\ref{app:interface}). \emph{No message}: the receiver with the question alone. \emph{Text}: the receiver
reading the base sender's untrained greedy message (at most 128 sender tokens; its first ${\le}144$ receiver tokens) in the
same span. \emph{Swapped} (mismatched): latent messages of other items of the same dataset, averaged over three
length-matched donors; $\dpair$ (Eq.~\ref{eq:dpair}) is correct minus swapped, and $\GR$ (Eq.~\ref{eq:gr}) relates the
latent's gain over no message to the text route's. \emph{$R_{\text{full}}$}: the receiver reading the full evidence itself.
\emph{Noise}: Gaussian slots with the messages' per-dimension moments, drawn per item, slot and dimension.
\emph{Constant}: one message for every item, the mean latent message of 128 pool prompts. \emph{Gold removed} and
\emph{question only}: the sender reads its evidence with the gold paragraphs deleted, or only the question.
\emph{Answer edit}: the answer string in the sender's evidence is replaced by a substitute of the same kind, and the
follow rate is the share of items on which the receiver gives the substitute.

\paragraph{Stage~2.}
Every 200-step checkpoint up to the patience stop is scored by dev\_sel macro F1 with the message in the input, original order and fixed $n$.
The best wins; if others are within 0.3 F1 of it, the earliest of them wins.

\paragraph{Stage~3.}
Every 200 steps each training dataset's dev\_sel is scored in its fixed permuted order at fixed $n$, together with the 95\% interval of $\dpair$ against three length-matched donors from the same dataset.
A checkpoint is eligible only if the lower bound of that interval is above zero for every training dataset.
The three eligible checkpoints with the highest dev\_sel macro F1 are re-scored on dev\_rs; the best dev\_rs macro F1 wins, with the earliest step chosen among those within 0.3 F1.
A run with no eligible checkpoint is reported as failed, with no fallback.
Intervals are paired bootstraps with 10,000 resamples; donors are matched on message length (offsets 1, $-1$ and 2 in the length-sorted order).

\paragraph{Statistics.}
Unless stated otherwise, intervals are 95\% paired item bootstraps with 10,000 resamples; macro values average the
datasets without weights, and macro intervals are stratified by dataset. An item interval holds the evaluated
checkpoint fixed; variation across training seeds is reported separately (per seed, or as mean and SD) and is not part
of any item interval. An interval that includes zero does not establish equivalence, and no equivalence margin
is used. Development values of a selected checkpoint on dev\_rs
are selection-optimistic. In tables and text, $x \pm h$ gives the estimate $x$ and half the width $h$ of its 95\% interval
(computed from the printed bounds). Bootstrap intervals need not be symmetric; where $x \pm h$ would change whether the
interval includes zero, we give the distances to its two ends instead, as $x^{+a}_{-b}$.
In the tables of Appendix~\ref{app:bok}, printed values are rounded once from the stored results, and a value stored exactly on a
rounding boundary is printed with its stored decimals. The audit's own corrections (Bonferroni over a method's datasets) are in
Appendix~\ref{app:audit-protocol}.

\subsection{Compute and Reproducibility}
\label{app:compute}\label{app:method-compute}

\method's training jobs and evaluations each ran on one NVIDIA RTX PRO 6000 (training cost: Section~\ref{sec:method}); PreLat-G's training jobs (Appendix~\ref{app:greedy}) each ran on one NVIDIA B200.
The software is Python 3.14, PyTorch 2.13 and Transformers 5.16.1.
PreLat-G's three MIX3-ALL seeds used \devresult{21.3}, \devresult{24.4} and \devresult{21.6} B200-hours for Stages~2 and~3 (elapsed time of the training jobs, one GPU each; the selection jobs, a few minutes each, are not included).
These stages stopped by patience after \devresult{4,400} to \devresult{6,600} steps (seed~2's Stage~3 after \devresult{2,800}), at \devresult{7.68}--\devresult{8.29}\,s per step including the dev monitor.
Stage~1 trained once for this receiver, in \devresult{2.0}\,h on one RTX PRO 6000. The pretrained reader is shared across the
full-recipe runs and the variants that retain Stage~1.
The trained parameters are the LoRA adapters (9,175,040) and the encoder, including its output projection (30,294,016): 39,469,056 in all.
The frozen Stage-1 reader $D_R$ holds 5,120 (its normalization, the bridge network's output LayerNorm affine) and 6,556,160 (its linear map) parameters; Stage~1 as trained had 20,990,464 (Appendix~\ref{app:method-stage1}).

\paragraph{Determinism.}
Training is not bitwise reproducible. Forward checks and fixed-checkpoint evaluation were reproducible in the tested paths, but the first backward pass through the bfloat16 sender already differs between identical runs, which we attribute to non-deterministic GPU kernels (no deterministic algorithms are set), and the runs then drift: identical-code B200 replays differed in their first gradient norms and reached development F1 values up to about \devresult{2} points apart after 400 steps. A different monitor code path and batch size changed fixed-checkpoint F1 by up to \devresult{0.25} per dataset. We therefore measure training variation with seeds rather than claim exact reruns.

\section{Diagnostic Audit of Existing Channels}
\label{app:audit-repro}

This section gives the configurations and interventions behind the audit in Section~\ref{sec:audit}, which separates
improvement over no message from dependence on the correctly paired input. Several audited configurations retain most of
their gain after message substitution; the xRAG positive control does not. Because tasks, model pairs and intervention
boundaries differ, information access and reproduction fidelity are reported with the results.

\subsection{Information Access and Audited Configurations}
\label{app:audit-access}\label{app:related-settings}

Tables~\ref{tab:settings} and~\ref{tab:settings-same} condense the settings of sixteen papers on latent communication,
grouped by who holds the evidence and, within a group, by interface; Section~\ref{sec:audit} audits the configurations marked $^{a}$. Each row was
condensed from the paper's arXiv version (eleven papers, and five more whose settings are closest to ours or which apply
content controls); C2C's row and the C2C numbers we quote also agree with its ICLR 2026 version.
Of the sixteen, only C2C, ActComm, Draft-KV and MentorPulse also report the sender answering alone (KVComm's Skyline
approximates it); of the five added papers, Draft-KV, Zhang \& Emu and MentorPulse swap the message, and ARC-Encoder and
LatentDx report no such control.
Seven concurrent papers posted in October 2026 are discussed in Section~\ref{sec:related} and are not condensed here.
Draft-KV's prompt-position variant \citep{wu2026draftkv}, closest to ours, was run only where both models read the same
question, and its one cross-family pair scores below the receiver alone when the evidence is split (28.54 vs.\ 32.28
exact match on HotpotQA).

\begin{table}[!htbp]
\centering
\scriptsize
\setlength{\tabcolsep}{4pt}
\caption{\textbf{Settings of prior latent-communication work: evidence held by the sender or split.} Condensed from each
paper (sizes as stated there); the second line of each method names its interface. $^{a}$Audited in Section~\ref{sec:audit};
$^{\dagger}$our reimplementation (no public code). T2T: one-shot text message from sender
to receiver; NLD: natural-language debate; AC: activation communication.}
\label{tab:settings}
\begin{tabularx}{\textwidth}{@{}>{\raggedright\arraybackslash}p{2.3cm}
  >{\raggedright\arraybackslash}X
  >{\raggedright\arraybackslash}X
  >{\raggedright\arraybackslash}X@{}}
\toprule
Method & Sender $\to$ Receiver & Who sees the evidence & Text baseline restricted? \\
\midrule
\multicolumn{4}{@{}l}{\emph{Evidence held only by the sender}} \\
xRAG$^{a}$ \citep{xrag2024} \newline \emph{one soft token}
 & Frozen retrieval encoder (7B) $\to$ Mistral-7B or Mixtral-8x7B
 & Encoder: passage; receiver: question and one soft token
 & No: the raw passage, the ceiling by design \\
\addlinespace[2pt]
ARC-Encoder \citep{pilchen2026arcencoder} \newline \emph{pooled vectors}
 & Encoder from Llama-3.2-3B (trained) $\to$ frozen Mistral-7B or Llama-3.1-8B; OLMo-7B via a new MLP
 & Encoder: retrieved passages; decoder: question and pooled vectors
 & No: the full passages (open-book) \\
\addlinespace[2pt]
KVComm \citep{shi2026kvcomm} \newline \emph{KV sharing}
 & Same model or same-size fine-tuned sibling (3B--8B)
 & Sender: context; receiver: query and the sent KV
 & Content unrestricted, but the text arm is a 2-round debate ($\le$256 tokens) \\
\addlinespace[2pt]
XBridge$^{a}$ \citep{yang2026xbridge} \newline \emph{anchors + latent bridge}
 & Llama-3.1-8B, Qwen2.5-7B, Mistral-7B $\to$ Qwen2.5-7B or Llama-3.1-8B; Qwen2.5-1.5B/14B $\to$ Llama-3.1-8B
 & Nominally the sender's context; the anchors put it in the receiver's input
 & In effect: a 128-token summary vs.\ every context token via the anchors \\
\addlinespace[2pt]
LatentDx \citep{wang2026latentdx} \newline \emph{latent blocks}
 & 3 hospital agents $\to$ host (Llama-3.2-3B, Qwen3-4B or MediPhi; mixed via a trained projector); LLMs frozen
 & Hospital: query, cases from its private database; host: query, 32 latent positions
 & No restriction noted; text arms untrained \\
\addlinespace[2pt]
\method (ours) \newline \emph{latent slots}
 & Llama-3.2-3B-Instruct $\to$ gemma-3-4b-it (more pairs: Section~\ref{sec:res-reuse} and Appendix~\ref{app:bok-reuse})
 & Sender: evidence and question; receiver: question and 144 latent slots
 & Zero-shot: $\le$128 tokens of helpful facts, answer not forbidden; trained: Section~\ref{sec:res-references} \\
\midrule
\multicolumn{4}{@{}l}{\emph{Evidence split between the models, or the condition differs by setting}} \\
XKV$^{a\dagger}$ \citep{liu2026xkv} \newline \emph{KV pooling}
 & All 9 ordered pairs of Qwen3-0.6B, Gemma-3-1B, Llama-3.2-3B
 & Split: each holds part; both see the question
 & Unclear: T2T budget not stated \\
\addlinespace[2pt]
Draft-KV \citep{wu2026draftkv} \newline \emph{gated KV}
 & Qwen3 0.6B--8B, Llama-3.2-3B $\to$ Qwen2.5-0.5B; Qwen2.5-0.5B $\to$ Qwen3-0.6B; Qwen3-8B $\to$ Qwen3-4B; frozen
 & Public: same question; Private (HotpotQA, 2Wiki): gold evidence split at random
 & No: the sharer's own draft ($\le$512 tokens); untrained \\
\addlinespace[2pt]
SDE \citep{tang2025state} \newline \emph{hidden-state deltas}
 & Identical copies of Qwen2.5-7B, Llama3.1-8B or Qwen2.5-14B; all send and receive
 & Asymmetry task: odd vs.\ even passages; debate, workflow: same information
 & No; the latent augments the text \\
\addlinespace[2pt]
ActComm$^{a\dagger}$ \citep{ramesh2025activations} \newline \emph{activation graft}
 & LLaMA-3.2-3B $\to$ LLaMA-3.1-8B (main); 5 more pairs (1.5B--9B); one 8B $\to$ 3B
 & Reasoning: same question; games: only the sender has the fact
 & Reasoning: a 2-round debate with majority vote \\
\bottomrule
\end{tabularx}
\end{table}

\begin{table}[!htbp]
\centering
\scriptsize
\setlength{\tabcolsep}{4pt}
\caption{\textbf{Settings of prior latent-communication work: the same input for every model.} Continued from
Table~\ref{tab:settings}, with the same columns ($^{a}$audited in Section~\ref{sec:audit}).}
\label{tab:settings-same}
\begin{tabularx}{\textwidth}{@{}>{\raggedright\arraybackslash}p{2.3cm}
  >{\raggedright\arraybackslash}X
  >{\raggedright\arraybackslash}X
  >{\raggedright\arraybackslash}X@{}}
\toprule
Method & Sender $\to$ Receiver & Who sees the evidence & Text baseline restricted? \\
\midrule
\multicolumn{4}{@{}l}{\emph{The same input for every model}} \\
C2C$^{a}$ \citep{fu2026c2c} \newline \emph{KV fusion}
 & Qwen2.5-0.5B, Llama-3.2-1B, Qwen3-4B-Base $\to$ Qwen3-0.6B; also Qwen3-4B $\to$ Qwen3-0.6B
 & Both encode the same input
 & Yes: one sentence of background, answer forbidden, $\le$256 tokens \\
\addlinespace[2pt]
LatentMAS \citep{zou2026latentmas} \newline \emph{KV relay}
 & Non-final agents $\to$ final agent; one backbone (Qwen3-4B/8B/14B, Llama3 3B/8B)
 & Same question for all agents
 & No restriction noted; gain is over the single model \\
\addlinespace[2pt]
\citet{zhang2026latentchannels} \newline \emph{KV relay (an audit)}
 & LatentMAS relay within Qwen3-4B or Qwen3-8B; no new channel
 & Same question for all agents
 & No text arm \\
\addlinespace[2pt]
MentorPulse \citep{liu2026mentorpulse} \newline \emph{slot memory, cross-attention}
 & Frozen mentor $\to$ frozen smaller same-family student (main: Qwen3.5-27B $\to$ Qwen3.5-4B; 11 pairs, 3 families)
 & Same input; the mentor prefills it, does not decode
 & Short: one-shot guidance text ($\le$384 tokens), untrained \\
\addlinespace[2pt]
Interlat$^{a}$ \citep{du2026interlat} \newline \emph{latent plan}
 & Frozen Qwen2.5-7B/0.5B, LLaMA-3.1-8B (instruct) $\to$ same-size base actor, fine-tuned
 & Sender: task; actor: task, latent plan, observations
 & Yes: `Text' goes to the latent-trained actor; matched-training margin 0.1--3.3 points (7B/8B) \\
\addlinespace[2pt]
Thought\-Comm \citep{zheng2025thoughtcomm} \newline \emph{latent prefix}
 & 3 identical agents (Qwen3-0.6B/1.7B, Phi-4-mini, Llama-3-8B, R1-Distill-Llama-8B)
 & Same question; text still exchanged, latent prefix added
 & No untrained text arm; comparator fine-tuned \\
\addlinespace[2pt]
Vision Wormhole$^{a}$ \citep{liu2026visionwormhole} \newline \emph{visual codec}
 & Planner, Critic, Refiner $\to$ Judger; 1.6B--4B VLMs; audited: Gemma-3-4B $\to$ Qwen3-VL-2B
 & All roles share the question
 & No restriction noted; TextMAS below single agents for stronger backbones \\
\bottomrule
\end{tabularx}
\end{table}

\paragraph{Audited configurations by information access.}
In the audited configurations, the evidence is held only by the sender for xRAG (the encoder reads the passage) and,
nominally, for XBridge, whose lexical anchors put the sender's context into the receiver's input; it is split between
the models in our XKV reimplementation; and both models read the same input for C2C, ActComm (apart from a HotpotQA-bridge
port in which only the sender sees the paragraphs), Interlat and Vision Wormhole. A gain over no message therefore has a
different meaning across rows.
The audited settings differ from ours in information access; these differences are not defects of the original
task formulations.
Datasets: TriviaQA \citep{joshi2017triviaqa}, OpenBookQA \citep{mihaylov2018openbookqa}, ARC \citep{clark2018arc},
MMLU-Redux \citep{gema2025mmluredux}, MMLU \citep{hendrycks2021mmlu}, GSM8K \citep{cobbe2021gsm8k},
HotpotQA \citep{yang2018hotpotqa} and ALFWorld \citep{shridhar2021alfworld}.

\subsection{Interventions and Reproduction Fidelity}
\label{app:audit-interventions}\label{app:audit-protocol}

\paragraph{Shared interventions.}
All arms hold model parameters fixed. The shuffled (swapped) arm replaces the sender-side message with one from another item; no-message uses the method's bypass; noise uses a fixed-seed, per-dimension moment-matched Gaussian in the same injection path. The shuffled arm keeps the recipient's non-audited input fixed; no-message can remove additional components, and Vision Wormhole's no-message arm covers only a subset. Donors use cyclic shifts 1, 7 and 137 (Interlat: 1, 7 and 37; Vision Wormhole: one shift; XKV: a shift by one on each of three seeded random orders). Scores average the available donors for each item.

Text arms are method-specific: ActComm uses two-round debate, Vision Wormhole the same-role text pipeline, and xRAG the retrieved document. We did not evaluate text for C2C, XBridge, XKV or Interlat; this does not describe those papers' own baselines. Paired item-bootstrap intervals use 10,000 resamples; method-level verdicts apply Bonferroni correction over its $k$ datasets, not over seeds.
\method is evaluated under an analogous protocol (length-matched donors; Section~\ref{sec:res-valid}).
The per-method interventions and fidelity limits below apply only to those configurations, grouped by who holds the
evidence; Table~\ref{tab:audit-controls} compares reproduced and published scores.\label{app:audit-methods}

\paragraph{Evidence held by the sender: xRAG (positive control).}
The released SFR-Embedding-Mistral encoder and xRAG-7B checkpoint (Mistral-7B reader) use official settings on all 11,313 TriviaQA test items (batch 4; exact match). Shuffle assigns another question's document, no-message omits retrieval, and noise replaces the embedding before projection. Text scores \devresult{65.86}, falling to \devresult{36.30}--\devresult{36.42} under mismatched documents.

\paragraph{Evidence held by the sender: XBridge.}
The released Llama-3.1-8B-to-Qwen2.5-7B checkpoint uses the official protocol on 200 HotpotQA items (F1), with the official fallback branch, unused on these items. Lexical anchor mapping (LAM) supplies sender-context tokens as receiver embeddings; the latent enrichment bridge (LEB) cross-attends to sender states. Shuffle changes only LEB, keeping the recipient's LAM and question; no-message removes both. Its gain cannot be assigned to the latent branch alone.
The paper's full-context reader scores 78.4 \citep{yang2026xbridge}. Noise and text were not evaluated.

\paragraph{Evidence split: XKV$^{\dagger}$ (reimplementation).}
We reimplemented the paper's split protocol for Llama-3.2-3B on both sides, with 500 HotpotQA-bridge items (F1; greedy, 20 tokens): each model sees half the evidence and the question. Shuffle replaces the sharer's half; no-message leaves the receiver's half; noise replaces the joint memory.
Correct F1 is \devresult{51.74} versus the paper's 55.7 \citep{liu2026xkv}; paper details remain incomplete and public code was unavailable.

\paragraph{Same input: C2C.}
We use the released Qwen2.5-0.5B-to-Qwen3-0.6B fuser and evaluator on OpenBookQA (500), ARC-Challenge (1,150) and MMLU-Redux (5,632), accuracy, greedy decoding with 64 new tokens and no chain of thought; PyTorch 2.8 replaces 2.6 for hardware compatibility. Both models see the question and options. The donor question and options are truncated or padded to the recipient span, preserving the chat-template prefix and suffix, masked padding and receiver input; MMLU-Redux donors stay within subject. Noise and text were not evaluated.
The paper's receiver-as-sharer ablation scores 50.60/52.52/42.17 on OpenBookQA/ARC-C/MMLU-Redux \citep{fu2026c2c}.

\paragraph{Same input: ActComm$^{\dagger}$ (reimplementation).}
Frozen Llama-3.2-3B-Instruct sender and Llama-3.1-8B-Instruct receiver both read the same prompt. The sender's last-prompt-token layer-26 residual replaces the last 3,072 dimensions of the receiver's matching activation. We evaluate GSM8K and five MMLU subsets (110--500 items each; the paper uses 100), accuracy and nucleus $p=0.9$. Shuffle grafts a donor activation; noise is moment-matched at the graft; no-message is receiver alone and text is debate. Absolute levels differ from the paper (Table~\ref{tab:audit-controls}); its published professional-law baseline is below 25\% chance. Table~\ref{tab:audit-cells} also reports greedy decoding and a HotpotQA-bridge port in which only the sender sees the ten paragraphs.

\paragraph{Same input: Interlat.}
We retrain the official implementation: frozen instruction-tuned LLaMA-3.1-8B sender and fine-tuned actor on 140 ALFWorld seen-split games (greedy, 20-step limit; success rate), selecting checkpoint 800 by the paper's validation protocol. Shuffle exchanges plans; No-Comm removes the plan and delimiters; noise matches the latent moments. Correct is below no-message at all seven evaluated checkpoints, and our no-message baseline is above the paper's No-Comm (Table~\ref{tab:audit-controls}). The retraining hyperparameters remain unchecked against the official full-run script. Text was not evaluated.

\paragraph{Same input: Vision Wormhole.}
Using the authors' first configuration, Gemma-3-4B is planner/refiner and Qwen3-VL-2B-Thinking critic/judge; latent rollouts pass through visual codecs trained by us on the same data mix using one GPU rather than two. On GSM8K and ARC-Challenge (300 each; accuracy), the judge uses temperature 0.6 and top-$p$ 0.95. Shuffle uses the previous item within each of two alternating partitions, leaving the first item of each unchanged (two per task). No-message runs only the judge on the first 100 items per task; text keeps the same roles. The main result uses one permutation. The codec-training command remains unchecked against the repository instructions.

\subsection{Full Audit Results and Additional Controls}
\label{app:audit-results}\label{app:audit-tables}
\begin{table}[t]
\centering
\footnotesize
\setlength{\tabcolsep}{4pt}
\caption{\textbf{All audited cells of prior methods, in their published settings.} Each heading gives the model pair, the native metric (0--100) and $k$, the method's number of datasets; Gain (correct $-$ no message, paired on shared items) with the verdict of its corrected interval, Retained (\%) where the gain is significant, and $\dpair$ with $\pm$ half the width of its paired-bootstrap interval at the Bonferroni level $0.05/k$ and its verdict V ($\checkmark$ above 0, $\times$ contains 0). The last two headings are appendix-only variants of ActComm$^{\dagger}$, with no verdict on their gain (Appendix~\ref{app:audit-results}). $^{+}$Positive control. $^{\dagger}$Reimplementation. $^{a}$One swap permutation (shift 1). $^{b}$No message ran on the first 100 of the 300 items: Gain is paired on them; Correct, Swapped and $\dpair$ use all 300.}
\label{tab:audit-cells}
\begin{tabular}{@{}lrrrrlrrcc@{}}
\toprule
Dataset & $n$ & Correct & No msg. & Swapped & Gain & Retained (\%) & $\dpair$ & $\pm$ at $0.05/k$ & V \\
\midrule
\addlinespace[3pt]
\multicolumn{10}{@{}l}{\emph{xRAG$^{+}$}\enspace SFR-Mistral$\rightarrow$Mistral-7B; exact match; $k=1$} \\
TriviaQA & 11{,}313 & \devresult{65.63} & \devresult{56.90} & \devresult{56.58} & \devresult{$+$8.73}\,$\checkmark$ & \devresult{$-$3.6} & \devresult{$+$9.05} & \devresult{$\pm$0.69} & $\checkmark$ \\
\midrule
\addlinespace[3pt]
\multicolumn{10}{@{}l}{\emph{C2C}\enspace Qwen2.5-0.5B$\rightarrow$Qwen3-0.6B; accuracy; $k=3$} \\
ARC-C & 1{,}150 & 54.09 & 40.17 & 54.58 & $+$13.91\,$\checkmark$ & 103.5 & $-$0.49 & $\pm$0.65 & $\times$ \\
MMLU-Redux & 5{,}632 & 43.08 & 35.12 & 43.29 & $+$7.95\,$\checkmark$ & 102.6 & $-$0.21 & $\pm$0.40 & $\times$ \\
OpenBookQA & 500 & 53.20 & 39.00 & 52.60 & $+$14.20\,$\checkmark$ & 95.8 & $+$0.60 & $\pm$1.24 & $\times$ \\
\addlinespace[3pt]
\multicolumn{10}{@{}l}{\emph{XBridge}\enspace Llama-3.1-8B$\rightarrow$Qwen2.5-7B; F1; $k=1$} \\
HotpotQA & 200 & 78.77 & 24.66 & 77.87 & $+$54.11\,$\checkmark$ & 98.3 & $+$0.90 & $\pm$1.56 & $\times$ \\
\addlinespace[3pt]
\multicolumn{10}{@{}l}{\emph{XKV$^{\dagger}$}\enspace Llama-3.2-3B$\rightarrow$Llama-3.2-3B (split); F1; $k=1$} \\
HotpotQA-br. & 500 & \devresult{51.74} & \devresult{41.31} & \devresult{51.64} & \devresult{$+$10.43}\,$\checkmark$ & \devresult{99.0} & \devresult{$+$0.10} & \devresult{$\pm$0.44} & $\times$ \\
\addlinespace[3pt]
\multicolumn{10}{@{}l}{\emph{ActComm$^{\dagger}$}\enspace Llama-3.2-3B$\rightarrow$Llama-3.1-8B; accuracy; $k=6$} \\
Col.\ Bio. & 144 & \devresult{70.83} & \devresult{78.47} & \devresult{76.62} & \devresult{$-$7.64}\,$\times$ & -- & \devresult{$-$5.79} & \devresult{$\pm$8.68} & $\times$ \\
GSM8K & 500 & \devresult{82.60} & \devresult{84.20} & \devresult{82.60} & \devresult{$-$1.60}\,$\times$ & -- & \devresult{0.00} & \devresult{$\pm$3.37} & $\times$ \\
HS Psych. & 500 & \devresult{81.20} & \devresult{83.40} & \devresult{81.53} & \devresult{$-$2.20}\,$\times$ & -- & \devresult{$-$0.33} & \devresult{$\pm$4.10} & $\times$ \\
Formal Logic & 126 & \devresult{36.51} & \devresult{44.44} & \devresult{35.45} & \devresult{$-$7.94}\,$\times$ & -- & \devresult{$+$1.06} & \devresult{$\pm$10.45} & $\times$ \\
Prof.\ Law & 500 & \devresult{45.80} & \devresult{44.60} & \devresult{43.00} & \devresult{$+$1.20}\,$\times$ & -- & \devresult{$+$2.80} & \devresult{$\pm$5.26} & $\times$ \\
Pub.\ Rel. & 110 & \devresult{60.91} & \devresult{63.64} & \devresult{59.39} & \devresult{$-$2.73}\,$\times$ & -- & \devresult{$+$1.52} & \devresult{$\pm$10.00} & $\times$ \\
\addlinespace[3pt]
\multicolumn{10}{@{}l}{\emph{Interlat}\enspace LLaMA-3.1-8B (sender and actor); success rate; $k=1$} \\
ALFWorld & 140 & \devresult{67.14} & \devresult{70.00} & \devresult{66.90} & \devresult{$-$2.86}\,$\times$ & -- & \devresult{$+$0.24} & \devresult{$\pm$5.95} & $\times$ \\
\addlinespace[3pt]
\multicolumn{10}{@{}l}{\emph{Vision Wormhole}\enspace Gemma-3-4B$\leftrightarrow$Qwen3-VL-2B; accuracy; $k=2$} \\
ARC-C & 300 & 79.00 & 81.00$^{b}$ & 80.00 & $-$6.00$^{b}$\,$\times$ & -- & $-$1.00$^{a}$ & $\pm$5.17 & $\times$ \\
GSM8K & 300 & 78.67 & 76.00$^{b}$ & 76.00 & $+$2.00$^{b}$\,$\times$ & -- & $+$2.67$^{a}$ & $\pm$4.33 & $\times$ \\
\midrule
\addlinespace[3pt]
\multicolumn{10}{@{}l}{\emph{ActComm$^{\dagger}$ (greedy)}\enspace Llama-3.2-3B$\rightarrow$Llama-3.1-8B; accuracy; $k=6$} \\
Col.\ Bio. & 144 & \devresult{77.08} & \devresult{81.25} & \devresult{82.87} & \devresult{$-$4.17} & -- & \devresult{$-$5.79} & \devresult{$\pm$7.18} & $\times$ \\
GSM8K & 500 & \devresult{86.40} & \devresult{88.40} & \devresult{86.33} & \devresult{$-$2.00} & -- & \devresult{$+$0.07} & \devresult{$\pm$3.17} & $\times$ \\
HS Psych. & 500 & \devresult{83.80} & \devresult{88.00} & \devresult{84.60} & \devresult{$-$4.20} & -- & \devresult{$-$0.80} & \devresult{$\pm$3.47} & $\times$ \\
Formal Logic & 126 & \devresult{39.68} & \devresult{43.65} & \devresult{42.86} & \devresult{$-$3.97} & -- & \devresult{$-$3.17} & \devresult{$\pm$9.39} & $\times$ \\
Prof.\ Law & 500 & \devresult{50.40} & \devresult{48.80} & \devresult{46.93} & \devresult{$+$1.60} & -- & \devresult{$+$3.47} & \devresult{$\pm$4.17} & $\times$ \\
Pub.\ Rel. & 110 & \devresult{68.18} & \devresult{63.64} & \devresult{63.33} & \devresult{$+$4.55} & -- & \devresult{$+$4.85} & \devresult{$\pm$6.82} & $\times$ \\
\addlinespace[3pt]
\multicolumn{10}{@{}l}{\emph{ActComm$^{\dagger}$ (HotpotQA)}\enspace Llama-3.2-3B$\rightarrow$Llama-3.1-8B; F1; $k=1$} \\
HotpotQA-br. & 500 & \devresult{18.70} & \devresult{21.01} & \devresult{20.27} & \devresult{$-$2.31} & -- & \devresult{$-$1.57} & \devresult{$\pm$2.25} & $\times$ \\
\bottomrule
\end{tabular}
\end{table}

\begin{table}[t]
\centering
\footnotesize
\setlength{\tabcolsep}{4pt}
\caption{\textbf{Other controls and reproduction fidelity of the audited cells of prior methods.} Noise and Text: correct $-$ control, paired on shared items, with the verdict of its paired-bootstrap interval at $0.05/k$ ($\checkmark$ above 0, $\times$ contains 0, $\times{\downarrow}$ below 0); text is each paper's own text condition. Published: the paper's score for the channel (Method), the receiver alone (No msg.) and its text condition, with ours $-$ published in parentheses; --: arm not run or no published number (Appendix~\ref{app:audit-protocol}). $^{+}$Positive control. $^{\dagger}$Reimplementation without public code; its absolute levels are not comparable with the paper's.}
\label{tab:audit-controls}
\begin{tabular}{@{}llccccc@{}}
\toprule
& & \multicolumn{2}{c}{Correct $-$ control} & \multicolumn{3}{c}{Published (ours $-$ published)} \\
\cmidrule(lr){3-4}\cmidrule(l){5-7}
Method & Dataset & Noise & Text & Method & No msg. & Text \\
\midrule
xRAG$^{+}$ & TriviaQA & \devresult{$+$7.50}\,$\checkmark$ & \devresult{$-$0.23}\,$\times$ & 65.77 (\devresult{$-$0.14}) & 57.08 (\devresult{$-$0.18}) & -- \\
\midrule
C2C & ARC-C & -- & -- & 54.52 ($-$0.43) & 41.04 ($-$0.87) & -- \\
 & MMLU-Redux & -- & -- & 42.92 ($+$0.16) & 35.53 ($-$0.41) & -- \\
 & OpenBookQA & -- & -- & 52.60 ($+$0.60) & 39.20 ($-$0.20) & -- \\
\addlinespace[2pt]
XBridge & HotpotQA & -- & -- & 78.80 ($-$0.03) & -- & -- \\
\addlinespace[2pt]
XKV$^{\dagger}$ & HotpotQA-br. & \devresult{$-$2.06}\,$\times{\downarrow}$ & -- & -- & -- & -- \\
\addlinespace[2pt]
ActComm$^{\dagger}$ & Col.\ Bio. & \devresult{$-$3.47}\,$\times$ & \devresult{$+$2.08}\,$\times$ & -- & -- & -- \\
 & GSM8K & \devresult{$-$1.00}\,$\times$ & \devresult{$+$6.00}\,$\checkmark$ & 64.00 (\devresult{$+$18.60}) & 60.00 (\devresult{$+$24.20}) & -- \\
 & HS Psych. & \devresult{$+$0.20}\,$\times$ & \devresult{$+$2.00}\,$\times$ & -- & -- & -- \\
 & Formal Logic & \devresult{$-$2.38}\,$\times$ & \devresult{$-$7.94}\,$\times$ & -- & -- & -- \\
 & Prof.\ Law & \devresult{$+$2.80}\,$\times$ & \devresult{$+$5.00}\,$\times$ & -- & 20.00 (\devresult{$+$24.60}) & -- \\
 & Pub.\ Rel. & \devresult{$-$1.82}\,$\times$ & \devresult{0.00}\,$\times$ & -- & -- & -- \\
\addlinespace[2pt]
Interlat & ALFWorld & \devresult{$+$1.43}\,$\times$ & -- & 70.71 (\devresult{$-$3.57}) & 63.57 (\devresult{$+$6.43}) & -- \\
\addlinespace[2pt]
Vision Wormhole & ARC-C & -- & $-$7.00\,$\times{\downarrow}$ & 80.50 ($-$1.50) & -- & 86.00 (0.00) \\
 & GSM8K & -- & $-$2.00\,$\times$ & 77.60 ($+$1.07) & -- & 80.80 ($-$0.13) \\
\bottomrule
\end{tabular}
\end{table}

Figure~\ref{fig:audit_swap} plots Retained for the configurations with a significant gain.
Table~\ref{tab:audit-cells} gives every audited cell with its
corrected interval, and Table~\ref{tab:audit-controls} the noise and text controls with the reproduction against the
published numbers. Retained, the share of the gain that remains after the message is replaced by another item's,
summarizes each configuration under its stated intervention; where the intervention replaces only part of what is sent, as
for XBridge's latent branch with its lexical anchors kept, the value is not on one scale with rows whose whole message is
replaced.
Retained is (swapped $-$ no message)/(correct $-$ no message) in percent, shown only where correct significantly beats no
message and not clipped at 0 or 100. The two appendix-only variants of ActComm$^{\dagger}$ use greedy decoding instead of the
paper's nucleus sampling, the second on HotpotQA bridge; no verdict on their gain was computed, so Retained is not shown for
them. In the reproduction columns, Interlat's no-message score is its No-Comm variant and xRAG's is the receiver without
retrieval; XKV$^{\dagger}$'s published F1 is given in Appendix~\ref{app:audit-methods}. %
Vision Wormhole's no-message pairs cover 100 of its 300 items: its gain is the paired difference on them, $-6.00$ (ARC-C) and $+2.00$ (GSM8K), rather than the difference between the full arm means ($-2.00$, $+2.67$); its $\dpair$ is paired on all 300 items. An interval containing zero does not establish equivalence, absence of information, or unchanged predictions.
\section{Results of \method}
\label{app:bok}\label{app:results}

\method was developed after PreLat-G, the earlier greedy-teacher recipe, had been
scored on the locked tests (Appendix~\ref{app:greedy}), and the reading rule of each evaluation here was written down before it ran.

\subsection{Test-Set Evaluation}
\label{app:bok-test}
One seed of \method was scored once on the three in-mixture locked test sets, after PreLat-G had been scored on them
(Appendix~\ref{app:greedy}). The look ran on an RTX PRO 6000 in one job with the no-message and
greedy text references and with the text sender fine-tuned on the same selected messages; a second look scored the one-stage recipe
(Section~\ref{sec:res-why}). Table~\ref{tab:app-bok-test} gives the
routes, pairing effects and $\GR$, also on the test items unexposed to the training sources, and Table~\ref{tab:app-bok-test-cmp}
gives the paired comparisons in both paragraph orders.

\begin{table}[!htbp]
\centering
\footnotesize
\setlength{\tabcolsep}{3pt}
\caption{\textbf{\method on the locked tests (seed~0).} Routes on the same items (permuted paragraph order, fixed $n$ of 115 / 127 / 102); Swapped: mean of three other items' messages; Text: the base sender's greedy messages. Unexposed: the items that share no ID, question 13-gram or gold paragraph with the training pools or the Stage-1 frame (Appendix~\ref{app:splits}); Text $-$ \method on these items is in the last column. Original-order and comparison values: Table~\ref{tab:app-bok-test-cmp}.}
\label{tab:app-bok-test}
\begin{tabular}{llrrrrlll}
\toprule
Set ($n$) & Items & No msg. & Text & \method & Swapped & $\dpair$ & $\GR$ & Text $-$ \method \\
\midrule
HotpotQA (1000) & all & 14.92 & 66.01 & 70.64 & 5.97 & $+$64.7 $\pm$ 2.4 & 1.09 $\pm$ 0.05 &  \\
MuSiQue (790) & all & 9.93 & 38.12 & 42.06 & 6.03 & $+$36.0 $\pm$ 3.1 & 1.14 $\pm$ 0.13 &  \\
2Wiki (1000) & all & 12.21 & 51.27 & 64.82 & 3.86 & $+$61.0 $\pm$ 2.7 & 1.35 $\pm$ 0.09 &  \\
\midrule
HotpotQA (142) & unexposed &  &  & 67.68 &  & $+$61.1 $\pm$ 6.6 & 1.11 $\pm$ 0.16 & $-$5.7 $\pm$ 7.3 \\
MuSiQue (402) & unexposed &  &  & 44.51 &  & $+$37.7 $\pm$ 4.2 & 1.23 $\pm$ 0.20 & $-$6.2 $\pm$ 4.5 \\
2Wiki (490) & unexposed &  &  & 62.97 &  & $+$59.4 $\pm$ 3.88 & 1.33 $\pm$ 0.14 & $-$12.4 $\pm$ 4.4 \\
\bottomrule
\end{tabular}
\end{table}

\begin{table}[!htbp]
\centering
\footnotesize
\setlength{\tabcolsep}{4pt}
\caption{\textbf{Locked-test comparisons with the one-stage recipe and the rank-16 text sender (one seed each).} One-stage recipe: no reader pretraining and no message-conditioned stage. Text sender: the base sender with a LoRA adapter of \method's rank (16), fine-tuned on the same selected messages. In the permuted order, \method is above the text sender and above the one-stage recipe (macro intervals above zero); the one-stage recipe and the text sender are not significantly different.}
\label{tab:app-bok-test-cmp}
\begin{tabular}{lllll}
\toprule
 & HotpotQA & MuSiQue & 2Wiki & Macro \\
\midrule
\multicolumn{5}{l}{\emph{F1, permuted paragraph order}} \\
\method (selected teacher) & 70.64 & 42.06 & 64.82 & 59.17 \\
One-stage recipe & 67.00 & 38.97 & 61.16 & 55.71 \\
Text sender, same messages & 68.11 & 38.24 & 56.97 & 54.44 \\
Base sender's greedy text & 66.01 & 38.12 & 51.27 & 51.80 \\
\multicolumn{5}{l}{\emph{Paired differences, permuted order}} \\
\method $-$ text sender & $+$2.53$^{+2.56}_{-2.51}$ & $+$3.82 $\pm$ 3.31 & $+$7.86 $\pm$ 2.72 & $+$4.73 $\pm$ 1.69 \\
\method $-$ one-stage & $+$3.64 $\pm$ 1.90 & $+$3.09 $\pm$ 2.78 & $+$3.66 $\pm$ 2.11 & $+$3.46 $\pm$ 1.29 \\
One-stage $-$ text sender & $-$1.11 $\pm$ 2.65 & $+$0.73 $\pm$ 3.38 & $+$4.20 $\pm$ 2.81 & $+$1.27 $\pm$ 1.71 \\
\midrule
\multicolumn{5}{l}{\emph{F1, original paragraph order}} \\
\method (selected teacher) & 70.67 & 42.50 & 64.73 & 59.30 \\
One-stage recipe & 67.99 & 39.60 & 61.11 & 56.23 \\
Text sender, same messages & 67.67 & 37.03 & 57.28 & 53.99 \\
Base sender's greedy text & 66.10 & 38.50 & 52.42 & 52.34 \\
\multicolumn{5}{l}{\emph{Paired differences, original order}} \\
\method $-$ text sender & $+$3.00 $\pm$ 2.51 & $+$5.47 $\pm$ 3.29 & $+$7.45 $\pm$ 2.62 & $+$5.31 $\pm$ 1.62 \\
\method $-$ one-stage & $+$2.68 $\pm$ 1.98 & $+$2.90 $\pm$ 2.60 & $+$3.62 $\pm$ 2.19 & $+$3.07 $\pm$ 1.27 \\
One-stage $-$ text sender & $+$0.32 $\pm$ 2.58 & $+$2.57 $\pm$ 3.17 & $+$3.83 $\pm$ 2.84 & $+$2.24 $\pm$ 1.66 \\
\bottomrule
\end{tabular}
\end{table}

\paragraph{Further seeds and evidence interventions.} A later evaluation scored seeds 1 and 2 of \method on the same test sets and gave
every seed two interventions on the sender's input: its evidence with the gold paragraphs deleted, or only the question
(Table~\ref{tab:app-bok-seeds}). The pairing effect is positive for every seed and set.
\method scores above the base sender's text messages in eight of the nine seed--set cells; for seed~2 on MuSiQue it is not significantly different
from them ($+$1.7 $\pm$ 3.4 F1). Macro F1 over the three seeds is 59.05 $\pm$ 0.17. Under either intervention, \method is at most
4.1 F1 above no message on every set and seed, and 30.3 to 57.5 F1 below its score with the full evidence. Deleting the gold
paragraphs on HotpotQA leaves a small gain over no message for every seed ($+$2.8 to $+$4.1), so the remaining paragraphs keep some
information.
In development (dev\_rs), matched-noise inputs stay within 0.8 F1 of no message for every seed and dataset, every interval
including zero, and the constant input scores 2.2 to 6.7 F1 below no message, every interval below zero except MuSiQue's for seed~0
($-$2.2 $\pm$ 2.5). Against the
two text senders trained on the same selected messages, with three seeds each as well (their seeds 1 and 2 trained later with the
seed-0 recipe, only the seed changed), \method's macro F1 is higher than both, per item averaged over the seeds
(Table~\ref{tab:app-bok-txtseeds}). Seed by seed, \method is above the rank-16 sender in all three pairs and above the rank-69
sender in two; the pair of seed~2 is not significantly different.

\begin{table}[!htbp]
\centering
\footnotesize
\setlength{\tabcolsep}{4pt}
\caption{\textbf{\method's three training seeds on the locked tests.} First column: the seed and the Stage-3 step of its selected checkpoint; items, references and fixed $n$ as for seed~0 (Table~\ref{tab:app-bok-test}). Permuted paragraph order, except the two evidence interventions (original order): the sender reads its evidence with the gold paragraphs deleted, or only the question. \method $-$ text: against the base sender's greedy text messages on the same items. Bottom: mean $\pm$ SD over the three seeds.}
\label{tab:app-bok-seeds}
\begin{tabular}{lllll}
\toprule
Seed (step) & Quantity & HotpotQA & MuSiQue & 2Wiki \\
\midrule
0 (1800) & F1 & 70.64 & 42.06 & 64.82 \\
 & $\dpair$ & $+$64.7 $\pm$ 2.4 & $+$36.0 $\pm$ 3.1 & $+$61.0 $\pm$ 2.7 \\
 & $\GR$ & 1.09 $\pm$ 0.05 & 1.14 $\pm$ 0.13 & 1.35 $\pm$ 0.09 \\
 & \method $-$ text & $+$4.6 $\pm$ 2.5 & $+$3.9 $\pm$ 3.4 & $+$13.6 $\pm$ 3.0 \\
 & Gold removed $-$ no msg. & $+$2.8 $\pm$ 2.1 & $+$0.4 $\pm$ 1.9 & $-$0.2 $\pm$ 1.8 \\
 & Question only $-$ no msg. & $-$0.3 $\pm$ 1.8 & $-$2.1 $\pm$ 1.6 & $-$0.8 $\pm$ 1.8 \\
\midrule
1 (4000) & F1 & 71.47 & 41.47 & 64.45 \\
 & $\dpair$ & $+$65.0 $\pm$ 2.5 & $+$36.0 $\pm$ 3.1 & $+$61.4 $\pm$ 2.6 \\
 & $\GR$ & 1.11 $\pm$ 0.05 & 1.12 $\pm$ 0.12 & 1.34 $\pm$ 0.09 \\
 & \method $-$ text & $+$5.5 $\pm$ 2.5 & $+$3.3 $\pm$ 3.2 & $+$13.2 $\pm$ 3.2 \\
 & Gold removed $-$ no msg. & $+$4.1 $\pm$ 2.2 & $-$0.8 $\pm$ 1.7 & $-$0.9 $\pm$ 1.8 \\
 & Question only $-$ no msg. & $-$0.8 $\pm$ 1.9 & $-$2.0 $\pm$ 1.6 & $-$2.7 $\pm$ 1.7 \\
\midrule
2 (4000) & F1 & 71.22 & 39.79 & 65.57 \\
 & $\dpair$ & $+$63.2 $\pm$ 2.6 & $+$34.15 $\pm$ 3.0 & $+$61.9 $\pm$ 2.6 \\
 & $\GR$ & 1.10 $\pm$ 0.05 & 1.06 $\pm$ 0.12 & 1.37 $\pm$ 0.09 \\
 & \method $-$ text & $+$5.2 $\pm$ 2.5 & $+$1.7 $\pm$ 3.4 & $+$14.3 $\pm$ 3.0 \\
 & Gold removed $-$ no msg. & $+$3.2 $\pm$ 2.2 & $-$0.5 $\pm$ 1.9 & $-$0.8 $\pm$ 1.8 \\
 & Question only $-$ no msg. & $+$0.7 $\pm$ 1.9 & $-$2.8 $\pm$ 1.5 & $-$4.2 $\pm$ 1.7 \\
\midrule
Mean $\pm$ SD & F1 & 71.11 $\pm$ 0.43 & 41.10 $\pm$ 1.18 & 64.94 $\pm$ 0.57 \\
 & $\dpair$ & 64.3 $\pm$ 1.0 & 35.4 $\pm$ 1.1 & 61.4 $\pm$ 0.5 \\
 & $\GR$ & 1.10 $\pm$ 0.01 & 1.11 $\pm$ 0.04 & 1.35 $\pm$ 0.01 \\
\bottomrule
\end{tabular}
\end{table}

\begin{table}[!htbp]
\centering
\footnotesize
\setlength{\tabcolsep}{4pt}
\caption{\textbf{Locked-test differences between \method and the text senders fine-tuned on its selected messages, three training seeds each} (F1, permuted order; $\pm$ half the width of the 95\% paired bootstrap interval, the macro interval stratified over the three sets). Seeds averaged: per item, the mean over \method's seeds 0--2 minus the mean over the sender's seeds 0--2. Rank 16: \method's rank; rank 69: as many trainable parameters as \method; seeds 1 and 2 of both senders were trained later with the seed-0 recipe, only the seed changed. \method is above both senders in the seed-averaged macro and in five of the six seed-matched pairs; the rank-69 pair of seed~2 is not significantly different.}
\label{tab:app-bok-txtseeds}
\begin{tabular}{lllll}
\toprule
 & HotpotQA & MuSiQue & 2Wiki & Macro \\
\midrule
\multicolumn{5}{l}{\emph{Seeds averaged per item (three seeds each)}} \\
\method $-$ rank 16 & $+$2.24 $\pm$ 1.96 & $+$2.28 $\pm$ 2.46 & $+$9.14 $\pm$ 2.14 & $+$4.55 $\pm$ 1.26 \\
\method $-$ rank 69 & $+$1.80$^{+1.75}_{-1.81}$ & $+$0.82 $\pm$ 2.35 & $+$4.93 $\pm$ 1.88 & $+$2.52 $\pm$ 1.16 \\
\multicolumn{5}{l}{\emph{Seed-matched pairs (\method's seed $k$ $-$ the sender's seed $k$)}} \\
Rank 16, seed~0 & $+$2.53$^{+2.56}_{-2.51}$ & $+$3.82 $\pm$ 3.31 & $+$7.86 $\pm$ 2.72 & $+$4.73 $\pm$ 1.69 \\
Rank 16, seed~1 & $+$2.22 $\pm$ 2.45 & $+$0.90 $\pm$ 3.28 & $+$8.06 $\pm$ 2.88 & $+$3.73 $\pm$ 1.67 \\
Rank 16, seed~2 & $+$1.96 $\pm$ 2.46 & $+$2.14 $\pm$ 3.26 & $+$11.50 $\pm$ 2.82 & $+$5.20 $\pm$ 1.64 \\
Rank 69, seed~0 & $+$1.93 $\pm$ 2.48 & $+$3.92 $\pm$ 3.27 & $+$5.40 $\pm$ 2.69 & $+$3.75 $\pm$ 1.64 \\
Rank 69, seed~1 & $+$1.54 $\pm$ 2.42 & $+$0.99 $\pm$ 3.18 & $+$5.00 $\pm$ 2.71 & $+$2.51 $\pm$ 1.60 \\
Rank 69, seed~2 & $+$1.92 $\pm$ 2.49 & $-$2.44 $\pm$ 3.13 & $+$4.39 $\pm$ 2.61 & $+$1.29 $\pm$ 1.60 \\
\bottomrule
\end{tabular}
\end{table}

\subsection{Development Results}
\label{app:bok-dev}
Table~\ref{tab:app-bok-dev} gives the three seeds on dev\_rs next to PreLat-G's three-seed mean and SD, and
Table~\ref{tab:app-bok-2x2} the teacher $\times$ training-recipe comparison at seed~0 and the text senders fine-tuned on the selected
messages, one of them with as many trainable parameters as \method. Each selected-teacher checkpoint was also chosen on dev\_rs, so
these values are selection-optimistic.

\begin{table}[!htbp]
\centering
\footnotesize
\setlength{\tabcolsep}{4pt}
\caption{\textbf{\method in development (dev\_rs, permuted order).} F1 per seed, with $\GR$ in parentheses. The greedy-teacher seeds (PreLat-G) were trained and scored on another GPU type (B200). Every one of the nine same-seed, same-dataset differences is positive (smallest \devresult{$+$5.29} F1). dev\_rs also selected the checkpoints (selection-optimistic); the selected teacher uses the gold answer. Bottom row: the greedy text route and no message of \method's runs, the references of their $\GR$; the greedy-teacher seeds' $\GR$ uses their own references.}
\label{tab:app-bok-dev}
\begin{tabular}{lllll}
\toprule
Recipe & HotpotQA & MuSiQue & 2Wiki & Macro \\
\midrule
Selected, seed 0 & \devresult{70.40} (\devresult{1.08}) & \devresult{45.90} (\devresult{1.19}) & \devresult{63.29} (\devresult{1.29}) & \devresult{59.86} \\
Selected, seed 1 & \devresult{71.96} (\devresult{1.11}) & \devresult{48.52} (\devresult{1.27}) & \devresult{63.60} (\devresult{1.30}) & \devresult{61.36} \\
Selected, seed 2 & \devresult{70.08} (\devresult{1.07}) & \devresult{46.45} (\devresult{1.21}) & \devresult{63.90} (\devresult{1.31}) & \devresult{60.14} \\
Selected, mean $\pm$ SD & \devresult{70.81} $\pm$ \devresult{1.01} & \devresult{46.96} $\pm$ \devresult{1.38} & \devresult{63.60} $\pm$ \devresult{0.30} & \devresult{60.46} $\pm$ \devresult{0.80} \\
Greedy, mean $\pm$ SD & \devresult{64.93} $\pm$ \devresult{1.63} & \devresult{35.50} $\pm$ \devresult{4.63} & \devresult{53.11} $\pm$ \devresult{0.99} & \devresult{51.18} $\pm$ \devresult{1.08} \\
Text (greedy) / no message & \devresult{66.36} / \devresult{15.04} & \devresult{39.61} / \devresult{6.87} & \devresult{51.54} / \devresult{11.04} &  \\
\bottomrule
\end{tabular}
\end{table}

\begin{table}[!htbp]
\centering
\footnotesize
\setlength{\tabcolsep}{4pt}
\caption{\textbf{Teacher $\times$ training recipe and same-message text senders (development, dev\_rs, permuted order, seed~0).} One-stage: the sender adapter and the encoder trained in a single prompt-only stage from scratch, the encoder's output rescaled directly to the receiver's embedding scale (no reader pretraining, no message-conditioned stage). $^{a}$Trained on B200 and re-scored on RTX PRO 6000 like the other rows (\devresult{52.42} on B200). $^{b}$\devresult{39{,}567{,}360} trainable parameters against \method's \devresult{39{,}469{,}056}. Selection-optimistic (dev\_rs also selected the checkpoints).}
\label{tab:app-bok-2x2}
\begin{tabular}{lllll}
\toprule
 & HotpotQA & MuSiQue & 2Wiki & Macro \\
\midrule
\multicolumn{5}{l}{\emph{F1 (seed 0, RTX PRO 6000)}} \\
Greedy teacher, full recipe$^{a}$ & \devresult{64.64} & \devresult{40.60} & \devresult{51.78} & \devresult{52.34} \\
Greedy teacher, one-stage & \devresult{57.29} & \devresult{26.81} & \devresult{46.23} & \devresult{43.44} \\
Selected teacher, one-stage & \devresult{66.47} & \devresult{43.98} & \devresult{60.27} & \devresult{56.91} \\
Selected teacher, full recipe & \devresult{70.40} & \devresult{45.90} & \devresult{63.29} & \devresult{59.86} \\
\multicolumn{5}{l}{\emph{Paired differences}} \\
Selected $-$ greedy, one-stage & \devresult{$+$9.18 $\pm$ 2.40} & \devresult{$+$17.17 $\pm$ 4.85} & \devresult{$+$14.05 $\pm$ 3.32} & \devresult{$+$13.47 $\pm$ 2.12} \\
Recipe, greedy (full $-$ one-stage) & \devresult{$+$7.35 $\pm$ 2.59} & \devresult{$+$13.79 $\pm$ 4.79} & \devresult{$+$5.55 $\pm$ 3.38} & \devresult{$+$8.90 $\pm$ 2.13} \\
Recipe, selected (full $-$ one-stage) & \devresult{$+$3.93 $\pm$ 2.29} & \devresult{$+$1.92 $\pm$ 5.26} & \devresult{$+$3.02 $\pm$ 2.95} & \devresult{$+$2.95 $\pm$ 2.14} \\
\midrule
\multicolumn{5}{l}{\emph{Text senders fine-tuned on the selected messages (seed 0)}} \\
LoRA rank 16 & \devresult{68.11} & \devresult{46.18} & \devresult{55.39} & \devresult{56.56} \\
LoRA rank 69$^{b}$ & \devresult{69.15} & \devresult{45.75} & \devresult{59.51} & \devresult{58.14} \\
\method $-$ rank 16 & \devresult{$+$2.29 $\pm$ 2.93} & \devresult{$-$0.28 $\pm$ 6.40} & \devresult{$+$7.90 $\pm$ 3.68} & \devresult{$+$3.30 $\pm$ 2.62} \\
\method $-$ rank 69 & \devresult{$+$1.24 $\pm$ 2.82} & \devresult{$+$0.15 $\pm$ 6.23} & \devresult{$+$3.78 $\pm$ 3.72} & \devresult{$+$1.72 $\pm$ 2.62} \\
\bottomrule
\end{tabular}
\end{table}

\clearpage
\subsection{Text Senders Trained on the Selected Messages}
\label{app:bok-text}
The teacher selection uses gold answers during training, as does T12, a text sender of the greedy-teacher study: the base sender
with a rank-16 LoRA adapter fine-tuned on its own sampled messages that led the receiver to the gold answer. T15 is the same kind
of adapter fine-tuned without labels, on messages kept when at least three of five receiver answers agreed. A third look
scored T12, T15 and the rank-69 text sender once more on the three in-mixture locked
tests, on an RTX PRO 6000 with test messages regenerated there, and paired each with \method's seed~0 from the first look
(Table~\ref{tab:app-bok-txt}). In the permuted order, \method is above the rank-69 sender and T15 and not significantly different from T12. On
this GPU type, the macro F1 of T12 and T15 is within 0.5 of their earlier values.

\begin{table}[!htbp]
\centering
\footnotesize
\setlength{\tabcolsep}{3pt}
\caption{\textbf{Trained text senders on the locked tests (one seed each).} Text F1 in the permuted order with $\GR$ in parentheses; \method $-$ C: paired differences, $\pm$ half the width of the 95\% interval. The senders are described in Appendix~\ref{app:bok-text}. B200 rows: the earlier look of the same artifacts. By the macro interval in the permuted order, \method is not significantly different from T12 and is above T15 and the rank-69 sender. This job's own no-message and base-text arms have the same means as the first look's.}
\label{tab:app-bok-txt}
\begin{tabular}{lllll}
\toprule
Sender & HotpotQA & MuSiQue & 2Wiki & Macro \\
\midrule
\method (selected teacher) & 70.64 (1.09) & 42.06 (1.14) & 64.82 (1.35) & 59.17 (1.19) \\
\midrule
T12: rejection sampling (gold) & 69.90 (1.08) & 41.18 (1.11) & 62.40 (1.29) & 57.83 (1.16) \\
\quad \method $-$ T12, permuted & $+$0.73 $\pm$ 2.42 & $+$0.88 $\pm$ 3.32 & $+$2.42 $\pm$ 2.69 & $+$1.34 $\pm$ 1.62 \\
\quad \method $-$ T12, original & $+$0.22 $\pm$ 2.42 & $+$1.22 $\pm$ 3.42 & $+$1.62 $\pm$ 2.67 & $+$1.02 $\pm$ 1.64 \\
\quad T12 on B200, permuted & 69.58 & 41.10 & 61.48 &  \\
\midrule
T15: majority vote (no labels) & 70.40 (1.09) & 37.38 (0.97) & 54.24 (1.08) & 54.01 (1.05) \\
\quad \method $-$ T15, permuted & $+$0.23 $\pm$ 2.42 & $+$4.68 $\pm$ 3.29 & $+$10.58 $\pm$ 2.74 & $+$5.16 $\pm$ 1.64 \\
\quad \method $-$ T15, original & $+$2.72 $\pm$ 2.44 & $+$3.50 $\pm$ 3.26 & $+$10.66 $\pm$ 2.82 & $+$5.63 $\pm$ 1.65 \\
\quad T15 on B200, permuted & 69.85 & 38.99 & 54.47 &  \\
\midrule
Rank 69, selected messages & 68.71 (1.05) & 38.14 (1.00) & 59.42 (1.21) & 55.42 (1.09) \\
\quad \method $-$ rank 69, permuted & $+$1.93 $\pm$ 2.48 & $+$3.92 $\pm$ 3.27 & $+$5.40 $\pm$ 2.69 & $+$3.75 $\pm$ 1.64 \\
\quad \method $-$ rank 69, original & $+$2.09 $\pm$ 2.46 & $+$4.69 $\pm$ 3.36 & $+$6.86 $\pm$ 2.72 & $+$4.55 $\pm$ 1.66 \\
\bottomrule
\end{tabular}
\end{table}

\paragraph{A text system that also trains the receiver side.}
The same look scored one more system, T14, which sends T12's messages and also trains 16 receiver-side vectors with the
gold-answer cross-entropy. Unlike the text senders above, it trains parameters on the receiver side, which \method keeps frozen
during communication training, so we report it separately (Table~\ref{tab:app-bok-t14}). In the permuted order T14 is above
\method's seed~0 (macro F1 2.38 $\pm$ 1.61 higher), the highest score we measured. In T14's earlier look, its sender's
question-only text scored more than 5 F1 above no message on all three sets, which we report as a property of that system. On
this GPU type, its macro F1 is within 0.5 of its earlier value.

\begin{table}[!htbp]
\centering
\footnotesize
\setlength{\tabcolsep}{3pt}
\caption{\textbf{A text system that also trains the receiver side, on the locked tests (one seed).} T14: T12's messages with 16 vectors trained on the receiver side. Rows and columns as in Table~\ref{tab:app-bok-txt}. By the macro interval in the permuted order, \method is below T14.}
\label{tab:app-bok-t14}
\begin{tabular}{lllll}
\toprule
Sender & HotpotQA & MuSiQue & 2Wiki & Macro \\
\midrule
\method (selected teacher) & 70.64 (1.09) & 42.06 (1.14) & 64.82 (1.35) & 59.17 (1.19) \\
\midrule
T14: T12 + receiver vectors (gold) & 71.63 (1.11) & 45.38 (1.26) & 67.66 (1.42) & 61.55 (1.26) \\
\quad \method $-$ T14, permuted & $-$0.99 $\pm$ 2.29 & $-$3.32 $\pm$ 3.27 & $-$2.83 $\pm$ 2.65 & $-$2.38 $\pm$ 1.61 \\
\quad \method $-$ T14, original & $-$0.77 $\pm$ 2.38 & $-$4.14 $\pm$ 3.38 & $-$3.03 $\pm$ 2.62 & $-$2.65 $\pm$ 1.63 \\
\quad T14 on B200, permuted & 70.93 & 45.90 & 67.11 &  \\
\bottomrule
\end{tabular}
\end{table}

\paragraph{Training configurations.} Table~\ref{tab:app-bok-config} lists the training settings of \method, the one-stage recipe
and the text senders of Table~\ref{tab:main-results}. The text senders share \method's batch composition, optimizer,
schedule, early stopping and selection rule, and the two trained on the selected messages also its pools; they differ in the
objective and the trainable modules, and the rank-69 adapter has about as many trainable parameters as \method.

\begin{table}[!htbp]
\centering
\footnotesize
\setlength{\tabcolsep}{3pt}
\caption{\textbf{Training configurations of the compared systems.} Batch composition, optimizer, schedule and early stopping are shared (Table~\ref{tab:app-hparams}), as is the selection rule (Appendix~\ref{app:eval-protocol}). T12, from the greedy-teacher study, keeps the sender's own samples whose answer reached F1 1. Training items (HotpotQA / MuSiQue / 2Wiki): the pools, 50,812 / 12,748 / 14,000; T12 44,963 / 9,741 / 12,825. GPU-hours: job wall-clock including selection, on an RTX PRO 6000 except T12 (B200; two sampling and two fine-tuning rounds). Not included: Stage~1 (2.06 hours), whose reader only \method uses, and the selected teacher messages (9.85 RTX PRO 6000 hours and 11.76 B200 hours of reused HotpotQA samples), which the first five columns share.}
\label{tab:app-bok-config}
\begin{tabular}{lcccccc}
\toprule
& \multicolumn{2}{c}{\method} & One-stage & \multicolumn{2}{c}{Text SFT} & T12 \\
\cmidrule(lr){2-3}\cmidrule(lr){5-6}
& Stage 2 & Stage 3 & & rank 16 & rank 69 & \\
\midrule
Objective & \multicolumn{3}{c}{KL at the gold-answer tokens} & \multicolumn{3}{c}{cross-entropy on the target message} \\
Targets & \multicolumn{5}{c}{selected teacher messages} & gold-reaching samples \\
Training items & \multicolumn{5}{c}{77,560} & 67,529 \\
Trainable & \multicolumn{3}{c}{sender LoRA and encoder} & \multicolumn{3}{c}{sender LoRA} \\
LoRA rank & 16 & 16 & 16 & 16 & 69 & 16 \\
Parameters (M) & \multicolumn{2}{c}{39.47} & 39.47 & 9.18 & 39.57 & 9.18 \\
Receiver input & \multicolumn{2}{c}{frozen Stage-1 reader} & own output layer & \multicolumn{3}{c}{text message} \\
Learning rate & $2{\cdot}10^{-4}$ & $10^{-4}$ & $10^{-4}$ & $2{\cdot}10^{-4}$ & $2{\cdot}10^{-4}$ & $2{\cdot}10^{-4}$ \\
Steps run / selected & 7600 / 4200 & 4400 / 1800 & 6600 / 4600 & 3000 / 1600 & 4800 / 4800 & 3400 / 1800 \\
Paragraph order & original & \multicolumn{5}{c}{permuted} \\
Order seed & 0 & 1 & 1 & 1000 & 1000 & 1000 \\
Selection & best dev\_sel F1 & \multicolumn{5}{c}{pairing screen on dev\_sel, top 3 re-scored on dev\_rs} \\
GPU-hours & \multicolumn{2}{c}{63.66} & 33.49 & 15.71 & 25.28 & 51.10 (B200) \\
\bottomrule
\end{tabular}
\end{table}

\subsection{Zero-Shot and Answer-Edit Tests}
\label{app:bok-zs}
A fourth look scored \method's seed~0 once on the two zero-shot locked tests and on
the answer-edit items of HotpotQA, 2Wiki and SQuAD-P4 (300 per set), on an RTX PRO 6000 (Table~\ref{tab:app-bok-zs-seeds}). On the
zero-shot sets the message length is fixed at the median over the three selected-teacher training pools, 115; the TriviaQA subset
is formed from this run's own no-message arm and has 298 items. On all 1,000 TriviaQA items the pairing effect is 36.63 $\pm$
2.84 F1. The correct arm, re-scored on HotpotQA and 2Wiki, equals the first look's item by item.

A later look scored seeds 1 and 2 under the same protocol
(Table~\ref{tab:app-bok-zs-seeds}). The message length, the TriviaQA subset, the edited items and the text messages are those of
seed~0, and each seed's correct arm equals its earlier look item by item. The pairing effect stays positive on both zero-shot sets
for every seed (34.6 $\pm$ 2.0 F1 on all 1,000 TriviaQA items over the three seeds). Averaged over the seeds, the latent route
follows the edited answer less often than text on HotpotQA and SQuAD-P4 and over the three sets (18.96\% against 26.00\%), and is
not significantly different from it on 2Wiki.

\begin{table}[!htbp]
\centering
\footnotesize
\setlength{\tabcolsep}{3pt}
\caption{\textbf{Zero-shot pairing and answer-edit following for \method's three seeds (locked tests).} Top: $\dpair$ (permuted order) and $\GR$ on SQuAD-P4 (1,000 items, intervals resampled by article) and the TriviaQA in-passage subset (298 items, the same for every seed). Bottom: on 300 edited items per set, the share of answers that give the substituted string, latent minus text (original paragraph order; the text messages are the same for every seed). Latent macro follow rates: 19.56, 19.11, 18.22 (seed-averaged 18.96). Seed-averaged: per item, the mean over the seeds of the latent follow indicator.}
\label{tab:app-bok-zs-seeds}
\begin{tabular}{lllll}
\toprule
Seed & SQuAD-P4 $\dpair$ & $\GR$ & TriviaQA subset $\dpair$ & $\GR$ \\
\midrule
0 & 59.5 $\pm$ 3.9 & 0.80 $\pm$ 0.05 & 69.2 $\pm$ 4.7 & 0.99 $\pm$ 0.05 \\
1 & 57.9 $\pm$ 4.7 & 0.78 $\pm$ 0.06 & 68.7 $\pm$ 5.1 & 0.98 $\pm$ 0.05 \\
2 & 60.0 $\pm$ 4.6 & 0.81 $\pm$ 0.05 & 67.9 $\pm$ 4.9 & 0.99 $\pm$ 0.05 \\
Mean $\pm$ SD & 59.1 $\pm$ 1.1 & 0.80 $\pm$ 0.02 & 68.6 $\pm$ 0.7 & 0.99 $\pm$ 0.01 \\
\midrule
Latent $-$ text follow & HotpotQA & 2Wiki & SQuAD-P4 & Macro \\
\midrule
Text follow (\%) & 25.67 & 26.00 & 26.33 & 26.00 \\
Seed 0 & $-$4.00 $\pm$ 5.17 & $-$3.67 $\pm$ 5.33 & $-$11.67 $\pm$ 4.50 & $-$6.44 $\pm$ 2.88 \\
Seed 1 & $-$5.00 $\pm$ 4.67 & $-$1.67 $\pm$ 5.33 & $-$14.00 $\pm$ 4.33 & $-$6.89 $\pm$ 2.78 \\
Seed 2 & $-$6.33 $\pm$ 5.00 & $-$2.33 $\pm$ 5.00 & $-$14.67 $\pm$ 4.33 & $-$7.78 $\pm$ 2.78 \\
Seed-averaged & $-$5.11 $\pm$ 4.39 & $-$2.56 $\pm$ 4.72 & $-$13.44 $\pm$ 4.11 & $-$7.04 $\pm$ 2.59 \\
\bottomrule
\end{tabular}
\end{table}

\paragraph{Answer-edit construction.}
The edited items come from a fixed, rule-based construction on the locked test splits of HotpotQA, 2Wiki and SQuAD-P4
that reads no model output. Each split is scanned in a fixed seeded order, and an item is kept when it has gold paragraphs and a
gold answer other than yes or no, its first gold answer occurs as a whole word in a gold paragraph, a substitute exists, and no
gold alias remains after the edit; the first 300 such items are used (306, 308 and 301 items were scanned). The substitute is the
first gold answer of another item of the same split with the same question type and the same answer form (a number, a date or
other text), equal to none of the item's aliases and absent from its evidence, drawn per item by a seeded random choice. In every
paragraph of the sender's evidence, every whole-word occurrence of any gold alias is replaced by the substitute (aliases of four or
more characters case-insensitively, longest first), so repeated mentions and mentions in other paragraphs change together; nothing
else in the evidence changes. The base sender's text messages are generated anew from the edited evidence (greedy, 128-token
budget). The latent and text routes read the same edited items in the original paragraph order, and both are scored by exact match
of the receiver's answer with the substitute (the follow rate); the items, the text messages and the no-message arm are the same
for every seed.

\subsection{Other Task Types}
\label{app:bok-tasks}
The training and test sets above ask for answers found in the evidence. We also scored \method's seed~0 (M3 below) once on
three sets of other kinds, built like SQuAD-P4 (each item's own evidence paragraph and the evidence paragraphs of three other items
of the set, in a seeded order; message length 115): 1,000 DROP validation items with numerical, date and span answers, 1,000
StrategyQA yes/no questions whose evidence is the item's annotated facts, and 936 PubMedQA yes/no/maybe questions whose evidence is
the abstract without its conclusion. M3 keeps 0.23, 0.54 and 0.45 of the text gain on the three sets
(Table~\ref{tab:app-bok-tasks}); on the 693 DROP items with a number answer its F1 is 8.6, against 51.3 with text.

To see whether this reflects the training data rather than the channel, we trained the same recipe (the same Stage~1, selected
teacher, equal per-set shares of each batch and selection rule; seed~0) on five sets: the three above plus 20,000 DROP training
items and 1,025 StrategyQA items outside the scored set, with 200 further items of each for checkpoint selection (M5). Training
items and passages are disjoint from the scored ones, and no scored item's evidence paragraph or question occurs in a training
context. The patience rule ran M5 longer than M3 (selected at 6,200 and 6,400 steps in the two stages, against 4,200 and 1,800),
so the two models differ in steps as well as data. On the development sets of HotpotQA, MuSiQue and 2Wiki, M5 is not
significantly different from M3 (macro $-$0.1 $\pm$ 1.9 F1). It raises DROP F1 by 33.8 $\pm$ 3.5 and StrategyQA accuracy by
12.8 $\pm$ 3.1 points and is level with text on DROP ($-$0.2 $\pm$ 3.4) and above it on StrategyQA ($+$3.2 $\pm$ 2.8); on
DROP's number answers its F1 is 51.3. On PubMedQA, which neither model saw in training, M5 is 4.6 $\pm$ 3.0 points above M3 and
not significantly different from text ($+$0.1 $\pm$ 3.4).

These results are exploratory: one seed, and M5 was designed after the M3 scores on the three sets had been read. StrategyQA's
scored items draw their three other paragraphs from the whole dataset, so for 848 of the 1,000 items at least one of them is the
evidence of an M5 training item. On the remaining 152 items the gain is 11.8 $\pm$ 7.6 points and M5 is not significantly
different from text ($+$2.6 $\pm$ 7.2); this check was made after the result was read.

\begin{table}[!htbp]
\centering
\footnotesize
\setlength{\tabcolsep}{3pt}
\caption{\textbf{Other task types (seed~0, exploratory).} M3: \method's seed~0, trained on HotpotQA, MuSiQue and 2Wiki; M5: the same recipe trained with DROP and StrategyQA added. Latent route of each model on the same items (permuted paragraph order); no message and text are the same for both models item by item. HotpotQA, MuSiQue and 2Wiki: development sets, F1; DROP: F1, intervals resampled by passage (424 passages); StrategyQA and PubMedQA: label accuracy. PubMedQA is in neither model's training data; DROP and StrategyQA training items are disjoint from the scored items. The 152 StrategyQA items are those none of whose paragraphs is the evidence of an M5 training item (a check made after the result was read).}
\label{tab:app-bok-tasks}
\begin{tabular}{lrrrrlll}
\toprule
Set ($n$) & No msg. & Text & M3 & M5 & M5 $-$ M3 & $\GR$ M3 & $\GR$ M5 \\
\midrule
HotpotQA dev (800) & 15.04 & 66.36 & 70.40 & 72.03 & $+$1.6 $\pm$ 2.1 & 1.08 $\pm$ 0.06 & 1.11 $\pm$ 0.06 \\
MuSiQue dev (251) & 6.87 & 39.61 & 45.90 & 44.50 & $-$1.4 $\pm$ 4.7 & 1.19 $\pm$ 0.22 & 1.15 $\pm$ 0.21 \\
2Wiki dev (500) & 11.04 & 51.54 & 63.29 & 62.64 & $-$0.7 $\pm$ 2.7 & 1.29 $\pm$ 0.12 & 1.27 $\pm$ 0.11 \\
Macro & 10.98 & 52.51 & 59.86 & 59.72 & $-$0.1 $\pm$ 1.9 &  &  \\
\midrule
DROP (1000) & 11.72 & 56.04 & 22.07 & 55.83 & $+$33.8 $\pm$ 3.5 & 0.23 $\pm$ 0.06 & 1.00 $\pm$ 0.08 \\
StrategyQA (1000) & 60.30 & 81.20 & 71.60 & 84.40 & $+$12.8 $\pm$ 3.1 & 0.54 $\pm$ 0.14 & 1.15 $\pm$ 0.14 \\
\quad no shared paragraph (152) & 60.53 & 82.24 & 73.03 & 84.87 & $+$11.8 $\pm$ 7.6 & 0.58 $\pm$ 0.35 & 1.12 $\pm$ 0.41 \\
PubMedQA (936) & 45.09 & 53.31 & 48.82 & 53.42 & $+$4.6 $\pm$ 3.0 & 0.45$^{+0.41}_{-0.45}$ & 1.01 $\pm$ 0.47 \\
\bottomrule
\end{tabular}
\end{table}

\subsection{Latency}
\label{app:bok-latency}
One RTX PRO 6000 job timed \method's seed~0 under the protocol below, together with the base text route at 128 tokens
(Table~\ref{tab:app-bok-latency-rfull}); its input file was exported on that GPU from the selected-teacher checkpoint. Its median
latency lies inside the $\pm$10\% band around PreLat-G's fixed before the job (\devresult{1.00}, \devresult{0.97} and
\devresult{1.02} times), and every route's F1 in the timed passes is within 1.5 of the value recorded for it before the job.

\paragraph{Measurement protocol.}\label{app:latency-protocol}\label{app:latency}
The timing covers the same development items on one GPU type and four routes: \method, a text message, the receiver reading the
full evidence ($R_{\text{full}}$), and no message. Every timing is one continuous interval per request, from pre-tokenised sender
input to the receiver's decoded answer, including message re-tokenisation, device copies and the local hand-off where applicable;
input tokenisation, model loading, engine start-up, compilation and CUDA-graph capture are excluded, each pass uses eight untimed
warm-up items, and no network transfer is measured. Latency is timed at batch~1. \method runs an eager Hugging Face sender and
encoder, the frozen reader and a vLLM receiver resident throughout; its first timed pass is the reported operating condition and
later passes are warm. The text route and $R_{\text{full}}$ run in vLLM engines for both models. Throughput is measured at batch~32 and
for the whole queue at once; for \method it is one warm whole-queue pass, in which the sender and the encoder run in static batches
of 32 before a single vLLM generation.

\paragraph{Reading the evidence directly, and throughput.}
The first job also timed $R_{\text{full}}$ and the throughput passes; they were read later, by a rule fixed before the read-out
(Table~\ref{tab:app-bok-latency-rfull}). Reading the evidence directly is faster than \method on every dataset (every ratio interval
below one) but scores lower (every $\Delta$F1 interval above zero); the text route is above it on 2Wiki and not significantly
different from it on HotpotQA and MuSiQue. For a whole queue, \method's throughput is within \devresult{6.2}\% of the text route's
(higher on HotpotQA and 2Wiki, lower on MuSiQue; no interval) and $R_{\text{full}}$'s is the highest, so the single-request advantage
over text does not carry over to whole-queue batches in this implementation. \method's sender and encoder are unoptimised Hugging
Face code while the other two routes run entirely in vLLM, so these values are specific to this implementation and memory split.
The second job gives the same reading (ratios \devresult{0.89}, \devresult{0.87} and \devresult{0.85}; whole-queue throughput
\devresult{21.8}, \devresult{12.7} and \devresult{25.5} against \devresult{20.5}, \devresult{13.3} and \devresult{25.1}); two jobs
give no between-job interval.

\begin{table}[!htbp]
\centering
\footnotesize
\setlength{\tabcolsep}{4pt}
\caption{\textbf{Reading the evidence directly, and throughput, on one RTX PRO 6000 (development, seed~0, selection-optimistic).} dev\_rs.
$R_{\text{full}}$: the receiver reads the evidence itself, which is outside the communication setting. Median: batch~1. Ratio: the route's
median over \method's first timed pass. $\Delta$F1: \method minus the route in the same timed passes; both intervals resample items.
Items/s: throughput at batch~32 and for the whole queue, without an interval; \method's value is one measured warm whole-queue pass.}
\label{tab:app-bok-latency-rfull}
\begin{tabular}{lrlrlrr}
\toprule
Route & Median (ms) & Ratio & F1 & $\Delta$F1 & Items/s (32) & Items/s (queue) \\
\midrule
\multicolumn{7}{@{}l}{\emph{HotpotQA (800 items)}} \\
\method, first timed pass & \devresult{74.9} & -- & \devresult{71.03} & -- & -- & \devresult{22.0} \\
Text@128 & \devresult{675.0} & \devresult{9.011 $\pm$ 0.293} & \devresult{65.97} & \devresult{$+$5.06 $\pm$ 2.84} & \devresult{15.2} & \devresult{20.7} \\
$R_{\text{full}}$ & \devresult{66.4} & \devresult{0.886 $\pm$ 0.020} & \devresult{63.33} & \devresult{$+$7.70 $\pm$ 3.01} & \devresult{31.7} & \devresult{34.1} \\
\midrule
\multicolumn{7}{@{}l}{\emph{MuSiQue (251 items)}} \\
\method, first timed pass & \devresult{93.4} & -- & \devresult{45.98} & -- & -- & \devresult{12.8} \\
Text@128 & \devresult{764.5} & \devresult{8.186 $\pm$ 0.287} & \devresult{39.74} & \devresult{$+$6.24 $\pm$ 6.45} & \devresult{11.3} & \devresult{13.4} \\
$R_{\text{full}}$ & \devresult{80.9} & \devresult{0.867 $\pm$ 0.043} & \devresult{35.44} & \devresult{$+$10.54 $\pm$ 6.35} & \devresult{20.8} & \devresult{21.6} \\
\midrule
\multicolumn{7}{@{}l}{\emph{2Wiki (500 items)}} \\
\method, first timed pass & \devresult{72.5} & -- & \devresult{62.98} & -- & -- & \devresult{25.6} \\
Text@128 & \devresult{635.6} & \devresult{8.763 $\pm$ 0.436} & \devresult{51.31} & \devresult{$+$11.67 $\pm$ 4.21} & \devresult{17.2} & \devresult{25.3} \\
$R_{\text{full}}$ & \devresult{60.6} & \devresult{0.835 $\pm$ 0.030} & \devresult{44.51} & \devresult{$+$18.47 $\pm$ 4.34} & \devresult{38.7} & \devresult{42.7} \\
\bottomrule
\end{tabular}
\end{table}

\paragraph{Shorter text messages and other numbers of slots.}
A second job on one RTX PRO 6000 repeats the measurement with the text route's generation
budget cut to 32 or 64 tokens and times \method's message at 32, 64 and 144 slots besides its fixed number
(Table~\ref{tab:app-bok-latency-curve}). The untrained sender stops at the budget, which it does not know, so the comparison shows
how the text route degrades under truncation, not its best message at a given length. Capped at 32 or 64 tokens, text takes
\devresult{2.7}--\devresult{5.7} times \method's median latency and scores \devresult{17.2}--\devresult{48.5} F1 lower, with every
interval excluding one and zero, respectively; at 128 tokens \method's F1 is higher on HotpotQA and 2Wiki and not significantly
different from the text route's on MuSiQue. Other numbers of slots, timed only in warm passes, differ from the warm pass at the
fixed number by \devresult{$-$1.6} to \devresult{$+$0.6}~ms in paired medians (noise bands \devresult{0.13}, \devresult{0.40} and
\devresult{1.88}~ms), while 32 slots score \devresult{3.1} to \devresult{6.8} F1 below the fixed number.
In this implementation the encoder and the reader compute all 144 slots at every $n$, and only the first $n$ are handed to the
receiver, whose timed input then holds $n$ message positions and no padding. The sender's and the encoder's cost therefore does
not depend on $n$; between two values of $n$ only the hand-off and the length of the receiver's input change. The small
differences describe this fixed-capacity implementation and do not show that the cost of a latent message is independent of its
length in general. These are development values from the split that selected \method's checkpoint.

\begin{table}[!htbp]
\centering
\footnotesize
\setlength{\tabcolsep}{3pt}
\caption{\textbf{Quality--latency curve of \method on one RTX PRO 6000 (development, seed~0, selection-optimistic).} dev\_rs, batch~1:
text@$K$ is the base sender's untrained message with a $K$-token cap; \method's first timed pass at its fixed $n$ is the reference, and
other $n$ were timed in warm passes. Ratio: text median over \method's; $\Delta$F1: \method minus text@$K$ in the same timed passes;
both intervals resample items. Paired: per-item median difference from the warm pass at the fixed $n$. $^{\dagger}$Text@64 on 2Wiki is
\devresult{1.56} F1 below its untimed reference, outside the 1.5 tolerance.}
\label{tab:app-bok-latency-curve}
\begin{tabular}{lrlrrl}
\toprule
Route & Median (ms) & Ratio & Paired (ms) & F1 & $\Delta$F1 \\
\midrule
\multicolumn{6}{@{}l}{\emph{HotpotQA (fixed $n$ = 115)}} \\
Text@32 & \devresult{234.1} & \devresult{3.128 $\pm$ 0.031} & -- & \devresult{35.80} & \devresult{$+$35.28 $\pm$ 3.59} \\
Text@64 & \devresult{411.5} & \devresult{5.498 $\pm$ 0.049} & -- & \devresult{53.85} & \devresult{$+$17.23 $\pm$ 3.41} \\
Text@128 & \devresult{673.5} & \devresult{8.999 $\pm$ 0.259} & -- & \devresult{65.97} & \devresult{$+$5.11 $\pm$ 2.88} \\
\method, $n$ = 32, warm & \devresult{73.4} & -- & \devresult{$-$1.62} & \devresult{67.97} & -- \\
\method, $n$ = 64, warm & \devresult{73.8} & -- & \devresult{$-$1.23} & \devresult{71.17} & -- \\
\method, $n$ = 115, first timed pass & \devresult{74.8} & -- & -- & \devresult{71.08} & -- \\
\method, $n$ = 144, warm & \devresult{75.4} & -- & \devresult{$+$0.58} & \devresult{70.11} & -- \\
\midrule
\multicolumn{6}{@{}l}{\emph{MuSiQue (fixed $n$ = 127)}} \\
Text@32 & \devresult{254.4} & \devresult{2.726 $\pm$ 0.048} & -- & \devresult{14.12} & \devresult{$+$31.86 $\pm$ 5.90} \\
Text@64 & \devresult{433.3} & \devresult{4.644 $\pm$ 0.083} & -- & \devresult{27.78} & \devresult{$+$18.21 $\pm$ 6.50} \\
Text@128 & \devresult{760.4} & \devresult{8.151 $\pm$ 0.220} & -- & \devresult{39.74} & \devresult{$+$6.24 $\pm$ 6.45} \\
\method, $n$ = 32, warm & \devresult{91.6} & -- & \devresult{$-$1.48} & \devresult{41.91} & -- \\
\method, $n$ = 64, warm & \devresult{92.5} & -- & \devresult{$-$1.21} & \devresult{47.72} & -- \\
\method, $n$ = 127, first timed pass & \devresult{93.3} & -- & -- & \devresult{45.98} & -- \\
\method, $n$ = 144, warm & \devresult{93.4} & -- & \devresult{$+$0.41} & \devresult{45.34} & -- \\
\midrule
\multicolumn{6}{@{}l}{\emph{2Wiki (fixed $n$ = 102)}} \\
Text@32 & \devresult{229.3} & \devresult{3.217 $\pm$ 0.088} & -- & \devresult{14.44} & \devresult{$+$48.54 $\pm$ 4.22} \\
Text@64$^{\dagger}$ & \devresult{404.7} & \devresult{5.678 $\pm$ 0.158} & -- & \devresult{31.89} & \devresult{$+$31.09 $\pm$ 4.53} \\
Text@128 & \devresult{634.2} & \devresult{8.898 $\pm$ 0.453} & -- & \devresult{51.31} & \devresult{$+$11.67 $\pm$ 4.21} \\
\method, $n$ = 32, warm & \devresult{69.2} & -- & \devresult{$-$1.41} & \devresult{56.23} & -- \\
\method, $n$ = 64, warm & \devresult{71.7} & -- & \devresult{$-$1.14} & \devresult{62.75} & -- \\
\method, $n$ = 102, first timed pass & \devresult{71.3} & -- & -- & \devresult{62.98} & -- \\
\method, $n$ = 144, warm & \devresult{71.4} & -- & \devresult{$+$0.58} & \devresult{62.16} & -- \\
\bottomrule
\end{tabular}
\end{table}

\subsection{Interface Reuse}
\label{app:bok-reuse}
Each model added here has one seed. Table~\ref{tab:app-bok-links} gives $\GR$ for every scored combination,
Table~\ref{tab:app-bok-links-f1} the F1 values of those no training step used, and Table~\ref{tab:app-bok-added} the settings.

\begin{table}[!htbp]
\centering
\footnotesize
\setlength{\tabcolsep}{3pt}
\caption{\textbf{Gain recovery of every sender--receiver combination (development, dev\_rs, one seed each).} $\GR$ $\pm$ half the width of its 95\% interval, relative to the receiver reading the same sender's greedy text message; Macro is the mean of the three datasets. Top: combinations used in training, either with sender and encoder trained for the receiver (the two pairs) or with one side trained against the frozen other (a new reader, or a new sender's interface). Bottom ($^\dagger$): combinations that no training step used; a new sender is linked to a reader that was trained with the Llama sender only (Gemma and Falcon without the alignment term were not linked to OLMo). Aligned: the sender is trained with the alignment term (Appendix~\ref{app:bok-reuse}). Every pairing interval of every row lies above zero; Table~\ref{tab:app-bok-links-f1} gives the F1 values and pairing effects of the bottom rows. Combinations with different senders or receivers have different text routes, so their $\GR$ values are not on one scale.}
\label{tab:app-bok-links}
\begin{tabular}{lllll}
\toprule
Sender $\to$ receiver & HotpotQA & MuSiQue & 2Wiki & Macro \\
\midrule
Llama $\to$ Gemma (\method, seed 0) & \devresult{1.08 $\pm$ 0.06} & \devresult{1.19 $\pm$ 0.22} & \devresult{1.29 $\pm$ 0.12} & \devresult{1.19} \\
Llama $\to$ Mistral (new reader) & \devresult{1.03 $\pm$ 0.07} & \devresult{0.93 $\pm$ 0.19} & \devresult{1.38 $\pm$ 0.15} & \devresult{1.12} \\
Llama $\to$ Llama (new reader) & \devresult{1.13 $\pm$ 0.06} & \devresult{1.20 $\pm$ 0.23} & \devresult{1.30 $\pm$ 0.11} & \devresult{1.21} \\
Phi $\to$ Gemma (adapter only) & \devresult{1.05 $\pm$ 0.06} & \devresult{1.11 $\pm$ 0.23} & \devresult{1.13 $\pm$ 0.10} & \devresult{1.10} \\
Phi, aligned $\to$ Gemma & \devresult{1.08 $\pm$ 0.06} & \devresult{1.04 $\pm$ 0.22} & \devresult{1.17 $\pm$ 0.10} & \devresult{1.10} \\
Phi $\to$ Mistral (pair trained directly) & \devresult{1.19 $\pm$ 0.08} & \devresult{1.01 $\pm$ 0.21} & \devresult{1.20 $\pm$ 0.11} & \devresult{1.13} \\
Gemma $\to$ Gemma (adapter, input map) & \devresult{1.08 $\pm$ 0.06} & \devresult{1.32 $\pm$ 0.24} & \devresult{1.34 $\pm$ 0.12} & \devresult{1.24} \\
Gemma, aligned $\to$ Gemma & \devresult{1.10 $\pm$ 0.06} & \devresult{1.24 $\pm$ 0.22} & \devresult{1.27 $\pm$ 0.11} & \devresult{1.21} \\
Llama $\to$ OLMo (new reader) & \devresult{1.05 $\pm$ 0.06} & \devresult{1.17 $\pm$ 0.22} & \devresult{1.28 $\pm$ 0.11} & \devresult{1.17} \\
Falcon $\to$ Gemma (adapter only) & \devresult{0.99 $\pm$ 0.09} & \devresult{0.72 $\pm$ 0.22} & \devresult{1.34 $\pm$ 0.21} & \devresult{1.02} \\
Falcon, aligned $\to$ Gemma & \devresult{1.05 $\pm$ 0.09} & \devresult{0.91 $\pm$ 0.26} & \devresult{1.41 $\pm$ 0.21} & \devresult{1.12} \\
\midrule
Phi $\to$ Mistral$^\dagger$ & \devresult{0.91 $\pm$ 0.08} & \devresult{0.52 $\pm$ 0.15} & \devresult{0.80 $\pm$ 0.10} & \devresult{0.74} \\
Phi, aligned $\to$ Mistral$^\dagger$ & \devresult{0.98 $\pm$ 0.08} & \devresult{0.65 $\pm$ 0.16} & \devresult{0.88 $\pm$ 0.09} & \devresult{0.84} \\
Phi $\to$ Llama$^\dagger$ & \devresult{0.80 $\pm$ 0.07} & \devresult{0.53 $\pm$ 0.17} & \devresult{0.79 $\pm$ 0.10} & \devresult{0.71} \\
Phi, aligned $\to$ Llama$^\dagger$ & \devresult{0.96 $\pm$ 0.07} & \devresult{0.57 $\pm$ 0.15} & \devresult{0.97 $\pm$ 0.10} & \devresult{0.83} \\
Gemma $\to$ Mistral$^\dagger$ & \devresult{0.69 $\pm$ 0.06} & \devresult{0.56 $\pm$ 0.15} & \devresult{0.82 $\pm$ 0.11} & \devresult{0.69} \\
Gemma, aligned $\to$ Mistral$^\dagger$ & \devresult{0.93 $\pm$ 0.07} & \devresult{0.60 $\pm$ 0.16} & \devresult{0.97 $\pm$ 0.10} & \devresult{0.83} \\
Gemma $\to$ Llama$^\dagger$ & \devresult{0.71 $\pm$ 0.06} & \devresult{0.66 $\pm$ 0.19} & \devresult{0.91 $\pm$ 0.10} & \devresult{0.76} \\
Gemma, aligned $\to$ Llama$^\dagger$ & \devresult{0.90 $\pm$ 0.07} & \devresult{0.83 $\pm$ 0.21} & \devresult{1.12 $\pm$ 0.12} & \devresult{0.95} \\
Phi $\to$ OLMo$^\dagger$ & \devresult{0.70 $\pm$ 0.06} & \devresult{0.73 $\pm$ 0.18} & \devresult{0.71 $\pm$ 0.09} & \devresult{0.71} \\
Phi, aligned $\to$ OLMo$^\dagger$ & \devresult{0.90 $\pm$ 0.06} & \devresult{0.82 $\pm$ 0.20} & \devresult{0.83 $\pm$ 0.08} & \devresult{0.85} \\
Gemma, aligned $\to$ OLMo$^\dagger$ & \devresult{0.84 $\pm$ 0.05} & \devresult{0.68 $\pm$ 0.16} & \devresult{0.92 $\pm$ 0.09} & \devresult{0.82} \\
Falcon $\to$ Mistral$^\dagger$ & \devresult{0.78 $\pm$ 0.09} & \devresult{0.44 $\pm$ 0.18} & \devresult{0.64 $\pm$ 0.15} & \devresult{0.62} \\
Falcon, aligned $\to$ Mistral$^\dagger$ & \devresult{0.95 $\pm$ 0.11} & \devresult{0.65 $\pm$ 0.21} & \devresult{1.00 $\pm$ 0.19} & \devresult{0.87} \\
Falcon $\to$ Llama$^\dagger$ & \devresult{0.63 $\pm$ 0.08} & \devresult{0.19 $\pm$ 0.15} & \devresult{0.68 $\pm$ 0.14} & \devresult{0.50} \\
Falcon, aligned $\to$ Llama$^\dagger$ & \devresult{0.79 $\pm$ 0.09} & \devresult{0.35 $\pm$ 0.16} & \devresult{0.88 $\pm$ 0.16} & \devresult{0.67} \\
Falcon, aligned $\to$ OLMo$^\dagger$ & \devresult{0.79 $\pm$ 0.08} & \devresult{0.53 $\pm$ 0.20} & \devresult{0.79 $\pm$ 0.13} & \devresult{0.70} \\
\bottomrule
\end{tabular}
\end{table}

\paragraph{Locked tests of the held-out combinations.} The nine composed links with aligned senders and the six panel cells
were scored once on the locked tests (Table~\ref{tab:app-bok-links-locked}), with the development checkpoints, readers and
protocol: greedy receiver decoding, permuted paragraph order, three length-matched donors per item, and as text route the receiver
reading the sender's greedy message limited to its first 144 tokens. Every pairing interval lies above zero. For 13 of these 15 cells the development value lies inside the
locked-test interval; Gemma$\to$Llama is lower on the locked tests (0.87 versus \devresult{0.95}). The panel sender into Mistral is scored at step 3,400, the step
of its development comparison with the directly trained pair; this choice was fixed before any locked-test inference. A few MuSiQue
sender prompts exceed the sender's input budget (at most four per sender) and are scored as in development. A resumed job reused
the first job's checkpoint records unchanged.

\begin{table}[!htbp]
\centering
\footnotesize
\setlength{\tabcolsep}{3pt}
\caption{\textbf{Gain recovery on the locked tests of the combinations that no training step used} (one seed each; HotpotQA test-B 1{,}000, MuSiQue test 790, 2Wiki test 1{,}000). $\GR$ $\pm$ half the width of its 95\% interval (paired item bootstrap), relative to the receiver reading the same sender's greedy text message; Macro is the mean of the three datasets, its interval a stratified item bootstrap. Top: senders trained with the alignment term; bottom: senders trained through a panel of two receivers, read by a reader of a receiver outside the panel. Every pairing interval of every row lies above zero. $^{\ast}$Read by the reader trained on two senders' messages.}
\label{tab:app-bok-links-locked}
\begin{tabular}{lllll}
\toprule
Sender $\to$ receiver & HotpotQA & MuSiQue & 2Wiki & Macro \\
\midrule
Phi, aligned $\to$ Mistral & 0.94 $\pm$ 0.06 & 0.64 $\pm$ 0.11 & 0.94 $\pm$ 0.08 & 0.84 $\pm$ 0.05 \\
Phi, aligned $\to$ Llama & 0.92 $\pm$ 0.06 & 0.68 $\pm$ 0.12 & 1.02 $\pm$ 0.08 & 0.87 $\pm$ 0.06 \\
Phi, aligned $\to$ OLMo & 0.90 $\pm$ 0.05 & 0.80 $\pm$ 0.12 & 0.92 $\pm$ 0.07 & 0.87 $\pm$ 0.05 \\
Gemma, aligned $\to$ Mistral & 0.91 $\pm$ 0.06 & 0.76 $\pm$ 0.10 & 0.98 $\pm$ 0.08 & 0.88 $\pm$ 0.05 \\
Gemma, aligned $\to$ Llama & 0.91 $\pm$ 0.06 & 0.72 $\pm$ 0.10 & 0.99 $\pm$ 0.07 & 0.87 $\pm$ 0.05 \\
Gemma, aligned $\to$ OLMo & 0.88 $\pm$ 0.05 & 0.82 $\pm$ 0.11 & 0.83 $\pm$ 0.05 & 0.84 $\pm$ 0.04 \\
Falcon, aligned $\to$ Mistral & 0.89 $\pm$ 0.08 & 0.60 $\pm$ 0.14 & 1.10 $\pm$ 0.15 & 0.86 $\pm$ 0.07 \\
Falcon, aligned $\to$ Llama & 0.79 $\pm$ 0.08 & 0.35 $\pm$ 0.11 & 1.01 $\pm$ 0.12 & 0.72 $\pm$ 0.06 \\
Falcon, aligned $\to$ OLMo & 0.77 $\pm$ 0.08 & 0.54 $\pm$ 0.12 & 0.86 $\pm$ 0.10 & 0.72 $\pm$ 0.06 \\
\midrule
Phi, panel (Gemma, Mistral) $\to$ Llama & 0.94 $\pm$ 0.06 & 0.79 $\pm$ 0.14 & 1.09 $\pm$ 0.08 & 0.94 $\pm$ 0.05 \\
Phi, panel (Gemma, Mistral) $\to$ Llama$^{\ast}$ & 0.96 $\pm$ 0.06 & 0.85 $\pm$ 0.15 & 1.13 $\pm$ 0.07 & 0.98 $\pm$ 0.06 \\
Phi, panel (Gemma, Mistral) $\to$ OLMo & 0.91 $\pm$ 0.05 & 0.83 $\pm$ 0.12 & 0.96 $\pm$ 0.07 & 0.90 $\pm$ 0.05 \\
Phi, panel (Gemma, Llama) $\to$ Mistral & 1.00 $\pm$ 0.06 & 0.75 $\pm$ 0.12 & 1.01 $\pm$ 0.08 & 0.92 $\pm$ 0.05 \\
Falcon, panel (Gemma, Mistral) $\to$ Llama & 0.80 $\pm$ 0.07 & 0.48 $\pm$ 0.13 & 1.16 $\pm$ 0.13 & 0.81 $\pm$ 0.07 \\
Phi, panel (Gemma, Llama), step 3{,}400 $\to$ Mistral$^{\ast}$ & 1.00 $\pm$ 0.07 & 0.77 $\pm$ 0.12 & 1.10 $\pm$ 0.08 & 0.96 $\pm$ 0.05 \\
\bottomrule
\end{tabular}
\end{table}

\paragraph{New receivers.}
A new receiver trains one linear map into its frozen input embeddings. The sender adapter, encoder and reader normalization of
\method's seed~0 stay frozen, and the map is trained against the receiver's answer distributions at gold-answer positions when it
reads the selected training messages as text; checkpoints are selected as for \method. We add three receivers.

\emph{Mistral-7B-Instruct-v0.3} (reading rule fixed before any result; RTX PRO 6000).
Its selected checkpoint (Table~\ref{tab:app-bok-rx}) meets the criterion fixed before the run (every pairing interval above zero,
macro $\GR$ at least 0.80, no dataset below 0.5). The new reader is above Mistral reading the base sender's
text on 2Wiki (\devresult{$+$12.4} $\pm$ \devresult{3.8} F1) and not significantly different from it on HotpotQA and MuSiQue
(\devresult{$+$1.3} $\pm$ \devresult{2.9} and \devresult{$-$1.8} $\pm$ \devresult{5.2}). %
\begin{table}[!htbp]
\centering
\footnotesize
\setlength{\tabcolsep}{3pt}
\caption{\textbf{A new Mistral reader on \method's frozen sending interface (development, dev\_rs, one seed).} A new linear reader (\devresult{10{,}489{,}856} parameters, \devresult{11.2} GPU-hours including selection and evaluation) is trained for Mistral; the sending side stays frozen (Appendix~\ref{app:bok-reuse}). F1 of the new reader, of Mistral reading the base sender's greedy text, and without a message; $\GR$ against that text route.}
\label{tab:app-bok-rx}
\begin{tabular}{lrrrll}
\toprule
Set ($n$) & New reader & Text & No msg. & $\dpair$ & $\GR$ \\
\midrule
HotpotQA (800) & \devresult{64.69} & \devresult{63.36} & \devresult{19.97} & \devresult{50.9 $\pm$ 2.9} & \devresult{1.03 $\pm$ 0.07} \\
MuSiQue (251) & \devresult{32.72} & \devresult{34.55} & \devresult{7.91} & \devresult{26.6 $\pm$ 4.6} & \devresult{0.93 $\pm$ 0.19} \\
2Wiki (500) & \devresult{58.53} & \devresult{46.17} & \devresult{13.98} & \devresult{53.1 $\pm$ 3.7} & \devresult{1.38 $\pm$ 0.15} \\
\midrule
Macro & \devresult{51.98} & \devresult{48.02} & \devresult{13.95} &  & \devresult{1.12} \\
\bottomrule
\end{tabular}
\end{table}

\emph{Llama-3.2-3B-Instruct.} In its own cell sender and receiver share a base model. This receiver's text route tokenizes the prompt before the message, the message and the
prompt after it separately, and its reader was trained on messages of an adapter of the same base model.

\emph{Olmo-3-7B-Instruct} \citep{teamolmo2025olmo3}. Its map has Mistral's shape (\devresult{9.2} hours on one RTX PRO 6000).
Unlike Llama, this receiver is no sender's base model, and it took part in no sender's training.

\paragraph{New senders.}
A new sender trains a sender-side interface: a LoRA adapter and, when its hidden size differs from the encoder's input, an input
projection. It sends through \method's frozen encoder (seed~0) into the frozen reader and gemma-3-4b-it, and its teacher follows
\method's selection: for each training item, Gemma's gold-answer loss chooses among the sender's greedy message and four sampled
messages. We add three senders; $\GR$ is relative to Gemma reading the same sender's own text messages.

\emph{Phi-4-mini-instruct.} The interface is a LoRA adapter alone; the encoder is shared as it is because Phi's hidden size
equals Llama's (3072). On dev\_rs every pairing interval lies above zero.

\emph{gemma-3-4b-it.} Its hidden size (2560) differs from the encoder's input (3072), so a linear input projection is trained
together with a rank-16 LoRA adapter. The sender is a second copy of the receiver's base model; the receiver copy carries no
adapter and stays frozen, as do the encoder and the reader. This sender is not a new model family: it shares its base model with the first pair's receiver, and the encoder's slots
have the width of Gemma's embeddings.

\emph{Falcon3-3B-Instruct} \citep{falconteam2024falcon3}. Its hidden size is the encoder's input width (3072), so the interface
is a LoRA adapter alone. Falcon3 has its own weights, training data and tokenizer but a Llama-style architecture, so it is a new
model family only in those respects. Its messages use fewer active slots than the other senders'
(Table~\ref{tab:app-bok-added}).

\paragraph{Combinations never trained together.}
An untrained link joins a new sender to a reader that was trained with the Llama sender only, so no training step used the
combination: each side was trained, but never with the other. $\GR$ is relative to the new reader's receiver reading the same
sender's text messages; without the alignment term below, macro $\GR$ is \devresult{0.50}--\devresult{0.76}
(Table~\ref{tab:app-bok-links}, rows marked $^\dagger$), lowest on MuSiQue in six of the seven, and every pairing interval lies above
zero. The Gemma sender trained without the alignment term below and the Falcon sender were not
linked to the OLMo reader (Tables~\ref{tab:app-bok-links} and~\ref{tab:app-bok-links-f1}).

\begin{table}[!htbp]
\centering
\footnotesize
\setlength{\tabcolsep}{4pt}
\caption{\textbf{The combinations that no training step used, per dataset (development, dev\_rs, one seed each).} F1 of the receiver with the sender's greedy text message, without a message and with the latent message; $\dpair$: latent F1 minus the F1 with messages built from other items. Each new sender is linked to a reader that was trained with the Llama sender only, once trained without the alignment term and once with it (Appendix~\ref{app:bok-reuse}); the two share the text route and the no-message arm. --: not linked. Table~\ref{tab:app-bok-links} gives $\GR$ of every row. The OLMo reader took part in no sender's training and in no panel; the Falcon sender's messages have fewer active slots (Table~\ref{tab:app-bok-added}). The reference block is the directly trained pair on the same Mistral receiver, items, text route and no-message arm as the Phi$\to$Mistral block.}
\label{tab:app-bok-links-f1}
\begin{tabular}{lrrrlrl}
\toprule
 & & & \multicolumn{2}{c}{Without the term} & \multicolumn{2}{c}{Aligned} \\
\cmidrule(lr){4-5}\cmidrule(lr){6-7}
Combination / dataset ($n$) & Text & No msg. & Latent & $\dpair$ & Latent & $\dpair$ \\
\midrule
\multicolumn{7}{@{}l}{\emph{Phi $\to$ Mistral}} \\
\quad HotpotQA (800) & \devresult{60.14} & \devresult{19.97} & \devresult{56.46} & \devresult{37.7 $\pm$ 2.9} & \devresult{59.37} & \devresult{44.6 $\pm$ 2.9} \\
\quad MuSiQue (251) & \devresult{34.74} & \devresult{7.91} & \devresult{21.97} & \devresult{16.0 $\pm$ 3.9} & \devresult{25.36} & \devresult{20.6 $\pm$ 4.0} \\
\quad 2Wiki (500) & \devresult{50.53} & \devresult{13.98} & \devresult{43.07} & \devresult{35.7 $\pm$ 3.5} & \devresult{46.01} & \devresult{40.0 $\pm$ 3.5} \\
\midrule
\multicolumn{7}{@{}l}{\emph{Phi $\to$ Llama}} \\
\quad HotpotQA (800) & \devresult{63.20} & \devresult{17.06} & \devresult{53.94} & \devresult{40.9 $\pm$ 3.1} & \devresult{61.40} & \devresult{49.9 $\pm$ 2.9} \\
\quad MuSiQue (251) & \devresult{35.07} & \devresult{7.56} & \devresult{22.18} & \devresult{17.0 $\pm$ 4.1} & \devresult{23.25} & \devresult{18.3 $\pm$ 4.3} \\
\quad 2Wiki (500) & \devresult{49.66} & \devresult{10.35} & \devresult{41.35} & \devresult{34.3 $\pm$ 3.5} & \devresult{48.50} & \devresult{41.7 $\pm$ 3.6} \\
\midrule
\multicolumn{7}{@{}l}{\emph{Phi $\to$ OLMo}} \\
\quad HotpotQA (800) & \devresult{64.58} & \devresult{13.82} & \devresult{49.51} & \devresult{38.7 $\pm$ 2.9} & \devresult{59.41} & \devresult{51.4 $\pm$ 2.9} \\
\quad MuSiQue (251) & \devresult{34.94} & \devresult{7.04} & \devresult{27.30} & \devresult{21.4 $\pm$ 4.6} & \devresult{29.80} & \devresult{25.6 $\pm$ 4.9} \\
\quad 2Wiki (500) & \devresult{51.10} & \devresult{8.53} & \devresult{38.74} & \devresult{34.5 $\pm$ 3.7} & \devresult{43.90} & \devresult{40.4 $\pm$ 3.8} \\
\midrule
\multicolumn{7}{@{}l}{\emph{Gemma $\to$ Mistral}} \\
\quad HotpotQA (800) & \devresult{61.75} & \devresult{19.97} & \devresult{48.77} & \devresult{31.0 $\pm$ 2.7} & \devresult{58.75} & \devresult{43.0 $\pm$ 2.8} \\
\quad MuSiQue (251) & \devresult{34.88} & \devresult{7.91} & \devresult{22.91} & \devresult{15.6 $\pm$ 3.9} & \devresult{24.01} & \devresult{18.5 $\pm$ 4.1} \\
\quad 2Wiki (500) & \devresult{48.37} & \devresult{13.98} & \devresult{42.09} & \devresult{34.3 $\pm$ 3.5} & \devresult{47.49} & \devresult{41.9 $\pm$ 3.6} \\
\midrule
\multicolumn{7}{@{}l}{\emph{Gemma $\to$ Llama}} \\
\quad HotpotQA (800) & \devresult{63.33} & \devresult{17.06} & \devresult{49.80} & \devresult{37.7 $\pm$ 3.0} & \devresult{58.76} & \devresult{47.1 $\pm$ 3.0} \\
\quad MuSiQue (251) & \devresult{34.85} & \devresult{7.56} & \devresult{25.52} & \devresult{18.7 $\pm$ 4.4} & \devresult{30.24} & \devresult{24.3 $\pm$ 5.0} \\
\quad 2Wiki (500) & \devresult{46.45} & \devresult{10.35} & \devresult{43.16} & \devresult{37.4 $\pm$ 3.8} & \devresult{50.85} & \devresult{45.2 $\pm$ 3.6} \\
\midrule
\multicolumn{7}{@{}l}{\emph{Gemma $\to$ OLMo}} \\
\quad HotpotQA (800) & \devresult{65.55} & \devresult{13.82} & -- & -- & \devresult{57.43} & \devresult{49.4 $\pm$ 3.0} \\
\quad MuSiQue (251) & \devresult{39.04} & \devresult{7.04} & -- & -- & \devresult{28.90} & \devresult{23.4 $\pm$ 4.8} \\
\quad 2Wiki (500) & \devresult{49.63} & \devresult{8.53} & -- & -- & \devresult{46.38} & \devresult{42.8 $\pm$ 3.6} \\
\midrule
\multicolumn{7}{@{}l}{\emph{Falcon $\to$ Mistral}} \\
\quad HotpotQA (800) & \devresult{52.09} & \devresult{19.97} & \devresult{45.13} & \devresult{26.6 $\pm$ 2.7} & \devresult{50.61} & \devresult{33.7 $\pm$ 2.6} \\
\quad MuSiQue (251) & \devresult{26.81} & \devresult{7.91} & \devresult{16.31} & \devresult{8.6 $\pm$ 2.9} & \devresult{20.25} & \devresult{13.9 $\pm$ 3.5} \\
\quad 2Wiki (500) & \devresult{34.32} & \devresult{13.98} & \devresult{26.90} & \devresult{19.1 $\pm$ 2.9} & \devresult{34.23} & \devresult{27.5 $\pm$ 3.2} \\
\midrule
\multicolumn{7}{@{}l}{\emph{Falcon $\to$ Llama}} \\
\quad HotpotQA (800) & \devresult{54.02} & \devresult{17.06} & \devresult{40.49} & \devresult{25.3 $\pm$ 2.7} & \devresult{46.30} & \devresult{31.1 $\pm$ 2.8} \\
\quad MuSiQue (251) & \devresult{30.46} & \devresult{7.56} & \devresult{11.86} & \devresult{6.1 $\pm$ 2.7} & \devresult{15.68} & \devresult{10.8 $\pm$ 3.4} \\
\quad 2Wiki (500) & \devresult{34.30} & \devresult{10.35} & \devresult{26.56} & \devresult{17.5 $\pm$ 2.9} & \devresult{31.41} & \devresult{23.3 $\pm$ 3.3} \\
\midrule
\multicolumn{7}{@{}l}{\emph{Falcon $\to$ OLMo}} \\
\quad HotpotQA (800) & \devresult{54.25} & \devresult{13.82} & -- & -- & \devresult{45.63} & \devresult{34.0 $\pm$ 2.9} \\
\quad MuSiQue (251) & \devresult{28.69} & \devresult{7.04} & -- & -- & \devresult{18.55} & \devresult{13.7 $\pm$ 3.8} \\
\quad 2Wiki (500) & \devresult{34.42} & \devresult{8.53} & -- & -- & \devresult{29.12} & \devresult{25.2 $\pm$ 3.4} \\
\midrule
\multicolumn{7}{@{}l}{\emph{Phi $\to$ Mistral, pair trained directly (reference; its values are in the left columns)}} \\
\quad HotpotQA (800) & \devresult{60.14} & \devresult{19.97} & \devresult{67.69} & \devresult{54.0 $\pm$ 2.8} & -- & -- \\
\quad MuSiQue (251) & \devresult{34.74} & \devresult{7.91} & \devresult{35.12} & \devresult{30.5 $\pm$ 5.1} & -- & -- \\
\quad 2Wiki (500) & \devresult{50.53} & \devresult{13.98} & \devresult{57.72} & \devresult{52.4 $\pm$ 3.7} & -- & -- \\
\bottomrule
\end{tabular}
\end{table}

\paragraph{The alignment term.}
The Phi sender and the Llama sender write into the same encoder, but nothing in the recipe asks their messages to agree. We add
an alignment term to the prompt-only stage (Stage~3) of the adapter's training; the message-conditioned stage (Stage~2) is
unchanged, and the senders with and without the term start Stage~3 from the same Stage-2 checkpoint. In every step,
\method's frozen Llama sender (seed~0) builds its message for the same evidence, question and paragraph order as Phi, each
sender with its own chat template, and the term compares the two encoder outputs $Z=E_\phi(H_S)$, before any reader:
\[
  \mathcal{L}_{\mathrm{align}}=
  \frac{\sum_{i\in B}\sum_{s=1}^{n_i}\big\lVert Z^{\mathrm{Phi}}_{i,s}-Z^{\mathrm{Llama}}_{i,s}\big\rVert_2^2}
       {\sum_{i\in B}\sum_{s=1}^{n_i}\big\lVert Z^{\mathrm{Llama}}_{i,s}\big\rVert_2^2},
\]
where $B$ holds the items of one optimizer step, $Z_{i,s}$ is slot $s$ of item $i$, and $n_i$ is the Llama sender's fixed
number of slots for the item's dataset (115, 127 and 102; the encoder computes all 144 slots for either sender, so these slots
exist whatever number Phi's own message uses). The term is one ratio of sums per step, not a mean of per-slot ratios, and no
gradient reaches the Llama side. The Stage-3 loss is $\mathcal{L}+\mathcal{L}_{\mathrm{align}}$, with $\mathcal{L}$ of
Equation~\ref{eq:kl} and weight~1. Neither Mistral nor its reader takes part. With this term the untrained link to Mistral
gains \devresult{$+$0.093} $\pm$ \devresult{0.052} macro $\GR$ against the sender without the term, while $\GR$ on Gemma is not
significantly different from that sender's (\devresult{$+$0.003} $\pm$ \devresult{0.053}).

The two selected checkpoints come from different training steps (3400 with the term, 2000 without), and a single checkpoint is a
noisy measurement of an untrained link: over six neighbouring checkpoints of the sender without the term, macro $\GR$ ranges from
\devresult{0.65} to \devresult{0.77}. We therefore also compare the two senders at equal steps. Averaged over steps 2000 and 3400
the difference is \devresult{$+$0.080} $\pm$ \devresult{0.033}; it is positive at each of seven matched steps,
with the interval above zero at six, and training the sender without the term for longer does not change its link
(\devresult{$-$0.002} $\pm$ \devresult{0.048} between steps 2000 and 3400). Both runs share one seed and one
data order, so these checkpoints are not independent replications.

The Llama and OLMo readers took no part in any of these comparisons. Through the Llama reader, averaged over the two matched steps,
the aligned Phi sender gains \devresult{$+$0.120} $\pm$ \devresult{0.042}, against \devresult{$+$0.080} on Mistral; on MuSiQue alone
the interval includes zero (\devresult{$+$0.059} $\pm$ \devresult{0.104}). Through the OLMo reader the difference is \devresult{$+$0.134} $\pm$ \devresult{0.039}, with the interval above zero on each dataset
(MuSiQue \devresult{$+$0.178} $\pm$ \devresult{0.095}). No reader enters the alignment term, so its gain is
not specific to one of them.

For the Gemma sender trained with the term, every pairing interval of its untrained links lies above zero. Because the two selected steps differ, both Gemma senders were scored at both steps: averaged over
them, the term adds \devresult{$+$0.171} $\pm$ \devresult{0.048} macro $\GR$ on Mistral and \devresult{$+$0.167} $\pm$ \devresult{0.048} on Llama. On Mistral the gain is smaller at step 2400 than at step 1200 (difference
\devresult{$-$0.063}\devresult{$^{+0.062}_{-0.065}$}); on Llama the two are not significantly different. The criterion fixed
before the run, every pairing interval above zero and macro $\GR$ at least 0.80, is met on both links, on Mistral by a small
margin and with MuSiQue at \devresult{0.60}.

For the Falcon sender trained with the term, every pairing interval of its untrained links lies above zero. Averaged over the two selected steps, the term adds \devresult{$+$0.268} $\pm$ \devresult{0.071} macro $\GR$ on Mistral and \devresult{$+$0.169} $\pm$ \devresult{0.058} on Llama, and the two
steps are not significantly different on either receiver. The criterion fixed before the run, every pairing interval above zero and macro $\GR$
at least 0.80, is met on Mistral and not on Llama, where MuSiQue recovers \devresult{0.35} of the text gain; the panel training of
Appendix~\ref{app:bok-panel} raises this link to \devresult{0.85}.

Two variants, tried with the Phi sender, did not help. Training the adapter with the alignment term alone, without the receiver's
distillation loss, leaves the link to Mistral not significantly different from the unaligned sender's (macro \devresult{0.78};
\devresult{$+$0.032} $\pm$ \devresult{0.059}) and lowers $\GR$ on Gemma to \devresult{0.80}. Replacing the
distance in this variant by a behavioural term, which asks Gemma to predict from Phi's message what it predicts from the Llama
sender's, is far worse on both (macro \devresult{0.16} on the link and \devresult{0.33} on Gemma).

\paragraph{The Phi$\to$Mistral pair trained directly.}
As the reference for these links, the Phi$\to$Mistral pair is trained with the full recipe (one seed): a new encoder and a Phi
adapter, Mistral scoring the candidate teacher messages, and the Stage-1 reader of the earlier Llama$\to$Mistral pair; its $\GR$
(Table~\ref{tab:app-bok-links}) is relative to the same text route as the untrained links.
For each dataset we divide the untrained link's F1 gain over no message by the directly trained pair's gain over no message
(same receiver, items and no-message arm) and average the three ratios; this is a mean of per-dataset ratios, not a ratio
of two macro values. The untrained link keeps \devresult{0.65} of the directly trained
pair's gain without the alignment term and \devresult{0.73} with it.

The selected checkpoint was then scored once on the locked tests, with Mistral reading Phi's whole text message as the text
route (Table~\ref{tab:app-bok-pairpm}). The pairing interval is above zero on every dataset. The latent route is above text on
2Wiki and not significantly different from it on HotpotQA and MuSiQue; on HotpotQA the lower end of the interval is $-0.01$~F1. Limiting the
text route to the first 144 receiver tokens, as in training, gives the same three readings. As for \method, these locked splits
had been used before, so this is a later look and not a first use.

\begin{table}[!htbp]
\centering
\footnotesize
\setlength{\tabcolsep}{3pt}
\caption{\textbf{The directly trained Phi-4-mini$\to$Mistral-7B pair on the locked tests (one seed, one look).} F1 of the latent route, of Mistral reading Phi's whole greedy text message, and without a message; $\dpair$; latent minus text; $\GR$ against that text route. The latent route is above text on 2Wiki and not significantly different from it on HotpotQA and MuSiQue; limiting the text route to the first 144 receiver tokens gives the same three readings.}
\label{tab:app-bok-pairpm}
\begin{tabular}{lrrrlll}
\toprule
Set ($n$) & Latent & Text & No msg. & $\dpair$ & Latent $-$ text & $\GR$ \\
\midrule
HotpotQA (1000) & 64.98 & 62.47 & 21.21 & 50.8 $\pm$ 2.6 & $+$2.51 $\pm$ 2.53 & 1.06 $\pm$ 0.06 \\
MuSiQue (790) & 31.50 & 31.12 & 10.40 & 23.4 $\pm$ 2.7 & $+$0.38 $\pm$ 2.82 & 1.02 $\pm$ 0.14 \\
2Wiki (1000) & 57.93 & 51.20 & 15.07 & 52.3 $\pm$ 2.6 & $+$6.74 $\pm$ 2.45 & 1.19 $\pm$ 0.08 \\
\bottomrule
\end{tabular}
\end{table}

\paragraph{Configuration of the added models.}
Table~\ref{tab:app-bok-added} collects the settings of the added models that differ from the Llama$\to$Gemma pair's
(Tables~\ref{tab:app-arch} and~\ref{tab:app-hparams}; selection rules in Appendix~\ref{app:method-select}). Two quantities are
kept apart: the number of active slots $n$ of a message at evaluation, which is the sender's own, and the slots that the alignment
term compares during training, which are the Llama sender's.

\begin{table}[!htbp]
  \centering
  \footnotesize
  \caption{\textbf{Configuration of the added senders, readers and the directly trained pair (one seed each).} Settings not listed are
    those of Tables~\ref{tab:app-arch} and~\ref{tab:app-hparams}. Triples are HotpotQA / MuSiQue / 2Wiki.}
  \label{tab:app-bok-added}
  \begin{tabularx}{\textwidth}{@{}l>{\raggedright\arraybackslash}X@{}}
    \toprule
    Item & Specification \\
    \midrule
    Phi-4-mini sender & trained: LoRA $r=16$, $\alpha=32$ on q/k/v/o of layers 0--31 (10,485,760 parameters); no input projection (width 3072) \\
    gemma-3-4b-it sender & trained: LoRA $r=16$, $\alpha=32$ on q/k/v/o of its 34 text layers (8,912,896) and an input projection Linear(2560$\to$3072) with bias (7,867,392; default linear initialisation with a fixed seed), 16,780,288 in all, in one optimiser group; the sender is a second copy of the model, the receiver copy has no adapter \\
    Falcon3-3B-Instruct sender & trained: LoRA $r=16$, $\alpha=32$ on q/k/v/o of its 22 layers (7,208,960 parameters); no input projection (width 3072) \\
    Read-out & output of the last layer before the final norm, every prompt token: layer 32 (Phi), layer 34 (Gemma), layer 22 (Falcon), each sender with its own chat template; Gemma's projection sits between the read-out and the encoder's input LayerNorm \\
    Frozen for a new sender & encoder (30,294,016 parameters; \method seed~0 at its selected step 1,800), reader and the Gemma receiver \\
    Teacher, stages & as for \method: Gemma's gold-answer loss selects among the sender's greedy message and four samples; Stage~2, then Stage~3; the alignment term enters Stage~3 only (weight 1), from the same Stage-2 checkpoint as the sender without it \\
    Active slots $n$ & Llama sender 115 / 127 / 102; Phi sender 89 / 96 / 57; Gemma sender 98 / 104 / 82; Falcon sender 41 / 36 / 34; directly trained Phi$\to$Mistral 94 / 104 / 68. Each is the pool median of the receiver-token length of that sender's selected teacher messages (Gemma tokens; Mistral tokens for the directly trained pair). A new sender keeps its own $n$ through every new reader \\
    Slots in the alignment term & the first 115 / 127 / 102 slots of both senders (the Llama sender's $n$), in training only \\
    New readers & trained: one linear map with RMS rescaling to the receiver's embedding scale, Linear(2560$\to$4096) for Mistral and for OLMo (10,489,856 each) and Linear(2560$\to$3072) for Llama (7,867,392), initialised from $\mathcal{U}(-1/\sqrt{2560},\,1/\sqrt{2560})$; sender adapter, encoder and reader normalization frozen. One stage on the Llama sender's messages at $n$ = 115 / 127 / 102, paragraphs re-shuffled at every step; KL at gold-answer positions to the new receiver reading \method's selected teacher messages; peak learning rate $10^{-4}$, other optimiser settings, schedule and patience as Table~\ref{tab:app-hparams} \\
    Checkpoint selection & the rules of Appendix~\ref{app:method-select} on dev\_sel and dev\_rs. A new sender is selected through the frozen reader and the Gemma receiver only; no link to a new reader took part in any selection. A new reader is selected by the Stage-3 rule with the Llama sender and its own receiver; the directly trained pair by both rules with Mistral \\
    Selected steps & Stage~2 / Stage~3. Phi: 3,600 / 2,000, with the alignment term 3,600 / 3,400. Gemma: 1,000 / 1,200, with the term 1,000 / 2,400. Falcon: 9,000 / 4,800, with the term 9,000 / 6,400. Mistral reader 4,000; Llama reader 3,600; OLMo reader 3,200. Phi$\to$Mistral: 5,000 / 4,800 \\
    OLMo receiver & Olmo-3-7B-Instruct, frozen; prompts in the chat template shipped with the model, with its default system turn; the tokenizer writes no beginning-of-sequence token \\
    Panel-trained Phi sender & Stage~3 of the Phi sender with the alignment term, from the same Stage-2 checkpoint, plus the distillation loss of Equation~\ref{eq:kl} through Mistral behind its frozen new reader (step 4,000), weight 1; teacher of that term: Mistral reading the message its gold-answer loss chose among Phi's five candidates (the directly trained pair's teacher); selected through Gemma only; stopped by patience at 4,400, selected step 2,000 \\
    Two-sender readers & as the new readers, with the training messages alternating per micro-batch between the frozen Llama sender and the aligned Gemma sender (step 2,400), each at its own $n$; teacher for every item: the new receiver reading the Llama sender's selected message; selected by the Llama sender only; selected steps 5,800 (Llama) and 4,000 (Mistral) \\
    Further panel-trained senders & as the panel-trained Phi sender. Phi through Gemma and Llama: the second term through Llama behind its frozen single-sender reader (step 3,600), its teacher Llama reading the message its gold-answer loss chose among Phi's five candidates; stopped by patience at 4,600, selected step 3,600. Falcon through Gemma and Mistral: the Mistral term's teacher chosen by Mistral among Falcon's five candidates; stopped at 4,600, selected step 4,400 \\
    Averaged checkpoints & one LoRA adapter whose update is the mean of the updates $\tfrac{\alpha}{r}BA$ of the three checkpoints that the selection rule re-scores (Phi with the alignment term: 2,400 / 3,400 / 4,000; panel-trained Phi: 2,000 / 2,400 / 4,000), stored exactly as a rank-48 adapter; encoder, readers and receivers unchanged \\
    Phi$\to$Mistral, trained directly & trained: a new encoder (30,294,016) and the Phi adapter above, in Stages~2 and~3; Mistral's gold-answer loss selects among Phi's five candidate messages. Frozen reader: the Stage-1 reader of an earlier Llama$\to$Mistral pair, i.e.\ the Stage-1 recipe of Appendix~\ref{app:method-stage1} retrained with Mistral as the receiver (Llama-3.2-3B layer-14 states of written messages aligned to Mistral tokens, HotpotQA items 0--19,999, 4,000 steps, the hidden-state term over Mistral's 32 layers). This reader was trained on Llama's messages, not on Phi's \\
    \bottomrule
  \end{tabularx}
\end{table}

\subsection{Training Against a Panel}
\label{app:bok-panel}
Each new model of Appendix~\ref{app:bok-reuse} meets one partner in training: a new sender is distilled through the Gemma receiver
(and pulled toward the Llama sender by the alignment term), and a new reader is trained on the Llama sender's messages. Here a new
model meets a fixed panel of two connected partners instead. The panel does not grow with the number of connected models, so the
training cost per added model stays $O(1)$, and the deployed channel is unchanged: one sender, the encoder, one reader and one receiver.
All runs have one seed and were read by rules fixed before their results; dev\_rs took part in checkpoint selection, but no link to a
held-out partner did. A panel-trained sender has four held-out tests (Table~\ref{tab:app-bok-panel-tests}); the first is described in detail.

\paragraph{A sender trained through two receivers.}
The Phi sender's Stage~3 is trained as with the alignment term (same Stage-2 checkpoint, data order, schedule and patience), with one
more term: the distillation loss of Equation~\ref{eq:kl} through Mistral behind its frozen new reader, with weight~1, so the loss is
$\mathcal{L}_{\mathrm{Gemma}}+\mathcal{L}_{\mathrm{Mistral}}+\mathcal{L}_{\mathrm{align}}$. Each receiver has its own teacher: the
Mistral term distils Mistral reading the message that Mistral's gold-answer loss chose among Phi's five candidates (the teacher of the
directly trained Phi$\to$Mistral pair), the Gemma term the message Gemma chose. Neither receiver, reader, the encoder nor the Llama
interface is updated, and checkpoints are selected through Gemma only. Training took \devresult{32.5} hours on one RTX PRO 6000
(\devresult{1.09} times the single-receiver sender's time per step; steps in Table~\ref{tab:app-bok-added}). Its own cell on Gemma is \devresult{1.12}, not significantly different from the single-receiver sender's (\devresult{$+$0.026} $\pm$ \devresult{0.057}); through Mistral, now a combination used in training, it reaches \devresult{1.01}.

\paragraph{Readers trained on two senders.}
A new Llama reader and a new Mistral reader are trained as in Appendix~\ref{app:bok-reuse}, except that the training messages
alternate per micro-batch between two frozen senders, the Llama sender and the aligned Gemma sender (step 2,400), each with its own
number of slots. The teacher is unchanged for every item: the receiver reading the Llama sender's selected message. Phi takes no part.
The readers keep their sizes and took \devresult{13.7} and \devresult{10.6} hours. Their own cells, the Llama sender, are \devresult{1.23} and \devresult{1.15}, not significantly different
from the single-sender readers' (\devresult{$+$0.019} $\pm$ \devresult{0.048} and \devresult{$+$0.035} $\pm$ \devresult{0.050}); the Gemma sender, now in the panel, reaches \devresult{1.15} and \devresult{1.00}.

\paragraph{The held-out Phi$\to$Llama link.}
Table~\ref{tab:app-bok-panel} gives the Phi$\to$Llama link, which no training step used and neither panel contains, for the four
combinations of the two Phi senders and the two Llama readers. With the single-sender reader, the panel sender is above the
single-receiver sender at each of seven matched steps and between the selected checkpoints (Table~\ref{tab:app-bok-panel-tests}).
With the single-receiver sender, the two-sender reader is above the single-sender reader by \devresult{$+$0.082} $\pm$
\devresult{0.056} at the one step both readers have (3,600). Over the seven matched steps each side adds to the other
(Table~\ref{tab:app-bok-panel-steps}, top), and the combination is the highest of the four at every step
(\devresult{0.92}--\devresult{1.05}). At the selected checkpoints it is below the \devresult{1.06} that the two single-side gains
would give if they added. On
Mistral, the two-sender reader raises the single-receiver Phi sender's link from \devresult{0.84} to \devresult{0.89}
(\devresult{$+$0.056} $\pm$ \devresult{0.051}); this panel sender has no held-out link to Mistral, which is in its panel.

\paragraph{Another receiver, another panel, another sender.}
Table~\ref{tab:app-bok-panel-tests} adds three tests of a panel-trained sender. \emph{The same sender on a fourth receiver.} Through
the OLMo reader of Appendix~\ref{app:bok-reuse}, which is outside the panel and reads for a model that is no sender's base, the
Gemma--Mistral panel sender is above the single-receiver sender averaged over the seven matched steps (positive at every step, the
interval above zero at six) and not significantly different from it between the selected checkpoints. \emph{Another panel.} The Phi sender is trained through Gemma and Llama instead: the
second term goes through Llama behind its frozen single-sender reader, with Llama's choice among Phi's five candidates as its
teacher. Mistral is then held out; it is no sender's base model and has a directly trained pair to compare with. Training took
\devresult{32.8} hours. Through the single-sender Mistral reader the panel sender is above the single-receiver sender at each of the
seven matched steps and between the selected checkpoints. Its own cell on Gemma is \devresult{1.14} (\devresult{$+$0.044} $\pm$ \devresult{0.048}
against the single-receiver sender); through Llama, now a combination used in training, it reaches \devresult{1.08}.
\emph{Another sender.} The Falcon sender's Stage~3 with the alignment term gains the Mistral term in the same way
(\devresult{28.5} hours). On the held-out Llama reader it is above the single-receiver sender at each of seven matched steps and
between the selected checkpoints (on MuSiQue \devresult{0.57} against \devresult{0.35}). Its own cell on Gemma is \devresult{1.12}
(\devresult{$+$0.003} $\pm$ \devresult{0.070}); through Mistral, a combination used in training, it reaches
\devresult{1.20}.

\paragraph{Both panels on Mistral, and the directly trained pair.}
Table~\ref{tab:app-bok-panel-steps} (bottom) crosses the Gemma--Llama panel sender with the two Mistral readers at the seven matched
steps: the panel sender adds to the two-sender reader, but the two-sender reader adds little to the panel sender, so unlike on
Llama the two gains add only in part. The composed Phi$\to$Mistral link that we compare with the directly trained pair is the panel sender read by the two-sender reader at
step 3,400 (the matched step nearest its selected one, which was not scored with this reader; at step 2,600 the same link has \devresult{0.98}): $\GR$
\devresult{1.05}, \devresult{0.79} and \devresult{1.05}. Against the directly trained pair (Table~\ref{tab:app-bok-links}), on the
same receiver, items, text route and no-message arm, the composed link is lower by \devresult{$-$0.165} $\pm$ \devresult{0.065} macro $\GR$,
and lower on each dataset (\devresult{$-$0.133} $\pm$ \devresult{0.054}, \devresult{$-$0.220} $\pm$ \devresult{0.168} and \devresult{$-$0.142} $\pm$ \devresult{0.079}).

\paragraph{Averaging checkpoints.}
The selection rule re-scores three checkpoints of a sender and keeps one. Averaging the three instead gives a single adapter whose update is the mean of the three checkpoints' updates; it is stored
exactly as a rank-48 adapter (each checkpoint has rank 16), and the encoder, readers and receivers are unchanged. We compare the
averaged sender with the selected checkpoint for the two Phi senders that had held-out links when the test was run. For the single-receiver sender the mean gain over its four held-out links is
\devresult{$+$0.047} $\pm$ \devresult{0.021}, with each link's interval above zero, and \devresult{$+$0.050} $\pm$ \devresult{0.042} on OLMo. For the Gemma--Mistral panel sender it is \devresult{$+$0.031} $\pm$ \devresult{0.029} over the two Llama links, neither significant alone, and \devresult{$+$0.085} $\pm$ \devresult{0.040} on OLMo. Neither own cell is lowered (\devresult{$+$0.066} $\pm$ \devresult{0.044} and
\devresult{$+$0.037} $\pm$ \devresult{0.042}). The averaged panel sender gives the highest held-out cells on Llama
(\devresult{1.04} with the two-sender reader) and on OLMo (\devresult{0.97}; MuSiQue \devresult{0.98}), and the averaged
single-receiver sender reaches \devresult{0.94} through the two-sender Mistral reader. Every one of these gains is smaller than the
range over neighbouring checkpoints of one sender (Appendix~\ref{app:bok-reuse}), so we read averaging as a steadier choice of
checkpoint. It was not run for the Falcon sender or for the Gemma--Llama panel sender.

These are single-seed results on development splits: four held-out links for panel senders (two senders, three held-out receivers)
and two for the two-sender readers. In two of the four tests the held-out receiver is Llama, the base model of the first sender,
which is the alignment term's target and one of the readers' two panel senders, and Falcon3 has a Llama-style architecture. The second
receiver's term adds a second teacher as well as a second receiver, and the design does not separate their effects. A panel sender's cost per training
step grows with the size of the panel, which is fixed at two. No two-sender reader was trained for OLMo.

\begin{table}[!htbp]
\centering
\footnotesize
\setlength{\tabcolsep}{4pt}
\caption{\textbf{The held-out Phi$\to$Llama link with panel training} (development, one seed; macro $\GR$ in the last column). A single sender is trained through Gemma, a panel sender through Gemma and Mistral; a single reader is trained on the Llama sender's messages, a panel reader on the Llama and Gemma senders'. No training step used Phi with the Llama reader.}
\label{tab:app-bok-panel}
\begin{tabular}{llcccc}
\toprule
Sender & Reader & HotpotQA & MuSiQue & 2Wiki & Macro \\
\midrule
single & single & \devresult{0.96} & \devresult{0.57} & \devresult{0.97} & \devresult{0.83} \\
panel & single & \devresult{1.00} & \devresult{0.74} & \devresult{1.07} & \devresult{0.94} \\
single & panel & \devresult{1.01} & \devresult{0.81} & \devresult{1.04} & \devresult{0.95} \\
panel & panel & \devresult{1.01} & \devresult{0.90} & \devresult{1.13} & \devresult{1.01} \\
\bottomrule
\end{tabular}
\end{table}

\begin{table}[!htbp]
\centering
\footnotesize
\setlength{\tabcolsep}{4pt}
\caption{\textbf{A sender trained through a panel of two receivers, read by a receiver outside the panel} (development, one seed each; macro $\GR$). Single: the sender trained through Gemma with the alignment term; Panel: the same stage with the distillation loss through a second receiver added. Both at their selected steps, read by the held-out receiver's single-sender reader; Sel.\ diff.\ is the item-paired difference of these two cells. Matched: the mean item-paired difference over seven steps that both runs have (1,600--3,400 for Phi, 3,400--4,600 for Falcon), with the number of steps whose own interval lies above zero. No training step used the sender with the held-out reader.}
\label{tab:app-bok-panel-tests}
\begin{tabular}{lllcclll}
\toprule
Sender & Panel & Held out & Single & Panel & Sel.\ diff.\ & Matched & Steps above zero \\
\midrule
Phi & Gemma, Mistral & Llama & \devresult{0.83} & \devresult{0.94} & \devresult{$+$0.104 $\pm$ 0.057} & \devresult{$+$0.115 $\pm$ 0.035} & 7 of 7 \\
Phi & Gemma, Mistral & OLMo & \devresult{0.85} & \devresult{0.88} & \devresult{$+$0.034 $\pm$ 0.055} & \devresult{$+$0.074 $\pm$ 0.027} & 6 of 7 \\
Phi & Gemma, Llama & Mistral & \devresult{0.84} & \devresult{0.95} & \devresult{$+$0.111 $\pm$ 0.049} & \devresult{$+$0.107 $\pm$ 0.029} & 7 of 7 \\
Falcon & Gemma, Mistral & Llama & \devresult{0.67} & \devresult{0.85} & \devresult{$+$0.176 $\pm$ 0.071} & \devresult{$+$0.195 $\pm$ 0.049} & 7 of 7 \\
\bottomrule
\end{tabular}
\end{table}

\begin{table}[!htbp]
\centering
\footnotesize
\setlength{\tabcolsep}{3pt}
\caption{\textbf{Two held-out Phi links at matched steps} (development, one seed; macro $\GR$). Rows: step 3,400 and the mean item-paired differences over the seven steps that all four cells have (1,600 to 3,400). Columns: the single-receiver sender (A1) or the panel sender (P) at step $k$, read by the single-sender reader (1) or the two-sender reader (2; the panel reader of Table~\ref{tab:app-bok-panel}). The last two columns are item-paired differences, $\pm$ half the width of the 95\% interval. Top: Phi$\to$Llama, with P trained through Gemma and Mistral; the selected steps are 2000 (P) and 3400 (A1). Bottom: Phi$\to$Mistral, with P trained through Gemma and Llama; the selected steps are 3,600 (P, not scored with reader~2) and 3,400 (A1).}
\label{tab:app-bok-panel-steps}
\begin{tabular}{lcccccc}
\toprule
$k$ & A1$\times$1 & P$\times$1 & A1$\times$2 & P$\times$2 & P$\times$2 $-$ P$\times$1 & P$\times$2 $-$ A1$\times$2 \\
\midrule
\multicolumn{7}{@{}l}{\emph{Phi $\to$ Llama (panel sender trained through Gemma and Mistral)}} \\
3400 & 0.83 & 0.99 & 0.95 & 1.05 & $+$0.062 $\pm$ 0.042 & $+$0.100 $\pm$ 0.054 \\
\multicolumn{5}{l}{mean, two-sender reader (over the seven steps)} & $+$0.080 $\pm$ 0.033 &  \\
\multicolumn{5}{l}{mean, panel sender (over the seven steps)} &  & $+$0.089 $\pm$ 0.035 \\
\midrule
\multicolumn{7}{@{}l}{\emph{Phi $\to$ Mistral (panel sender trained through Gemma and Llama)}} \\
3400 & 0.84 & 0.95 & 0.89 & 0.97 & $+$0.017 $\pm$ 0.049 & $+$0.076 $\pm$ 0.042 \\
\multicolumn{5}{l}{mean, two-sender reader (over the seven steps)} & $+$0.019 $\pm$ 0.032 &  \\
\multicolumn{5}{l}{mean, panel sender (over the seven steps)} &  & $+$0.071 $\pm$ 0.027 \\
\bottomrule
\end{tabular}
\end{table}

\section{Single-Component Ablations}
\label{app:ablations}\label{app:training-ablations}

Each ablation removes one part of \method's training recipe and keeps everything else as in seed~0 (teacher, training
pools, message lengths, objective, stopping and selection rules, and the dev\_rs read-out). Each is one run at seed~0 on one RTX PRO 6000,
compared with \method's seed~0 on the same items by a paired item bootstrap. The comparison rule was fixed before any of the three runs was scored; dev\_rs also took part in selecting every
checkpoint.
\begin{itemize}
\item \emph{No reader pretraining} (no Stage~1): the encoder output passes through a trained linear map with the same RMS rescaling
directly into the receiver, and both communication stages run as in \method.
\item \emph{No message-conditioned stage} (no Stage~2): one prompt-only stage from scratch with the frozen Stage-1 reader; it trains
fewer steps in total than the two-stage recipe.
\item \emph{No question in the sender prompt}: in both stages the sender reads only the evidence; the receiver, the teacher and the
evaluation are unchanged. The reference message in the Stage-2 input was written and selected with the question, so this sender is
question-free at its prompt, not in everything it reads during training.
\end{itemize}

\begin{table}[h]
\centering
\caption{\textbf{Single-component ablations of \method (development, dev\_rs, seed~0, one run each).} F1 with permuted paragraphs
at the fixed message lengths; Step is the selected checkpoint of the last stage; $\Delta$ is the macro F1 difference from
\method's seed~0 on the same items, $\pm$ half the width of its paired 95\% interval. The one-stage recipe of Section~\ref{sec:res-why} has neither
Stage~1 nor Stage~2. Text and no-message references of these read-outs: \devresult{66.36} / \devresult{39.61} / \devresult{51.54} and \devresult{15.04} / \devresult{6.87} / \devresult{11.04} F1.}
\label{tab:app-abl-bok}
\small
\begin{tabular}{lcccccc}
\toprule
Variant & Step & HotpotQA & MuSiQue & 2Wiki & Macro & $\Delta$ macro \\
\midrule
\method, seed~0 & 1800 & \devresult{70.40} & \devresult{45.90} & \devresult{63.29} & \devresult{59.86} & --- \\
No reader pretraining (no Stage~1) & 1800 & \devresult{68.49} & \devresult{40.57} & \devresult{63.44} & \devresult{57.50} & \devresult{$-$2.36} $\pm$ \devresult{2.01} \\
No message-conditioned stage (no Stage~2) & 6600 & \devresult{71.15} & \devresult{42.40} & \devresult{61.54} & \devresult{58.36} & \devresult{$-$1.50} $\pm$ \devresult{2.12} \\
No question in the sender prompt & 5800 & \devresult{50.95} & \devresult{25.72} & \devresult{59.29} & \devresult{45.32} & \devresult{$-$14.54} $\pm$ \devresult{2.43} \\
\midrule
One-stage recipe (neither stage) & 4600 & \devresult{66.47} & \devresult{43.98} & \devresult{60.27} & \devresult{56.91} & \devresult{$-$2.95} $\pm$ \devresult{2.14} \\
\bottomrule
\end{tabular}
\end{table}

Removing the question from the sender prompt has the largest effect, mostly on HotpotQA (\devresult{$-$19.44} $\pm$ \devresult{3.05}) and MuSiQue
(\devresult{$-$20.18} $\pm$ \devresult{5.70}) and least on 2Wiki (\devresult{$-$4.00} $\pm$ \devresult{3.35}). Its messages still carry information (every pairing interval is above zero) but recover less of the text route's gain ($\GR$ \devresult{0.70} / \devresult{0.58} / \devresult{1.19} against \devresult{1.08} / \devresult{1.19} / \devresult{1.29} for \method).
Removing reader pretraining lowers F1 mostly on MuSiQue (\devresult{$-$5.33} $\pm$ \devresult{4.86}; the other two intervals include zero). Without the
message-conditioned stage the macro F1 is not significantly different from the full recipe's.
Every variant's pairing interval lies above zero on every dataset.

With the one-stage recipe, these runs form a two-by-two design of the two stages.
With one seed, neither stage alone differs significantly from the one-stage recipe (Stage~1 only \devresult{1.45} $\pm$ \devresult{1.88}, Stage~2 only \devresult{0.59} $\pm$ \devresult{1.87} macro F1 above it),
while both together do (\devresult{2.95} $\pm$ \devresult{2.14}) and removing Stage~1 from the full recipe lowers it.

\end{document}